\documentclass{article}
\usepackage[T1]{fontenc}
\usepackage{microtype}
\usepackage{graphicx}
\usepackage{booktabs}
\usepackage[normalem]{ulem}
\usepackage{xurl}
\usepackage{hyperref}
\let\appendixaddcontentsline\addcontentsline

\usepackage[preprint]{icml2026}
\makeatletter
\renewcommand{\ICML@preprint}{\textit{Preprint. December 20, 2026.}}
\makeatother
\hypersetup{pdfsubject={}}

\usepackage{def-hao}
\usepackage{xcolor}

\theoremstyle{plain}
\newtheorem{assumption}[theorem]{Assumption}
\theoremstyle{remark}

\icmltitlerunning{Efficient First-Order Contextual Bandits with Large Action Spaces}

\begin{document}

\twocolumn[
\icmltitle{Efficient First-Order Contextual Bandits with Large Action Spaces}

\begin{icmlauthorlist}
\icmlauthor{Mason Yin}{ua}
\icmlauthor{Hao Qin}{ua}
\icmlauthor{Chicheng Zhang}{ua}
\end{icmlauthorlist}
\icmlaffiliation{ua}{Department of Computer Science, University of Arizona, Tucson, AZ, USA}
\icmlcorrespondingauthor{Mason Yin}{masonyin@arizona.edu}
\icmlcorrespondingauthor{Hao Qin}{hqin@arizona.edu}
\icmlcorrespondingauthor{Chicheng Zhang}{chichengz@arizona.edu}
\icmlkeywords{Contextual bandits, combinatorial semi-bandits, first-order regret, decision-estimation coefficient}
\vskip 0.3in
]
\printAffiliationsAndNotice{}

\begin{abstract}
We study contextual bandits and semi-bandits with large action spaces, where regret bounds that scale with the number of actions can become vacuous.
For contextual bandits with continuous actions, we compete with the best $h$-smoothed policy, whose action distributions have density bounded by $1/h$ relative to a base measure. For contextual combinatorial semi-bandits (CCSB), we compete with the best policy selecting a feasible combinatorial action at each context.
Under realizability assumptions with respect to a mean-loss function class $\mathcal F$, we develop efficient algorithms for both settings assuming access to an online regression oracle.
For finite $\mathcal F$, we establish expected regret bounds of $O(\sqrt{L_T^\star\log|\mathcal F|/h}+\log|\mathcal F|/h)$ for continuous actions and $O(\sqrt{A L_T^\star\log|\mathcal F|}+A\log|\mathcal F|)$ for CCSB with $A$ base arms, where $L_T^\star$ denotes the expected cumulative loss of the best policy in the respective setting. Neither algorithm needs prior knowledge of $L_T^\star$.
Before our work, efficient algorithms with such first-order regret bounds for contextual bandits with general function classes were only known in the discrete-action setting.
Our analysis uses an adaptive relaxation of the optimization problem underlying the decision-estimation coefficient (DEC), with a Hellinger-type estimation penalty. As a by-product, we establish a new one-sided error bound for off-policy evaluation based on log-loss regression, which may be of independent interest.

\end{abstract}

\section{Introduction}
\label{sec:introduction}

Contextual bandits~\citep{auer03nonstochastic,langford2007epoch,abe1999associative}, and more generally contextual decision making~\citep{foster2021statistical},
have attracted much interest over the past decades due to their many real-world applications~\cite{li2010contextual,bietti18contextual}.
In a contextual bandit problem, at every time step $t$, the learner receives a context $x_t$, chooses an action, and observes loss feedback about the chosen action. The learner aims to minimize its regret $\mathrm{Reg}_T$, the difference between its cumulative loss over $T$ rounds and that of a benchmark policy optimal in hindsight. While there has been much research on understanding small, finite action spaces~\citep{agarwal2014taming,foster2020beyond,simchi2022bypassing}, recent years have seen a surge of interest in contextual bandits with large action spaces, where regret bounds scaling with the number of available actions become vacuous, and algorithms with nontrivial regret guarantees have been established~\citep{krishnamurthy2020contextual,majzoubi2020efficient,zhu2022contextuala,zhu2022contextualb,sen2021,qin2026optimal}.

Two large-action-space contextual bandit problem settings are of practical interest: continuous actions and combinatorial semi-bandits.
In continuous-action contextual bandit problems, the learner observes a context, chooses an action from a continuum, and observes only the loss of the chosen action.
Continuous actions arise in contextual dynamic pricing, where a seller uses buyer and product information to post a price and observes only whether the buyer accepts~\citep{tullii2024improved}. Another real-world example is from textile production, where machine setpoints vary over continuous ranges and the learner observes measurements of the resulting fabric, such as its weight per unit area~\citep{kins2024towards}.
In contextual combinatorial semi-bandit problems (CCSB), the learner selects a feasible combinatorial action composed of arms, incurs the sum of the selected arms' losses, and observes each of those losses individually. Contextual combinatorial semi-bandits arise in promotion targeting, where each customer--promotion pair is an arm, each customer receives at most one promotion, and the learner observes the response to each selected pair~\citep{takemura2019arm}.
Another example is vehicle navigation~\citep[Section~4.3]{nilsson2024tree}, where each road segment is an arm and each combinatorial action is a path from a source to a destination. Given the time of day, the learner picks a path, incurs its total travel time, and observes the travel time on each road segment of the path.

Over the past few years, efficient algorithms with optimal worst-case regret guarantees  have been proposed in both settings.
Assuming realizability with respect to a finite class of loss predictors $\mathcal F$, \citet{zhu2022contextuala} handle continuous actions through smoothed regret, with optimal $h$-smoothed regret $\tilde O(\sqrt{T\log|\mathcal F|/h})$ for a finite class $\mathcal F$,
and \citet{qin2026optimal} handle combinatorial actions with semi-bandit feedback, with optimal regret $\tilde O(\sqrt{MAT\log|\mathcal F|})$, where $A$ is the number of arms and $M$ is the maximum number of arms in a combinatorial action.
Despite these worst-case results, a central question in online decision making
is whether learners can achieve adaptive regret guarantees, i.e., smaller regret on easier instances of these large-action problems. We focus on first-order regret guarantees, whose leading term scales with $\sqrt{L_T^\star}$, where $L_T^\star$ denotes the benchmark's cumulative expected loss.
Such guarantees can substantially improve over horizon-based bounds when $L_T^\star$ is much smaller than the horizon $T$.
When the size of the action space is small,
obtaining first-order regret in contextual bandits was posed as an open problem by~\citet{agarwal2017open}, resolved statistically by~\citet{allenzhu2018make}, and solved oracle-efficiently via reduction to online log-loss regression by \textsc{FastCB}~\citep{foster2021efficient}. However, first-order regret guarantees for large-action-space contextual bandits have been missing. Thus we ask:
\begin{quote}
\emph{Can we design efficient algorithms for large-action contextual bandits with optimal first-order regret guarantees with general function approximation?}
\end{quote}

A natural first attempt is to extend the analysis of \textsc{FastCB}~\citep{foster2021efficient}.
Its key step works at the single best action.
However, for continuous-action contextual bandits, it is necessary to consider the comparison point to be a distribution over actions (specifically, a $h$-smoothed distribution, see Section~\ref{sec:preliminaries}), as competing with the best single action can force linear regret when the loss is discontinuous in the action~\citep[Example~2]{krishnamurthy2020contextual}.
This makes the analysis not directly applicable (Appendix~\ref{app:fastcb-extension}).
Moreover, ``proper'' learners constrained to play $h$-smoothed distributions cannot achieve the desired per-round first-order trade-off (Appendix~\ref{app:proper}).

In this work, we make significant progress toward addressing this gap. Our main results are efficient contextual bandit and semi-bandit algorithms for continuous and combinatorial action spaces with first-order regret guarantees. Similar to prior work with small action spaces~\citep{foster2021efficient}, we establish a reduction from both continuous-action contextual bandits and CCSB to online regression with log loss, parameterized by the regression oracle's log-loss regret bound $\mathrm{Reg}_{\mathrm{KL}}(T)$.

\paragraph{Our contributions.}
Under realizability and access to an online log-loss regression oracle, we give efficient algorithms for both settings with first-order regret guarantees. Specifically:

\begin{itemize}
    \item \textbf{First-order $h$-smoothed contextual bandits (Section~\ref{sec:smooth}).}
    In the continuous-action setting, we compete with the best $h$-smoothed policy, which plays distributions with density at most $1/h$ relative to a base measure $\mu$~\cite{zhu2022contextuala,krishnamurthy2020contextual}.
    We design \textsc{FastCB.Smooth} (Algorithm~\ref{alg:smooth}), whose expected $h$-smoothed regret is upper bounded by (Theorem~\ref{thm:smooth-regret})
    \[
    \mathrm{Reg}_T\le O\!\left(
    \sqrt{\frac{L_T^\star\mathrm{Reg}_{\mathrm{KL}}(T)}{h}}
    +\frac{\mathrm{Reg}_{\mathrm{KL}}(T)}{h}
    \right).
    \]
    Our continuous-action regret bound depends on the smoothing parameter $h$ rather than the number of actions, so it remains meaningful even with infinitely many actions.
    Specialized to the discrete-action setting, this matches existing first-order regret bounds~\cite{foster2021efficient,allenzhu2018make} by setting the base measure to be  uniform and $1/h$ to be the size of the action space. When the loss functions are Lipschitz or H\"{o}lder continuous, $h$-smoothed regret bounds can also be translated to regular regret bounds with minimal effort~\cite{krishnamurthy2020contextual}.
    We also show a matching lower bound, which shows that for any fixed $L_T^*$, this bound is unimprovable in general.

    \item \textbf{First-order contextual combinatorial semi-bandits (Section~\ref{sec:ccsb}).}
    In CCSB, we compare against the best feasible combinatorial action at each context and design \textsc{FastCB.Comb} (Algorithm~\ref{alg:ccsb}) achieving the regret guarantee (Theorem~\ref{thm:ccsb-regret})
    \[
    \mathrm{Reg}_T\le O\!\left(
    \sqrt{A L_T^\star\mathrm{Reg}_{\mathrm{KL}}(T)}
    +A\mathrm{Reg}_{\mathrm{KL}}(T)
    \right).
    \]
    We also show a matching lower bound for any fixed $L_T^*$.

    Perhaps interestingly, our algorithm uses a \emph{weighted} batch-mode online log-loss oracle that assigns nonuniform importance weights across the regression errors on the selected arms.
    Naively using an unweighted batch-mode regression oracle (analogous to~\citet{qin2026optimal})
    makes the first-order bound suboptimal (Section~\ref{sec:ccsb-oracle}, Appendix~\ref{app:unweighted-oracle}).

    Our CCSB algorithm
    is computationally efficient assuming access to a linear optimization oracle over the feasible combinatorial action set, which is a standard assumption in prior works~\cite{neu2016importance} that captures problems such as $m$-sets, ordered $m$-slates, and paths in a directed acyclic graph.

    \item \textbf{Matching lower bounds (Sections~\ref{sec:smooth} and~\ref{sec:ccsb}).}
    With any oracle that achieves $\mathrm{Reg}_{\mathrm{KL}}(T)\le\log|\mathcal F|$ for a finite class $\mathcal F$~\citep{vovk1998prediction}, both bounds are minimax optimal up to factors of $\sqrt{\log(1/h)}$ and $\sqrt{\log(A/M)}$ in their leading terms (Theorems~\ref{thm:smooth-lower} and~\ref{thm:ccsb-lower}).

    \item \textbf{First-order statistical complexity via adaptive DEC (Section~\ref{sec:preliminaries-dec}).}
    To highlight our new techniques, standard worst-case decision-estimation coefficient (DEC) analyses~\citep{foster2021statistical} yield instance-independent per-round bounds that lead only to $\sqrt{T}$ regret. To achieve first-order regret bounds, we analyze an adaptive relaxation of the DEC optimization problem with a Hellinger-type estimation penalty, showing that our exploration distributions achieve loss-dependent per-round trade-offs scaling with the learner's loss rather than a worst-case constant (Lemmas~\ref{lem:smooth-key} and~\ref{thm:ccsb-dec}). A key ingredient is a new one-sided off-policy evaluation error bound for plug-in loss estimators based on log-loss regression (Lemma~\ref{lem:smooth-ope}), which may be of independent interest. Through this lens, we also show that proper $h$-smoothed learners provably fail to attain the optimal first-order DEC scaling (Appendix~\ref{app:proper}), and that no proper learner achieves first-order regret (Theorem~\ref{app:cor:proper-converse}).

    \item \textbf{Experiments (Section~\ref{sec:experiments}).} Synthetic experiments in both settings confirm that our algorithms outperform horizon-based baselines in low-loss regimes.
\end{itemize}

\section{Related Work}
\label{sec:related}

\paragraph{First-order contextual bandits.}
For contextual bandits with a finite policy class, \citet{agarwal2017open} give an
inefficient algorithm with regret that scales with $(L_T^\star)^{2/3}$ and pose the $\sqrt{L_T^\star}$ rate as an
open problem. \citet{allenzhu2018make} resolve it with MYGA, which runs exponential weights over every
policy in the class plus some auxiliary experts. Its regret scales with $\sqrt{L_T^\star}$, but its
computation scales with the number of policies.

FastCB~\citep{foster2021efficient} obtains first-order regret efficiently, given an online log-loss regression oracle. It samples with reweighted inverse gap weighting, and its analysis uses the triangular discrimination between predicted and true mean losses.
Our sampling rules keep the dependence on predicted loss that makes FastCB adaptive to small benchmark loss, and extend it to an $h$-smooth benchmark as well as to the CCSB setting.
\citet{wang2023benefits} design distributional reinforcement learning algorithms with first-order regret bounds; their DistCB algorithm is a direct extension of FastCB by using a new regression oracle that predicts the full conditional distribution of losses given contexts and actions; their O-DISCO algorithm combines distributional reinforcement learning with optimism, and has a first-order regret bound that also depends on the $\ell_1$-eluder dimension of a class of triangular discriminations; to the best of our knowledge, it is not clear how this complexity measure can be bounded without additional assumptions on the (context, action) distributions.
\citet{bakhtiari2025eluder} show that, for logistic bandits, the global eluder dimension can be large enough to offset the benefit of a small optimal loss. They remark that the regret bound of \citet{wang2023benefits} suffers from the same issue for logistic linear models. By localizing the eluder dimension to models with small excess loss, they avoid this issue in the leading term of their regret bounds for noncontextual logistic and Poisson bandits.

\paragraph{First-order regret in other decision-making problems.} Without contexts, \citet{allenberg06hannan} analyze a modification of EXP3 for adversarial multi-armed bandits. Its expected regret scales with the square root of the cumulative loss of the best arm. \citet{neu2015first} obtains first-order regret bounds for adversarial combinatorial semi-bandits. \citet{lykouris2018small} obtain first-order bounds that hold with high probability for non-contextual adversarial multi-armed bandits and combinatorial semi-bandits.
\citet{zhang2026near} obtain first-order regret $\tilde O(\sqrt{\alpha L_T^\star}+\alpha)$ for adversarial bandits with strongly observable feedback graphs, where the independence number $\alpha$ of the graph takes the place of the number of arms.

\paragraph{Large action spaces and semi-bandits.}
\citet{zhu2022contextuala} give efficient algorithms for smoothed regret, with bounds depending on the smoothing parameter $h$ rather than the number of actions. Smoothed regret compares the learner with the best smoothed distribution over actions rather than the best single action, which can be impossible to find with continuous actions \citep[Example~2]{krishnamurthy2020contextual}.
Bounds on an algorithm's $h$-smooth regret are known to be directly translatable to obtain nonsmoothed regret when the expected loss functions are Lipschitz or H\"{o}lder continuous~\citep{krishnamurthy2020contextual}.
The DEC bound of their SmoothIGW is $2/(h\gamma)$ which does not depend on the expected loss of its exploration distribution and, as a consequence, does not yield a first-order regret bound.
\citet{qin2026taming} obtain $h$-smoothed regret $\tilde O(\sqrt{T\log|\mathcal F|/h})$ for a finite class $\mathcal F$ of regression functions with $O(\log T)$ calls to an offline regression oracle.
\citet{sen2021} study top-$k$ contextual bandits, including the semi-bandit feedback considered here, and obtain regret $O(k\sqrt{(A-k+1)T\log(|\mathcal F|T)})$ with inverse gap weighting, which grows with the number of arms $A$.

For the CCSB problem,
\citet{qin2026optimal} establish horizon-dependent guarantees for general feasible action families with general function approximation. Their SquareCB.Comb samples a combinatorial action from arm marginals computed by a log-barrier program, and its DEC bound $O(A/\gamma)$ also does not depend on the expected loss of its exploration distribution.
The efficiency of their algorithm hinges on the existence of a linear optimization oracle over the combinatorial action space.
Our CCSB algorithm gives first-order guarantees in this setting, which are never worse than theirs since $L_T^\star\le MT$.

\paragraph{Policy-based methods.} Policy-based methods search over or aggregate a prescribed class of policies and obtain horizon-dependent regret for continuous actions and contextual semi-bandits~\citep{krishnamurthy2020contextual,kale2010nonstochastic,krishnamurthy2016contextual}. The efficiency of these algorithms hinges on a learning oracle that can solve offline classification problems~\cite{krishnamurthy2016contextual,majzoubi2020efficient}.
Our framework instead uses loss-prediction oracles,
which are known to be a more practical choice~\cite{foster18online}.

\paragraph{Second-order regret guarantees.}

Second-order regret guarantees scale with the total variance of the losses, and for losses in $[0,1]$ they imply first-order guarantees \citep{wang2024central}. Existing analyses for general function classes scale with an eluder-type dimension~\citep{pacchiano2025second,ye2025catoni,wang2024more}, which can be large even when $1/h$ or $A$ is small, and \citet{jia2024variance} show that this dependence cannot be removed in general. Hence these bounds do not imply our results. Appendix~\ref{app:nef-obstruction} shows that our per-round analysis of the DEC objective does not extend to a second-order bound at the scale of the variance at the best arm. In addition, the distributional approach of \citet{wang2024more} requires the function class to contain the true conditional distribution of the loss given context, which is stronger than the mean realizability assumed here and in FastCB.

\paragraph{DEC-based analyses.}
DEC~\citep{foster2021statistical,zhu2022contextualb} expresses the tradeoff between immediate regret and prediction error under the learner's observations.
These works find an exploration distribution $P$ that gives a bound on the DEC objective independent of $P$ (for example, $A/\gamma$ with $A$ actions), which can yield algorithms with $\sqrt T$-regrets. We instead bound the DEC objective of the algorithm's exploration distribution by a quantity that scales with its expected loss
(Lemmas~\ref{lem:smooth-key} and~\ref{thm:ccsb-dec}), thus establishing an ``adaptive'' bound on the DEC objective~\cite{foster2015adaptive}.

We compare our results with the most related prior works in Table~\ref{tab:related-comparison} of Appendix~\ref{app:related}.

\section{Preliminaries}
\label{sec:preliminaries}

\paragraph{Basic notation.}
For a distribution $P$ over arms and a function $f$ of the arm, write $\langle P,f\rangle:=\int f\,dP$. We write $a\lesssim b$ if $a\le Cb$ for an absolute constant $C>0$, and $a\asymp b$ if $a\lesssim b$ and $b\lesssim a$.

We begin by formally introducing the contextual bandit and semi-bandit learning protocols. Let $\mathcal X$ and $\mathcal A$ be standard Borel spaces of contexts and arms, respectively, with $\mathcal A$ nonempty.
At each round $t=1,\ldots,T$, the learner observes a context $x_t\in\mathcal X$, selects either a single arm for the continuous-action contextual bandit setting (Section~\ref{sec:preliminaries-smooth}) or a feasible set of base arms that constitutes a combinatorial action for the combinatorial semi-bandit setting (Section~\ref{sec:preliminaries-ccsb}), and observes the loss of each arm it selected.
Contexts may be chosen by an adversary, and $\ell_t:\mathcal A\to[0,1]$ denotes the loss function at round $t$. Losses of different arms within a round may be dependent.

Let $\mathcal H_t$ denote the past contexts, draws, and observed losses, together with $x_t$, that are available just before the learner's round-$t$ selection (Appendix~\ref{app:info-bounds} defines it formally). The learner is given a class $\mathcal F$ of functions $f:\mathcal X\times\mathcal A\to[0,1]$ that model the mean loss.

\begin{assumption}[Realizability~\citep{agarwal12contextual,foster2020beyond,foster2021efficient}]
\label{ass:realizability}
There exists an $f^\star\in\mathcal F$ such that for all $t$ and $a\in\mathcal A$, $\mathbb E[\ell_t(a)\mid\mathcal H_t]=f^\star(x_t,a)$.
\end{assumption}

To help decide which actions to take, we assume that the learner has access to an online regression oracle $\mathrm{Alg}_{\mathrm{KL}}$ that predicts the mean
loss of each arm from the context~\cite{foster2020beyond}. Since it is known that minimizing log-loss is useful to obtain first-order regret guarantees (and practical algorithms) in bandits and reinforcement learning~\cite{foster2021efficient,ayoub2024switching,farebrother2024stop}, throughout we assume that the learner has access to an online log-loss regression oracle.

\begin{assumption}[Online log-loss oracle]
\label{ass:smooth-log-loss-oracle}
At each round $t$, the oracle produces $\widehat f_t$ using past observations
and then receives the loss $\ell_t(a_t)$ of the sampled arm.
For every (possibly adaptively chosen) sequence $x_{1:T}$, $a_{1:T}$,
$\ell_1(a_1),\ldots,\ell_T(a_T)$, the oracle guarantees
\begin{equation}
\label{eq:smooth-oracle-guarantee}
\begin{aligned}
&\sum_{t=1}^{T}\ell_{\log}\!\left(\widehat f_t(x_t,a_t),\ell_t(a_t)\right)\\
&{}-\inf_{f\in\mathcal F}\sum_{t=1}^{T}
\ell_{\log}\!\left(f(x_t,a_t),\ell_t(a_t)\right)
\le \mathrm{Reg}_{\mathrm{KL}}(T)
\end{aligned}
\end{equation}
for a known bound $\mathrm{Reg}_{\mathrm{KL}}(T)$, where
$\ell_{\log}(\hat y,y):=y\log(1/\hat y)+(1-y)\log(1/(1-\hat y))$ is the log loss.
\end{assumption}

For a finite class $\mathcal F$, Vovk's aggregating algorithm
\citep{vovk1998prediction} satisfies Assumption~\ref{ass:smooth-log-loss-oracle} with
$\mathrm{Reg}_{\mathrm{KL}}(T)=\log|\mathcal F|$. However, it can be inefficient for large
$\mathcal F$.
More efficient oracles exist for common classes, such as the logistic class $\mathcal F=\bigl\{(x,a)\mapsto\sigma(\langle\theta,\phi(x,a)\rangle):\|\theta\|_2\le B\bigr\}$, where $\sigma(z)=1/(1+e^{-z})$ and the features are normalized so that $\|\phi(x,a)\|_2\le1$.
For this class with binary losses, \citet{jezequel20efficient} give an efficient improper oracle with $\mathrm{Reg}_{\mathrm{KL}}(T)=\tilde O(d(1+B))$, where $d$ is the feature dimension (Appendix~\ref{app:oracle-instantiations}). Efficient algorithms with regret $\tilde O(d(1+B))$ also exist \citep{foster2018logistic} but are less practical due to the need for sampling.
If the losses are not binary, the learner can feed the oracle an independent Bernoulli draw with mean $\ell_t(a_t)$ in place of $\ell_t(a_t)$, in the spirit of \citet[Algorithm~2]{agrawal12analysis} and \citet[Remark~5]{bakhtiari2025eluder}.

\subsection{Continuous-action contextual bandits}
\label{sec:preliminaries-smooth}

Let $\Acal$ be a set of actions which can possibly be infinite (e.g. $\Acal = [0,1]^d$).
At round $t$, the learner chooses an action (an arm) $a_t\in\mathcal A$ and observes
only its loss $\ell_t(a_t)$.

\paragraph{Smoothed regret.}
We study smoothed regret because competing with the best single action can force linear regret when the loss is discontinuous in the action~\citep[Example~2]{krishnamurthy2020contextual}.
Let $\mu$ be a base probability measure on
$\mathcal A$ (e.g., the uniform distribution), and let $\Delta(\mathcal A)$ denote the set of probability
measures on $\mathcal A$. For $h\in(0,1]$, let
\begin{equation}
\label{eq:smooth-comparators}
\begin{gathered}
\mathcal Q_h
:=\left\{Q\in\Delta(\mathcal A):Q\ll\mu,\
  \frac{dQ}{d\mu}\le\frac1h\quad\mu\text{-a.e.}\right\},\\
\mathrm{Smooth}_h(x)
:=\inf_{Q\in\mathcal Q_h}\int_{\mathcal A}f^\star(x,a)\,Q(da).
\end{gathered}
\end{equation}
Here $\mathcal Q_h$ is the set of $h$-smoothed distributions, whose density with respect to $\mu$ is at most $1/h$. $\mathrm{Smooth}_h(x)$ is the smallest expected loss that an $h$-smoothed distribution can achieve at context $x$.

Let
$L_T^\star:=\mathbb E[\sum_{t=1}^T\mathrm{Smooth}_h(x_t)]$ denote the
comparator's expected cumulative loss. The learner's expected $h$-smoothed regret is\footnote{The density constraint applies only to the comparator. The learner may sample
from any distribution on $\mathcal A$.}
\begin{equation}
\label{eq:smooth-regret-definition}
\mathrm{Reg}_T:=\mathbb E\!\left[\sum_{t=1}^T\ell_t(a_t)\right]-L_T^\star.
\end{equation}

\begin{assumption}[Sampling and minimization]
\label{ass:smooth-access}
The learner can sample from $\mu$ and compute a measurable minimizer $\widehat a_t$ of
$\widehat f_t(x_t,\cdot)$ over $\mathcal A$ \citep[cf.][Section~2.1]{zhu2022contextuala}.
\end{assumption}

\subsection{Contextual combinatorial semi-bandits}
\label{sec:preliminaries-ccsb}

Let $\mathcal A$ be a finite set of $A:=|\mathcal A|$ arms, and let
$\mathcal S\subseteq\{0,1\}^{\mathcal A}\setminus\{\mathbf 0\}$ be a nonempty
family of feasible combinatorial actions. We assume without loss of generality
that every arm belongs to at least one feasible combinatorial action.
For $s \in \Scal$, we slightly abuse the notation and let $s$ also denote its associated set of arms.
We write $a\in s$ when $s(a)=1$,
write $|s|:=\sum_{a\in\mathcal A}s(a)$, and let $M:=\max_{s\in\mathcal S}|s|$ denote the maximum number of arms in
a feasible combinatorial action. At round $t$, the learner selects a feasible
combinatorial action $s_t\in\mathcal S$, incurs the loss $\sum_{a\in s_t}\ell_t(a)$,
and observes the individual loss of each selected arm.

\paragraph{Regret.}
Let $\langle s,f(x,\cdot)\rangle:=\sum_{a\in s}f(x,a)$ denote the loss of $s$ measured using loss function $f$ in context $x$. At each context
$x_t$, the comparator selects a feasible combinatorial action minimizing
$\langle s,f^\star(x_t,\cdot)\rangle$. Let
\[
L_T^\star:=\mathbb E\!\left[\sum_{t=1}^T
\min_{s\in\mathcal S}\langle s,f^\star(x_t,\cdot)\rangle\right]
\]
denote its expected cumulative loss. The learner's
expected regret is
\begin{equation}
\label{eq:ccsb-regret-definition}
\mathrm{Reg}_T:=\mathbb E\!\left[\sum_{t=1}^T\sum_{a\in s_t}\ell_t(a)\right]
-L_T^\star.
\end{equation}

We also assume that the learner can efficiently minimize a linear function over the feasible combinatorial actions, which is standard in combinatorial semi-bandits~\citep{neu2016importance,qin2026optimal}. This minimization can be NP-hard~\citep{kakade2007playing}, for example under a knapsack constraint~\citep{cacchiani2022knapsack}.

\begin{assumption}[Linear optimization]
\label{ass:ccsb-access}
Given any cost vector $c\in\mathbb R^{\mathcal A}$, the learner can obtain
a feasible combinatorial action in $\arg\min_{s\in\mathcal S}\langle s,c\rangle$.
\end{assumption}

\subsection{Estimation to decisions with a log-loss oracle}
\label{sec:preliminaries-dec}

\paragraph{Estimation to decisions.}
Our algorithms follow the estimation-to-decisions (E2D) framework of \citet{foster2021statistical}.
We will discuss the usage of E2D for contextual bandit problems below;
using E2D for CCSB problems is similar and we defer the details to Section~\ref{sec:ccsb-dec-proof} and Appendix~\ref{app:ccsb}.
At each round, an online regression oracle predicts the mean loss of all actions given context $x_t$ with $\widehat f_t$, which informs the learner on
how to explore, i.e., choose a distribution $P_t$ over actions. The learner wants $P_t$ to have a small predicted
loss, while taking actions where $\widehat f_t$ may be wrong, so that the oracle can correct
its predictions for future rounds.

Fix a round $t$ and its context $x_t$, and suppress both in the notation. We measure information gained by the learner in this round by a
squared Hellinger-type distance.
For a distribution $P$ over actions and a mean-loss function $f$, we define the information term
$I_P(\widehat f,f)$ as
\begin{equation}
I_P(\widehat f,f):=\int\bigl(\sqrt{\widehat f(a)}-\sqrt{f(a)}\bigr)^2\,P(da).
\label{eq:information}
\end{equation}
The information is large when $P$ often plays actions where $\widehat f$ is far from $f$. Like the squared Hellinger error in the DEC of \citet{foster2021statistical}, it measures the learner's \emph{on-policy} estimation error, i.e.,
estimation error on the action taken by the learner.

It is well known that log-loss regression regret upper bounds the online error in terms of
Bernoulli KL divergence, which in turn upper bounds the cumulative Hellinger information gain
\citep[cf.][Lemma~7.3]{foster2023foundations}; the lemma below follows standard online-to-batch conversion arguments and we include its proof in Appendix~\ref{app:info-bounds} for completeness.

\begin{lemma}[Information bound]
\label{lem:oracle-information}
Under Assumptions~\ref{ass:realizability} and~\ref{ass:smooth-log-loss-oracle}, suppose that the
learner draws $a_t\sim P_t$ given $\mathcal H_t$, using randomness independent of $\ell_t$. Then
$\mathbb E\bigl[\sum_{t=1}^TI_{P_t}(\widehat f_t,f^\star)\bigr]\le\mathrm{Reg}_{\mathrm{KL}}(T)$, where
round $t$ uses $\widehat f_t(x_t,\cdot)$ and $f^\star(x_t,\cdot)$.
\end{lemma}

\paragraph{Decision-estimation coefficient objective.}
Lemma~\ref{lem:oracle-information} bounds the total information that the learner collects. To turn
this into a regret bound, we use the objective underlying the decision-estimation coefficient (DEC) of
\citet{foster2021statistical}.
Fix a round and its context, and let $\mathcal Q$ be a class of comparator
distributions. For a distribution $P$ over actions and a mean-loss function $f$, the DEC objective is
\begin{equation}
\mathrm{dec}_\gamma(P;\widehat f,f)
:=\sup_{Q\in\mathcal Q}\langle P-Q,f\rangle-\gamma I_P(\widehat f,f).
\label{eq:dec-definition}
\end{equation}
With $\mathcal Q=\Delta(\mathcal A)$ and the squared Hellinger distance in place of $I_P$, the DEC of
\citet{foster2021statistical} is $\inf_P\sup_{f\in\mathcal F}\mathrm{dec}_\gamma(P;\widehat f,f)$. The DEC
itself is a complexity measure of the problem, but our analysis instead uses the DEC objective.

For the smoothed regret, let $\mathcal Q=\mathcal Q_h$. If the learner draws $a_t\sim P_t$ as in
Lemma~\ref{lem:oracle-information}, then $\mathbb E[\ell_t(a_t)\mid\mathcal H_t]=\langle P_t,f^\star\rangle$,
so the regret of round $t$ is
\begin{align*}
&\langle P_t,f^\star\rangle-\mathrm{Smooth}_h(x_t)\\
&\qquad=\mathrm{dec}_\gamma(P_t;\widehat f_t,f^\star)+\gamma I_{P_t}(\widehat f_t,f^\star).
\end{align*}
Summing over rounds with Lemma~\ref{lem:oracle-information} gives
\begin{equation}
\mathrm{Reg}_T\le
\mathbb E\Bigl[\sum_{t=1}^T\mathrm{dec}_\gamma(P_t;\widehat f_t,f^\star)\Bigr]
+\gamma\,\mathrm{Reg}_{\mathrm{KL}}(T).
\label{eq:dec-reduction}
\end{equation}
By \eqref{eq:dec-reduction}, to give a first-order bound on the regret it suffices to bound the DEC objective of the distribution
$P_t$ that the learner plays per round in a data-dependent fashion. Specifically, we bound $\mathrm{dec}_\gamma(P_t;\widehat f_t,f^\star)$ in terms of $\langle P_t,f^\star\rangle$.
Section~\ref{sec:smooth} does this for the smoothed regret, and Section~\ref{sec:ccsb} does it for
combinatorial semi-bandits.

\section{First-Order \texorpdfstring{$h$}{h}-Smooth Contextual Bandits}
\label{sec:smooth}

\subsection{Algorithm and Regret Guarantee}
\label{sec:smooth-alg}

Algorithm~\ref{alg:smooth}, \textsc{FastCB.Smooth},
extends FastCB \citep{foster2021efficient} to continuous
actions. At round $t$, the learner obtains the oracle's prediction $\widehat f_t$ (line~4) and its greedy
action $\widehat a_t$ (line~5). If $\widehat f_t(x_t,\widehat a_t)>0$, it draws one proposal $z\sim\mu$, plays
$z$ with probability $w_t(z)$, and plays $\widehat a_t$ otherwise (line~7). Assumption~\ref{ass:smooth-access}
provides these two operations, so sampling from $P_t$ is efficient. The weight $w_t(z)$ decays with the
predicted gap of $z$, so the learner explores near-optimal actions and otherwise exploits $\widehat a_t$.
The weight $w_t$ is that of SmoothIGW \citep{zhu2022contextuala} with $\gamma$ replaced by
$\gamma/(2\widehat f_t(x_t,\widehat a_t))$, so the learner explores less when the greedy prediction is
small. If $\widehat f_t(x_t,\widehat a_t)=0$, no action is predicted to do better, and the learner plays
$\widehat a_t$ (line~9). It then updates the oracle with the observed loss (lines~11--12).

\begin{algorithm}[H]
\caption{\textsc{FastCB.Smooth}: first-order $h$-smooth contextual bandits}
\label{alg:smooth}
\begin{algorithmic}[1]
\STATE \textbf{Input:} $h$, $\gamma\ge4/h$, sampling access to $\mu$, online log-loss
 regression oracle $\mathrm{Alg}_{\mathrm{KL}}$
\STATE \textbf{Initialize:} a fresh oracle.
\FOR{$t=1,\ldots,T$}
  \STATE Observe $x_t$ and obtain $\widehat f_t$.
  \STATE Compute $\widehat a_t\in\mathop{\mathrm{arg\,min}}_{a\in\mathcal A}
   \widehat f_t(x_t,a)$.
  \IF{$\widehat f_t(x_t,\widehat a_t)>0$}
    \STATE Draw $z\sim\mu$. Set $a_t=z$ with probability
     \begin{equation}
     w_t(z)=\frac{\widehat f_t(x_t,\widehat a_t)}
      {\widehat f_t(x_t,\widehat a_t)+\frac{\gamma h}{2}
      \bigl(\widehat f_t(x_t,z)-\widehat f_t(x_t,\widehat a_t)\bigr)}
      \label{eqn:w-smooth}
     \end{equation}
     and $a_t=\widehat a_t$ otherwise.
  \ELSE
    \STATE Set $w_t=0$ and $a_t=\widehat a_t$.
  \ENDIF
  \STATE Play $a_t$ and observe $\ell_t(a_t)$.
  \STATE Update the $\mathrm{Alg}_{\mathrm{KL}}$ oracle with $(x_t,a_t,\ell_t(a_t))$.
\ENDFOR
\end{algorithmic}
The distribution of $a_t$ is
$P_t=w_t\mu+\bigl(1-\int_{\mathcal A}w_t\,d\mu\bigr)\delta_{\widehat a_t}$.
\end{algorithm}

We prove that Algorithm~\ref{alg:smooth} enjoys a first-order regret guarantee in the following theorem:
\begin{theorem}[$h$-smooth first-order regret]
\label{thm:smooth-regret}
Under Assumptions~\ref{ass:realizability}--\ref{ass:smooth-access}, if $L_T^\star$ is known and
$\mathrm{Reg}_{\mathrm{KL}}(T)>0$, then Algorithm~\ref{alg:smooth} with
$\gamma=12/h+\sqrt{12L_T^\star/(h\,\mathrm{Reg}_{\mathrm{KL}}(T))}$ satisfies
\[
\mathrm{Reg}_T\lesssim
\sqrt{\frac{L_T^\star\,\mathrm{Reg}_{\mathrm{KL}}(T)}{h}}
+\frac{\mathrm{Reg}_{\mathrm{KL}}(T)}{h}.
\]
\end{theorem}

\textsc{FastCB.Smooth} needs to know $L_T^\star$ to achieve this first-order regret bound.
In Theorem~\ref{app:thm:smooth-adaptive} in Appendix~\ref{app:smooth-theorem}, we present a variant of it that achieves the same first-order regret bound without knowing $L_T^\star$.
The bound recovers FastCB for finite $\mathcal A$, uniform
$\mu$, and $h=1/|\mathcal A|$, and the bound $\sqrt{T\log|\mathcal F|/h}$ of
\citet{zhu2022contextuala}, since $L_T^\star\le T$. If the benchmark has small loss,
say $L_T^\star=O(1)$, our bound with Vovk's oracle is $O(\log|\mathcal F|/h)$, while that of
\citet{zhu2022contextuala} still grows with $T$.

\paragraph{Lower bound.}
We complement Theorem~\ref{thm:smooth-regret} with an instance-dependent lower bound, proved in Appendix~\ref{app:lower},
which matches it up to logarithmic factors for oracles with $\mathrm{Reg}_{\mathrm{KL}}(T)\le\log|\mathcal F|$.

\begin{theorem}[$h$-smooth lower bound]
\label{thm:smooth-lower}
Let $\mathcal A=[0,1]$ with uniform $\mu$. For any $h\in(0,1/2]$, $N\ge1/h$,
$T\ge(1/h)\log_2N$, and $L\in[0,T]$, there is a class $\mathcal F$ with $|\mathcal F|\le N$
such that for every learner there is an environment satisfying
Assumption~\ref{ass:realizability} with $L_T^\star\le L$ on which
\[
\mathrm{Reg}_T\ge c\left(\sqrt{\frac{L\log N}{h\log(1/h)}}+\frac{\log N}{h\log(1/h)}\right),
\]
where $c>0$ is a universal constant.
\end{theorem}

\subsection{Analysis}
\label{sec:smooth-dec-proof}

By \eqref{eq:dec-reduction}, Theorem~\ref{thm:smooth-regret} follows from a per-round bound on the DEC
objective with $\mathcal Q=\mathcal Q_h$ (Lemma~\ref{lem:smooth-key}), which we prove by splitting the
per-round regret into three terms and bounding each (Appendix~\ref{app:smooth}). Fix a round $t\in\{1,\ldots,T\}$
and its context $x_t$, and drop both from the notation. Let $\widehat P:=\delta_{\widehat a}$, so
that $\langle\widehat P,\widehat f\rangle=\widehat f(\widehat a)$.

\begin{lemma}[First-order per-round bound]
\label{lem:smooth-key}
If $\gamma h\ge4$, then for every $f:\mathcal A\to[0,1]$ and $Q\in\mathcal Q_h$,
\begin{equation}
\langle P-Q,f\rangle-\gamma I_P(\widehat f,f)\lesssim\frac{\langle P,f\rangle}{\gamma h}.
\label{eq:smooth-key}
\end{equation}
\end{lemma}

\textbf{Concluding the proof of Theorem~\ref{thm:smooth-regret}.}
Since \eqref{eq:smooth-key} holds for every $Q\in\mathcal Q_h$,
$\mathrm{dec}_\gamma(P;\widehat f,f)\lesssim\langle P,f\rangle/(\gamma h)$. This bound scales with the
learner's loss, which makes the regret first-order. With $f=f^\star(x_t,\cdot)$,
\eqref{eq:dec-reduction} gives
$\mathrm{Reg}_T\lesssim(L_T^\star+\mathrm{Reg}_T)/(\gamma h)+\gamma\,\mathrm{Reg}_{\mathrm{KL}}(T)$,
and the choice of $\gamma$ balances the two terms (Appendix~\ref{app:smooth-theorem}).

To prove Lemma~\ref{lem:smooth-key}, we split $\langle P-Q,f\rangle$ as in
\citet[Proposition~4.3]{foster2023foundations}, with $\widehat P$ in place of the greedy action:
\begin{align}
\langle P-Q,f\rangle
&=\underbrace{\langle P-\widehat P,\widehat f\rangle}_{\text{greediness}}
+\underbrace{\langle P,f-\widehat f\rangle}_{\text{on-policy error}}\notag\\
&\quad+\underbrace{\langle\widehat P,\widehat f\rangle-\langle Q,f\rangle}_{\text{estimation error at the optimum}}.
\label{eq:smooth-decomposition}
\end{align}

\begin{lemma}[Greediness]
\label{lem:smooth-greedy}
$\langle P-\widehat P,\widehat f\rangle\le\frac2{\gamma h}\langle\widehat P,\widehat f\rangle$.
\end{lemma}

Lemma~\ref{lem:smooth-greedy} shows that the cost of exploration scales with the greedy
prediction $\widehat f(\widehat a)$. It follows from rearranging the definition of $w_t$ in Algorithm~\ref{alg:smooth}.

\begin{lemma}[On-policy error]
\label{lem:smooth-on-policy}
For every $f:\mathcal A\to[0,1]$,
$\langle P,f-\widehat f\rangle-\frac\gamma2I_P(\widehat f,f)\le\frac2\gamma\langle P,f\rangle$.
\end{lemma}

This is an analogue of the on-policy policy evaluation error bound for square loss regression in~\citet[][Proposition 4.3]{foster2023foundations}; here we analyze log-loss regression instead.

The estimation error at the optimum is the most challenging term, because $Q$ may put density $1/h$ where the learner rarely plays.
To lower bound $\langle Q,f\rangle$, we define the loss \emph{underestimator}
\begin{equation}
\widehat c(a):=\frac{\gamma h\,w(a)\,\widehat f(a)}{\gamma h\,w(a)+2}\le\widehat f(a),
\label{eqn:underest-smooth}
\end{equation}
which significantly shrinks $\widehat f$ where $w\ll2/(\gamma h)$, that is, where the learner explores much less
than a comparator in $\mathcal Q_h$ may play. Its name ``loss underestimator'' is motivated by the following lemma, which shows that $\widehat c$ can be directly plugged in for off-policy underestimation of any $h$-smooth policy $Q$:

\begin{lemma}[One-sided off-policy evaluation]
\label{lem:smooth-ope}
For every $f:\mathcal A\to[0,1]$ and $Q\in\mathcal Q_h$,
$\langle Q,f\rangle\ge\langle Q,\widehat c\rangle-\frac\gamma2I_P(\widehat f,f)$.
\end{lemma}

The proof applies Lemma~\ref{lem:pointwise-estimation-error} at each action
with $\beta=\gamma/2$ and $p=w(a)$. The density bound $q:=dQ/d\mu\le1/h$ lets us
lower bound the resulting prediction term by $q\,\widehat c$. We then
integrate against $\mu$ and use $P\ge w\mu$.

We are now ready to control the estimation error at the optimum.

\begin{lemma}[Estimation error at the optimum]
\label{lem:smooth-off-policy}
For every $f:\mathcal A\to[0,1]$ and $Q\in\mathcal Q_h$,
$\langle\widehat P,\widehat f\rangle-\langle Q,f\rangle\le\frac2{\gamma h}\langle\widehat P,\widehat f\rangle
+\frac\gamma2I_P(\widehat f,f)$.
\end{lemma}

\begin{proof}[Proof sketch]
If $\widehat f(\widehat a)=0$, the left-hand side is at most $0$, so for the rest of the proof sketch consider $\widehat f(\widehat a)>0$.
By Lemma~\ref{lem:smooth-ope}, the left-hand side is at most
\begin{align*}
&\langle\widehat P,\widehat f\rangle-\langle Q,\widehat c\rangle+\frac\gamma2I_P(\widehat f,f)\\
={}&\widehat f(\widehat a)-\langle Q,\widehat c\rangle+\frac\gamma2I_P(\widehat f,f).
\end{align*}
It suffices to show $\widehat c\ge\frac{\gamma h}{\gamma h+2}\widehat f(\widehat a)$ elementwise.
By the definitions of $\widehat c$ in \eqref{eqn:underest-smooth} and $w$ in \eqref{eqn:w-smooth},
\[
\widehat c(a)
=\frac{\widehat f(a)}{1+\frac2{\gamma h\,w(a)}}
=\frac{\widehat f(a)}{\frac2{\gamma h}+\frac{\widehat f(a)}{\widehat f(\widehat a)}}
\ge\frac{\widehat f(\widehat a)}{\frac2{\gamma h}+1},
\]
where the inequality holds because $z\mapsto\frac z{u+vz}$ is monotonically increasing when $u,v>0$ and $\widehat f(a)\ge\widehat f(\widehat a)$.
Averaging over $a\sim Q$ gives
\[
\widehat f(\widehat a)-\langle Q,\widehat c\rangle
\le\Bigl(1-\frac{\gamma h}{\gamma h+2}\Bigr)\widehat f(\widehat a)
\le\frac2{\gamma h}\widehat f(\widehat a).
\]
\end{proof}
Lemmas~\ref{lem:smooth-greedy}--\ref{lem:smooth-off-policy}
give Lemma~\ref{lem:smooth-key}.

\paragraph{On improper exploration.}
An acute reader may notice that our exploration rule is ``improper'': $P_t$ is not an $h$-smoothed distribution, especially given the mixture component concentrated on the greedy action $\widehat a_t$. A natural question is whether proper exploration, i.e., requiring $P_t$ to be an $h$-smoothed distribution, can achieve first-order regret bounds.
We show in Appendix~\ref{app:proper} that this is not possible:
Theorem~\ref{app:cor:proper-converse} shows that when $\mu$ is non-atomic, that is, no single action has positive probability under $\mu$, for every proper learner, there exist some instances, independent of its oracle, on which it has regret larger than the first-order rate by a factor of order $(hT)^{1/4}$, up to logarithmic
factors.

\section{First-Order Contextual Combinatorial Semi-Bandits}
\label{sec:ccsb}

\subsection{Algorithm and Regret Guarantee}
\label{sec:ccsb-alg}

We follow the design principle of \textsc{FastCB.Smooth} to propose Algorithm~\ref{alg:ccsb}, \textsc{FastCB.Comb}, in the contextual combinatorial semi-bandit setting.
At round $t$, the learner obtains the oracle's prediction $\widehat f_t$ and the greedy
combinatorial action $\widehat s_t=\arg\min_{s\in\mathcal S}\langle s,\widehat f_t(x_t,\cdot)\rangle$, with ties
broken arbitrarily (line~4). For each arm $a$, it also computes the best combinatorial action
$s_t^{(a)}$ that contains $a$ (lines~5--6).
Formally, $s_t^{(a)}\in\arg\min_{s\in\mathcal S:\,a\in s}\langle s,\widehat f_t(x_t,\cdot)\rangle$, the combinatorial action with the smallest predicted loss among those that contain $a$. Appendix~\ref{app:ccsb} shows that computing it takes one call to the linear optimization oracle in  Assumption~\ref{ass:ccsb-access}, so it is efficient. If $\langle\widehat s_t,\widehat f_t(x_t,\cdot)\rangle>0$, it draws an
anchor arm $a_t$ from \eqref{eq:ccsb-distribution} and plays $s_t=s_t^{(a_t)}$ (lines~8, 12, and~13).
This is FastCB's reweighted inverse gap weighting over the $A$ arms, with $\gamma/4$ in place of
$\gamma$ and the predicted loss of $s_t^{(a)}$ in place of that of arm $a$. This results in the learner
exploring arms whose best combinatorial action is predicted to be near-optimal. If
$\langle\widehat s_t,\widehat f_t(x_t,\cdot)\rangle=0$, no combinatorial action is predicted to do better, and the
learner plays $\widehat s_t$ (line~10).
It then updates the online regression oracle using the new loss feedback $(\ell_t(a): a \in s_t)$ (line~14).

\begin{algorithm}[!t]
\caption{\textsc{FastCB.Comb}: first-order contextual combinatorial semi-bandits}
\label{alg:ccsb}
\begin{algorithmic}[1]
\STATE \textbf{Input:} $\gamma\ge8A$, optimization access in
 Assumption~\ref{ass:ccsb-access}, weighted online log-loss oracle $\mathrm{Alg}_{\mathrm{KL}}$.
\STATE \textbf{Initialize:} a fresh oracle.
\FOR{$t=1,\ldots,T$}
  \STATE Observe $x_t$, obtain $\widehat f_t$, and compute $\widehat s_t:=\arg\min_{s\in\mathcal S}\langle s,\widehat f_t(x_t,\cdot)\rangle$.
  \STATE Set $s_t^{(a)}=\widehat s_t$ for $a\in\widehat s_t$ and fix any $\widehat a_t\in\widehat s_t$.
  \STATE Compute $s_t^{(a)}\in\arg\min_{s\in\mathcal S:\,a\in s}\langle s,\widehat f_t(x_t,\cdot)\rangle$ for each $a\notin\widehat s_t$.

  \IF{$\langle\widehat s_t,\widehat f_t(x_t,\cdot)\rangle>0$}
    \STATE
     Writing $\widehat f_t$ for $\widehat f_t(x_t,\cdot)$, set
     \begin{equation}
     p_{\mathrm{anc},t}(a)=
     \frac{\langle\widehat s_t,\widehat f_t\rangle}
      {A\langle\widehat s_t,\widehat f_t\rangle+\frac\gamma4
      \langle s_t^{(a)}-\widehat s_t,\widehat f_t\rangle}
     \label{eq:ccsb-distribution}
     \end{equation}
     for $a\ne\widehat a_t$, and $p_{\mathrm{anc},t}(\widehat a_t)=1-\sum_{a\ne\widehat a_t}p_{\mathrm{anc},t}(a)$.
  \ELSE
    \STATE Set $p_{\mathrm{anc},t}=\delta_{\widehat a_t}$.
  \ENDIF
  \STATE Draw $a_t\sim p_{\mathrm{anc},t}$ and set $s_t=s_t^{(a_t)}$.
  \STATE Play $s_t$ and observe $\ell_t(a)$ for all $a\in s_t$.
  \STATE
     Update the oracle with the weights
     \begin{equation}
     \alpha_t(a)=\frac12\mathbf1\{a=a_t\}+\frac{s_t(a)}{2|s_t|}.
     \label{eq:ccsb-weights}
     \end{equation}
\ENDFOR
\end{algorithmic}
\end{algorithm}

A natural idea is to instead use a batch-mode log-loss regression oracle, which is scored on the log losses of all selected arms. Indeed,
we can turn the oracle in Assumption~\ref{ass:smooth-log-loss-oracle} into
a batch-mode oracle in a black-box manner~\cite{joulani13online}, which has a regret bound of $M\,\mathrm{Reg}_{\mathrm{KL}}(T)$ over $T$ batches of size $M$.\footnote{\citet{joulani13online} predict each arm of a batch with a different copy of the oracle, while our analysis uses one predictor $\widehat f_t$ per round.}
With this oracle, it is possible to prove that the algorithm has regret of
order $\sqrt{AML_T^\star\log|\mathcal F|}+AM\log|\mathcal F|$ (Proposition~\ref{app:prop:batch-rate}), which is a first-order regret guarantee but yields
a worst-case regret of $\sqrt{AM^2 T \log|\mathcal F|}+AM\log|\mathcal F|$ (when $L_T^\star = M T$), worse than the minimax-optimal rate $\sqrt{AM T \log|\mathcal F|}$~\cite{qin2026optimal}.
Appendix~\ref{app:unweighted-oracle} shows that the batch oracle does not improve the DEC objective enough to remove this
$\sqrt M$ factor.

\paragraph{Optimal first-order regret bound through a weighted log-loss regression oracle.}
\label{sec:ccsb-oracle}
To achieve optimal first-order regret guarantee, we instead let the learner split a total weight of one over the selected arms (line~14) and require the regression oracle to minimize the \emph{weighted} cumulative log loss of the $\widehat f_t$ predictions:

\begin{assumption}[Weighted batch-mode online log-loss oracle]
\label{ass:ccsb-log-loss-oracle}
At each round $t$, the oracle produces one predictor $\widehat f_t$ using past observations. Before observing the losses
of arms in $s_t$, it also receives weights $\alpha_t(a)\ge0$ with $\sum_{a\in s_t}\alpha_t(a)=1$. For every
(possibly adaptively chosen) sequence of contexts, combinatorial actions, losses, and such weights, the oracle guarantees
\begin{equation}
\label{eq:oracle-guarantee}
\begin{aligned}
&\sum_{t=1}^{T}\sum_{a\in s_t}\alpha_t(a)\,
  \ell_{\log}\!\left(\widehat f_t(x_t,a),\ell_t(a)\right)\\
&{}-\inf_{f\in\mathcal F}\sum_{t=1}^{T}\sum_{a\in s_t}\alpha_t(a)\,
  \ell_{\log}\!\left(f(x_t,a),\ell_t(a)\right)
  \le\mathrm{Reg}_{\mathrm{KL}}(T).
\end{aligned}
\end{equation}
\end{assumption}

Any unweighted online log-loss regression oracle with regret guarantee $\mathrm{Reg}_{\mathrm{KL}}(T)$ can be converted to a weighted log-loss regression oracle as follows.
At each round, draw one arm $a_t'\sim\alpha_t$ and feed only $(x_t,a_t',\ell_t(a_t'))$ to the unweighted oracle. The expected weighted log-loss regret against $f^\star$ is then also at most $\mathrm{Reg}_{\mathrm{KL}}(T)$; we defer the detailed justifications to  Proposition~\ref{app:prop:single-label}.

We prove that Algorithm~\ref{alg:ccsb} enjoys a first-order regret guarantee in the following theorem:
\begin{theorem}[CCSB first-order regret]
\label{thm:ccsb-regret}
Under Assumptions~\ref{ass:realizability}, \ref{ass:ccsb-access},
and~\ref{ass:ccsb-log-loss-oracle}, if $L_T^\star$ is known and $\mathrm{Reg}_{\mathrm{KL}}(T)>0$, then
Algorithm~\ref{alg:ccsb} with $\gamma=24A+\sqrt{24AL_T^\star/\mathrm{Reg}_{\mathrm{KL}}(T)}$
satisfies
\[
\mathrm{Reg}_T\lesssim
\sqrt{AL_T^\star\,\mathrm{Reg}_{\mathrm{KL}}(T)}+A\,\mathrm{Reg}_{\mathrm{KL}}(T).
\]
\end{theorem}

\textsc{FastCB.Comb} needs to know $L_T^\star$ to achieve this first-order regret bound.
In Theorem~\ref{app:thm:ccsb-adaptive} in Appendix~\ref{app:ccsb-theorem}, we present a variant of it that achieves the same first-order regret bound without knowing $L_T^\star$.
For finite $\mathcal F$, the bound recovers the
worst-case rate $\sqrt{AMT\log|\mathcal F|}$ of \citet[Corollary~2]{qin2026optimal}, since
$L_T^\star\le MT$. Each round makes at most $A+1$ calls to the linear optimization oracle of
Assumption~\ref{ass:ccsb-access} (Appendix~\ref{app:ccsb}).

\paragraph{Lower bound.}
As in Section~\ref{sec:smooth}, we complement Theorem~\ref{thm:ccsb-regret} with a lower bound, proved in
Appendix~\ref{app:lower}, which matches it up to logarithmic factors for oracles with
$\mathrm{Reg}_{\mathrm{KL}}(T)\le\log|\mathcal F|$.

\begin{theorem}[CCSB lower bound]
\label{thm:ccsb-lower}
For any $A\ge2M\ge2$ with $A/M\in\mathbb N$, $N\ge A/M$, $T\ge(A/M)\log_2N$, and
$L\in[0,MT]$, there is a CCSB problem with $A$ arms and combinatorial actions of size $M$, and a
class $\mathcal F$ with $|\mathcal F|\le N$, such that for every learner there is an environment
satisfying Assumption~\ref{ass:realizability} with $L_T^\star\le L$ on which
\[
\mathrm{Reg}_T\ge c\left(\sqrt{\frac{AL\log N}{\log(A/M)}}+\frac{A\log N}{\log(A/M)}\right),
\]
where $c>0$ is a universal constant.
\end{theorem}

\subsection{Analysis}
\label{sec:ccsb-dec-proof}

As in Section~\ref{sec:smooth-dec-proof}, Theorem~\ref{thm:ccsb-regret} follows from a per-round bound
on the DEC objective (Lemma~\ref{thm:ccsb-dec}), which we prove by splitting the per-round regret into
three terms and bounding each (Appendix~\ref{app:ccsb}). Fix a round $t\in\{1,\ldots,T\}$ and
its context $x_t$, and drop both from the notation.
The learner plays $s^{(b)}$ with probability $p_{\mathrm{anc}}(b)$, so arm $a$ is selected with marginal probability
\[
\bar p(a):=\mathbb E[s(a)]=\sum_{b\in\mathcal A}p_{\mathrm{anc}}(b)\,s^{(b)}(a).
\]
By linearity of expectation, the learner's expected loss at this round is $\langle\bar p,f^\star\rangle$. The oracle weights \eqref{eq:ccsb-weights} have expectation
\begin{equation}
\begin{aligned}
\pi(a)&:=\mathbb E[\alpha(a)]\\
&=\frac12p_{\mathrm{anc}}(a)
 +\frac12\sum_{b\in\mathcal A}p_{\mathrm{anc}}(b)\frac{s^{(b)}(a)}{|s^{(b)}|}\\
&\ge\frac12p_{\mathrm{anc}}(a)+\frac{\bar p(a)}{2M},
\end{aligned}
\label{eq:ccsb-coverage}
\end{equation}
where the inequality follows from $|s^{(b)}|\le M$.
The information gain of the log-loss regression oracle under $\pi$ is
\begin{equation}
I_{\pi}(\widehat f,f):=\sum_{a\in\mathcal A}\pi(a)
 \bigl(\sqrt{\widehat f(a)}-\sqrt{f(a)}\bigr)^2.
\label{eq:ccsb-information}
\end{equation}
A natural generalization of the DEC objective~\eqref{eq:dec-definition} to the CCSB setting is therefore
$\mathrm{dec}_\gamma(p_{\mathrm{anc}};\widehat f,f):=\sup_{q\in\mathcal S}\langle\bar p-q,f\rangle-\gamma I_{\pi}(\widehat f,f)$,
with the selection probabilities in place of $P$ and the oracle weights in the information.

Worst-case DEC analyses bound the DEC objective by a quantity that does not depend on the learner's loss, such as $O(A/\gamma)$ for \textsc{SquareCB.Comb}~\citep{qin2026optimal}, and therefore give regret that grows with $T$ even when $L_T^\star$ is small.
The following lemma, which provides an adaptive bound on the DEC objective, is key to obtaining our first-order regret bound in Theorem~\ref{thm:ccsb-regret}.

\begin{lemma}[First-order per-round bound]
\label{thm:ccsb-dec}
If $\gamma\ge8A$, then for every $f:\mathcal A\to[0,1]$ and $q\in\mathcal S$,
\begin{equation}
\langle\bar p-q,f\rangle-\gamma I_{\pi}(\widehat f,f)\lesssim\frac{A\langle\bar p,f\rangle}{\gamma}.
\label{eq:ccsb-dec-policy}
\end{equation}
\end{lemma}

\textbf{Concluding the proof of Theorem~\ref{thm:ccsb-regret}.} Since \eqref{eq:ccsb-dec-policy} holds for every $q\in\mathcal S$,
$\mathrm{dec}_\gamma(p_{\mathrm{anc}};\widehat f,f)\lesssim A\langle\bar p,f\rangle/\gamma$, which scales with the
learner's loss. With $f=f^\star(x_t,\cdot)$, the analog of \eqref{eq:dec-reduction} with the
information bound of Appendix~\ref{app:info-bounds} gives
$\mathrm{Reg}_T\lesssim A(L_T^\star+\mathrm{Reg}_T)/\gamma+\gamma\,\mathrm{Reg}_{\mathrm{KL}}(T)$, and
the choice of $\gamma$ balances the two terms (Appendix~\ref{app:ccsb-theorem}).

To prove Lemma~\ref{thm:ccsb-dec}, we split $\langle\bar p-q,f\rangle$ similar to
Section~\ref{sec:smooth-dec-proof}, now with the greedy combinatorial action $\widehat s$ in place of
$\widehat P$:
\begin{align}
\langle\bar p-q,f\rangle
&=\underbrace{\langle\bar p-\widehat s,\widehat f\rangle}_{\text{greediness}}
+\underbrace{\langle\bar p,f-\widehat f\rangle}_{\text{on-policy error}}\notag\\
&\quad+\underbrace{\langle\widehat s,\widehat f\rangle-\langle q,f\rangle}_{\text{estimation error at the optimum}}.
\label{eq:ccsb-decomposition}
\end{align}

We bound the greediness and on-policy error terms similarly to Section~\ref{sec:smooth-dec-proof}; see Lemmas~\ref{lem:ccsb-greedy} and~\ref{lem:ccsb-on-policy} in Appendix~\ref{app:ccsb-lemmas} for details.

In the estimation error at the optimum, the comparator $q$ may contain arms that the learner rarely selects. To handle this, we first lower bound $\langle q,f\rangle$.
Similar to the loss underestimator defined in Section~\ref{sec:smooth},
we define the loss underestimator for
$\langle\widehat s,\widehat f\rangle>0$,
\[
\widehat c(a):=\frac{\gamma\,\pi(a)\,\widehat f(a)}{\gamma\,\pi(a)+2}\le\widehat f(a),
\]
which shrinks $\widehat f$ on arms with small $\pi$. The following lemma shows that $\widehat c$ can be used for off-policy underestimation of the loss of any combinatorial action $q$:

\begin{lemma}[One-sided off-policy evaluation]
\label{lem:ccsb-ope}
For every $f:\mathcal A\to[0,1]$ and $q\in\mathcal S$,
$\langle q,f\rangle\ge\langle q,\widehat c\rangle-\frac\gamma2I_{\pi}(\widehat f,f)$.
\end{lemma}

The proof is almost identical to that of Lemma~\ref{lem:smooth-ope}.

\begin{lemma}[Estimation error at the optimum]
\label{lem:ccsb-optimum}
For every $f:\mathcal A\to[0,1]$ and $q\in\mathcal S$,
$\langle\widehat s,\widehat f\rangle-\langle q,f\rangle\le\frac{4A}{\gamma}\langle\widehat s,\widehat f\rangle
+\frac\gamma2I_{\pi}(\widehat f,f)$.
\end{lemma}

The proof of Lemma~\ref{lem:ccsb-optimum} follows the same outline as that of
Lemma~\ref{lem:smooth-off-policy}. By Lemma~\ref{lem:ccsb-ope}, we upper bound the left-hand side by
\[
\langle\widehat s,\widehat f\rangle-\langle q,\widehat c\rangle+\frac\gamma2I_{\pi}(\widehat f,f),
\]
and for every $a$ \emph{in the support of $q$}, we have
\[
\widehat c(a)\ge\frac{\widehat f(a)}{\frac{4A}{\gamma}+\frac{\langle q,\widehat f\rangle}{\langle\widehat s,\widehat f\rangle}}
\]
by $\pi\ge p_{\mathrm{anc}}/2$, the definition of $p_{\mathrm{anc}}$ in \eqref{eq:ccsb-distribution}, and $\langle s^{(a)},\widehat f\rangle\le\langle q,\widehat f\rangle$, which implies
\[
\langle q,\widehat c\rangle\ge\frac{\langle q,\widehat f\rangle}{\frac{4A}{\gamma}+\frac{\langle q,\widehat f\rangle}{\langle\widehat s,\widehat f\rangle}}
\ge\frac{\langle\widehat s,\widehat f\rangle}{\frac{4A}{\gamma}+1},
\]
where the second inequality holds because $z\mapsto\frac z{u+vz}$ is monotonically increasing when $u,v>0$ and $\langle q,\widehat f\rangle\ge\langle\widehat s,\widehat f\rangle$. We defer the full proof to Appendix~\ref{app:ccsb-lemmas}.

\section{Experiments}
\label{sec:experiments}

We run two synthetic experiments with a fixed context, one for each setting.
They test whether adapting exploration to the observed loss lowers regret when $L_T^\star$ is small.
Appendix~\ref{app:experiments} gives the full settings and results, including the regret curves.

\paragraph{$m$-set.}
We use a low-loss variant of the $m$-set instance of \citet[Appendix~G.1]{qin2026optimal}, with $A=10$ Bernoulli-loss arms.
Each combinatorial action selects exactly $m$ arms, for $m\in\{1,\dots,9\}$, so $M=m$.
We set the expected loss of $m$ random arms in $[A]$ to $\epsilon\in\{0,0.01,0.1\}$, whereas the other arms take larger mean losses from the original instance.
Thus, $L_T^\star=m\epsilon T$.
For the log-loss regression oracle, we maintain a Krichevsky--Trofimov (KT) mean estimator for each arm \citep{krichevsky81theperformance}, which is known to have regret at most $\frac12\log T+\log2$ per arm when every weight is one \citep[Theorem~9.4]{cesa-bianchi06prediction}.
We compare \textsc{FastCB.Comb} (Algorithm~\ref{alg:ccsb}) with \textsc{SquareCB.Comb} \citep{qin2026optimal}, which also uses the same regression oracle.
We also compare it with two of their baselines, \textsc{VCEE} \citep{krishnamurthy2016contextual} and $\varepsilon$-greedy \citep{langford2007epoch}.

\paragraph{$h$-smooth.}
We use the action space $\mathcal A=[0,1]$, with uniform base measure $\mu$ and $h=0.1$.
The mean loss is a logistic bowl or a capped parabola, with minimum value $\epsilon$ at location $\theta$:
\begin{align*}
\text{L10:}\quad f^\star(a)&=\sigma\big(\operatorname{logit}(\epsilon)+10(a-\theta)^2\big),\\
\text{P4:}\quad f^\star(a)&=\min\{1,\ \epsilon+4(a-\theta)^2\},
\end{align*}
where $\sigma$ is the logistic function.
We let $\theta\in\{0.3,0.7\}$ and $\epsilon\in\{0.01,0.02,0.05,0.1,0.5\}$.
Thus, $L_T^\star\asymp\epsilon T$.
We compare \textsc{FastCB.Smooth} (Algorithm~\ref{alg:smooth}) to \textsc{SmoothIGW} \citep{zhu2022contextuala}, $\varepsilon$-greedy, and \mbox{\textsc{ContinuousEXP4}} \citep{krishnamurthy2020contextual}.
Every algorithm (except \mbox{\textsc{ContinuousEXP4}}) is tested with \textsc{EWA} over a finite set of curves and \textsc{ERM} on log loss separately.

\paragraph{Protocol.}
We set the exploration coefficient $\gamma_0=1$ for every method that has one.
We run every combination of the settings above.
In the $m$-set experiment, each combination has 20 runs of $T=1{,}000$ rounds.
In the $h$-smooth experiment, each has 10 runs of $T=10{,}000$ rounds.
Pooling the two values of $\theta$ gives 20 runs for each pair of curve and $\epsilon$.
We report the mean pseudo-regret over these runs.

\begin{figure}[t]
\centering
\includegraphics[width=\columnwidth]{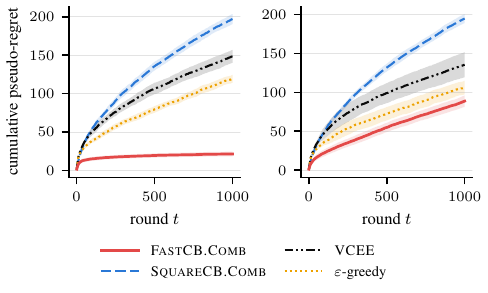}
\caption{Cumulative pseudo-regret in the $m$-set experiment for $m=5$, at $\epsilon=0$ (left) and $\epsilon=0.1$ (right). Curves are means over 20 runs. Bands are pointwise 95\% confidence intervals.
}
\label{fig:main-mset}
\end{figure}

\begin{figure}[t]
\centering
\includegraphics[width=\columnwidth]{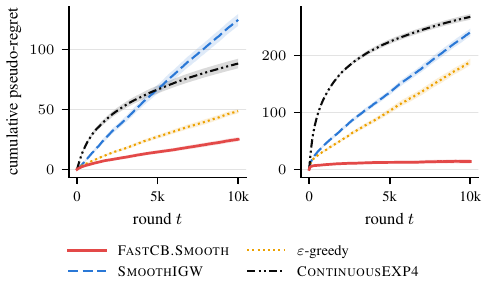}
\caption{Cumulative pseudo-regret in the $h$-smooth experiment with the \textsc{EWA} oracle on L10 (left) and P4 (right), at $\epsilon=0.01$. Curves are means over 20 runs. Bands are pointwise 95\% confidence intervals.
}
\label{fig:main-hsmooth}
\end{figure}

\paragraph{Results.}
In the $m$-set experiment, our algorithm has the lowest mean regret for every $m$ and $\epsilon$ (Table~\ref{tab:exp-mset}).
In the $h$-smooth experiment, it has the lowest regret in all four cases at $\epsilon\le0.02$, in three at $\epsilon=0.05$, in one at $\epsilon=0.1$, and the highest at $\epsilon=0.5$ (Table~\ref{tab:exp-hsmooth}).
Its acceptance probability grows with the predicted minimum loss, so it explores more when that loss is large.
In both experiments, our regret grows with $\epsilon$ much faster than that of \textsc{SquareCB.Comb} or \textsc{SmoothIGW}.
So our algorithms help most when $L_T^\star$ is small, which is the regime that Theorems~\ref{thm:smooth-regret} and~\ref{thm:ccsb-regret} target.
Figures~\ref{fig:main-mset} and~\ref{fig:main-hsmooth} show the regret curves for $m=5$ and for $\epsilon=0.01$.

\section{Discussion}
\label{sec:discussion}
We give oracle-efficient first-order algorithms for contextual bandits with continuous and
combinatorial actions, with lower bounds that match up to logarithmic factors. Our key contribution is to design exploration rules that enjoys an adaptive bound on the DEC objective. Unlike a worst-case bound, it scales with the learner's loss, which makes the regret first-order.

For future work, we are interested in the following questions.
Can a first-order algorithm adapt to every $h$-smoothed benchmark at once, instead of being tuned to a single $h$?
Can our algorithms be extended to approximate optimization, or to offline regression oracles~\citep{qin2026taming}?
In Appendix~\ref{app:nef-obstruction}, we show that for some losses whose variance is much smaller than their mean, and for some predictions, no exploration distribution bounds the DEC objective at the scale of the variance at the best arm. So our per-round analysis does not extend directly to second-order regret. This motivates the question of whether second-order regret can be obtained in these settings through a different analysis.

\section*{AI Methodology Statement}
The authors used Claude Opus 5, Claude Opus 5.5, Codex, and GPT-6.3 Astra to assist with proof development, including exploring proof strategies and deriving technical arguments for intermediate conjectures formulated by the authors.
All mathematical arguments were subsequently verified and simplified by the authors.
The authors used Claude Code to write the experiment code.
The authors take full responsibility for the content of the paper.

\bibliographystyle{abbrvnat}
\bibliography{references}

\clearpage

\clearpage
\appendix
\onecolumn
\let\addcontentsline\appendixaddcontentsline
\pdfbookmark[0]{Appendix}{combined-appendix}
\section*{Appendix}
\label{appendix:start}
\setcounter{tocdepth}{2}
\renewcommand{\contentsname}{Appendix Contents}
\tableofcontents
\bigskip
\numberwithin{equation}{section}
\renewcommand{\theHequation}{\thesection.\arabic{equation}}
\theoremstyle{plain}\providecommand{\restatedname}{}\newtheorem*{restated}{\protect\restatedname}

\section{Comparison with Related Work}
\label{app:related}

Table~\ref{tab:related-comparison} compares our results with the most related prior
works.

\begin{table}[h]
\centering
\small
\setlength{\tabcolsep}{5pt}
\begin{tabular}{@{}llll@{}}
\toprule
Algorithm & Setting & Oracle & Regret (finite $\mathcal F$)\\
\midrule
FastCB \citep{foster2021efficient} & $K$ actions & Log loss
& $O(\sqrt{KL_T^\star\log|\mathcal F|}+K\log|\mathcal F|)$\\
SmoothIGW \citep{zhu2022contextuala} & $h$-smooth & Square loss
& $\tilde O(\sqrt{T\log|\mathcal F|/h})$\\
Algorithm~\ref{alg:smooth} (Theorem~\ref{thm:smooth-regret}) & $h$-smooth & Log loss
& $O(\sqrt{L_T^\star\log|\mathcal F|/h}+\log|\mathcal F|/h)$\\
SquareCB.Comb \citep{qin2026optimal} & Combinatorial & Square loss
& $\tilde O(\sqrt{MAT\log|\mathcal F|})$\\
Algorithm~\ref{alg:ccsb} (Theorem~\ref{thm:ccsb-regret}) & Combinatorial & Weighted log loss
& $O(\sqrt{AL_T^\star\log|\mathcal F|}+A\log|\mathcal F|)$\\
\bottomrule
\end{tabular}
\caption{Comparison with the most related prior works. $L_T^\star$ is the expected cumulative
loss of the benchmark, $K$ is the number of actions, $A$ is the number of arms, and $M$ is the
maximum number of arms in a combinatorial action. $\tilde O$ hides logarithmic factors.}
\label{tab:related-comparison}
\end{table}

\section{Proofs for \texorpdfstring{$h$}{h}-Smooth Contextual Bandits}
\label{app:smooth}

This appendix proves Theorem~\ref{thm:smooth-regret}. Appendix~\ref{app:smooth-theorem} derives
it from Lemma~\ref{lem:smooth-key}, which bounds the DEC objective in each round, and gives a version
that does not need to know $L_T^\star$.
Appendix~\ref{app:smooth-dec} proves Lemma~\ref{lem:smooth-key} by splitting the per-round regret
into three terms. Appendix~\ref{app:smooth-lemmas} bounds each term.

\paragraph{Single-round notation.}
For each round $t$, let $f_t^\star:=f^\star(x_t,\cdot)$ and let $I_t:=I_{P_t}(\widehat f_t,f_t^\star)$ be the information gain of the regression oracle at round $t$.
In Appendices~\ref{app:smooth-dec} and~\ref{app:smooth-lemmas}, we fix a round $t$ and its context
$x_t$ and drop both from the notation, so that, for example, $\widehat f$ and $P$ stand for
$\widehat f_t(x_t,\cdot)$ and $P_t$. Let
$\widehat P:=\delta_{\widehat a}$ be the greedy distribution, so that
$\langle\widehat P,\widehat f\rangle=\widehat f(\widehat a)$.

If $\langle\widehat P,\widehat f\rangle=\widehat f(\widehat a)=0$, Algorithm~\ref{alg:smooth} plays $P=\widehat P$.
Otherwise, it plays
\[
P=w\mu+\Bigl(1-\int_{\mathcal A}w\,d\mu\Bigr)\widehat P,
\qquad
w(a)=\frac{\langle\widehat P,\widehat f\rangle}
{\langle\widehat P,\widehat f\rangle+\frac{\gamma h}{2}\bigl(\widehat f(a)-\langle\widehat P,\widehat f\rangle\bigr)},
\]
as in Algorithm~\ref{alg:smooth}. Since $\widehat a$ minimizes
$\widehat f$, the gap $\widehat f(a)-\langle\widehat P,\widehat f\rangle$ is nonnegative, so
$0<w\le1$. Hence $P$ is a probability measure and $P\ge w\mu$.

For $Q\in\mathcal Q_h$, let $q:=dQ/d\mu$, chosen with $0\le q\le1/h$. When
$\langle\widehat P,\widehat f\rangle>0$, define the \emph{underestimator}
\[
\widehat c(a):=\frac{\gamma h\,w(a)\,\widehat f(a)}{\gamma h\,w(a)+2}\le\widehat f(a).
\]
It shrinks the prediction where $w\ll2/(\gamma h)$, that is, where the learner explores much less
than a comparator in $\mathcal Q_h$ may play.

We introduce an elementary algebraic lemma here, which will serve as the basis of the proofs of later policy evaluation lemmas.
\begin{lemma}
\label{lem:pointwise-estimation-error}
Let $p,\beta>0$, $q\ge0$, and $g,\widehat g\ge0$. Then
\[
q(\widehat g-g)
\le \frac{\widehat g\,q^2}{\beta p+q}
+\beta p(\sqrt g-\sqrt{\widehat g})^2.
\]
If also $q<\beta p$, then
\[
q(g-\widehat g)
\le \frac{\widehat g\,q^2}{\beta p-q}
+\beta p(\sqrt g-\sqrt{\widehat g})^2.
\]
\end{lemma}

\begin{proof}
Define the convex penalty $\Phi(g)=\beta p(\sqrt g-\sqrt{\widehat g})^2$
for $g\ge0$, and set $\Phi(g)=+\infty$ for $g<0$.

Allow $q$ to be signed for now. By Fenchel--Young,
\[
q(\widehat g-g)=q\widehat g-qg
\le q\widehat g+\Phi(g)+\Phi^*(-q).
\]
To compute the conjugate, start from its definition and set $x=\sqrt g$.
\begin{align*}
\Phi^*(z)
&=\sup_{g\ge0}\bigl\{zg-\beta p(\sqrt g-\sqrt{\widehat g})^2\bigr\}\\
&=\sup_{x\ge0}\bigl\{zx^2-\beta p(x-\sqrt{\widehat g})^2\bigr\}.
\end{align*}
For $z<\beta p$, the quadratic is concave and attains its maximum at
$x=\beta p\sqrt{\widehat g}/(\beta p-z)$. This point is nonnegative,
and evaluating the quadratic there gives
\[
\Phi^*(z)=\frac{\beta p\,\widehat g\,z}{\beta p-z}.
\]
Substituting $z=-q$ into the Fenchel--Young bound gives, for every $q>-\beta p$,
\[
q(\widehat g-g)\le \Phi(g)+\frac{\widehat g\,q^2}{\beta p+q}.
\]
Taking $q>0$ gives the first inequality, with $q=0$ immediate.
Replacing $q$ by $-q$ gives the second inequality for $0<q<\beta p$,
again with $q=0$ immediate.
\end{proof}

\subsection{Final Regret Bounds}
\label{app:smooth-theorem}

\renewcommand{\restatedname}{Theorem~\ref{thm:smooth-regret}}
\begin{restated}[$h$-smooth first-order regret]
Under Assumptions~\ref{ass:realizability} (realizability), \ref{ass:smooth-log-loss-oracle} (online log-loss oracle),
and~\ref{ass:smooth-access} (sampling and minimization), suppose that $L_T^\star$ is known and
$\mathrm{Reg}_{\mathrm{KL}}(T)>0$. Algorithm~\ref{alg:smooth} with
$\gamma=12/h+\sqrt{12L_T^\star/(h\,\mathrm{Reg}_{\mathrm{KL}}(T))}$ satisfies
\[
\mathrm{Reg}_T\le
3\sqrt{\frac{12L_T^\star\,\mathrm{Reg}_{\mathrm{KL}}(T)}{h}}
+\frac{24\,\mathrm{Reg}_{\mathrm{KL}}(T)}{h}.
\]
\end{restated}

\begin{proof}
Since $\gamma h\ge12$, taking the supremum over $Q\in\mathcal Q_h$ in Lemma~\ref{lem:smooth-key} with $f=f_t^\star$ gives
\[
\langle P_t,f_t^\star\rangle-\mathrm{Smooth}_h(x_t)
\le\frac6{\gamma h}\langle P_t,f_t^\star\rangle+\gamma I_t,
\]
where $I_t$ is the information gain of the regression oracle at round $t$.
By Assumption~\ref{ass:realizability},
$\mathbb E[\sum_t\langle P_t,f_t^\star\rangle]=\mathbb E[\sum_t\ell_t(a_t)]=L_T^\star+\mathrm{Reg}_T$,
while $\mathbb E[\sum_t\mathrm{Smooth}_h(x_t)]=L_T^\star$. Summing over rounds, taking expectations,
and applying Lemma~\ref{app:lem:info-bound},
\[
\mathrm{Reg}_T\le\frac6{\gamma h}\bigl(L_T^\star+\mathrm{Reg}_T\bigr)+\gamma\,\mathrm{Reg}_{\mathrm{KL}}(T).
\]
Since $\gamma h\ge12$, this gives
\begin{align*}
\mathrm{Reg}_T
&\le\frac{12}{\gamma h}L_T^\star+2\gamma\,\mathrm{Reg}_{\mathrm{KL}}(T)\\
&\le\sqrt{\frac{12L_T^\star\,\mathrm{Reg}_{\mathrm{KL}}(T)}h}
+\Bigl(\frac{24\,\mathrm{Reg}_{\mathrm{KL}}(T)}h+2\sqrt{\frac{12L_T^\star\,\mathrm{Reg}_{\mathrm{KL}}(T)}h}\Bigr),
\end{align*}
where the second inequality uses $\gamma\ge\sqrt{12L_T^\star/(h\,\mathrm{Reg}_{\mathrm{KL}}(T))}$ in the first
term and the value of $\gamma$ in the second.
\end{proof}

Theorem~\ref{thm:smooth-regret} needs $L_T^\star$ to tune $\gamma$. The following theorem removes this requirement by analyzing an adaptive variant of Alg.~\ref{alg:smooth} that chooses $\gamma$'s in a time-varying manner from the observed losses, which also achieves first-order regret bounds, at the cost of constant factors.

\begin{theorem}[$h$-smooth regret under adaptive tuning]
\label{app:thm:smooth-adaptive}
Under Assumptions~\ref{ass:realizability}, \ref{ass:smooth-log-loss-oracle},
and~\ref{ass:smooth-access}, run Algorithm~\ref{alg:smooth} with $\gamma$ replaced at round $t$ by
$\gamma_t=\sqrt{36/h^2+6\sum_{\tau<t}\ell_\tau(a_\tau)/(h(\mathrm{Reg}_{\mathrm{KL}}(T)+1))}$. Then,
without knowledge of $L_T^\star$,
\[
\mathrm{Reg}_T
\le4\sqrt{\frac{6(\mathrm{Reg}_{\mathrm{KL}}(T)+1)L_T^\star}{h}}
+\frac{120(\mathrm{Reg}_{\mathrm{KL}}(T)+1)}{h}.
\]
\end{theorem}
\begin{proof}
Since $\gamma_th\ge6\ge4$, taking the supremum over
$Q\in\mathcal Q_h$ in Lemma~\ref{lem:smooth-key} with $f=f_t^\star$ and $\gamma=\gamma_t$ gives
\[
\langle P_t,f_t^\star\rangle-\mathrm{Smooth}_h(x_t)
\le\frac6{\gamma_th}\langle P_t,f_t^\star\rangle+\gamma_tI_t.
\]
By Assumption~\ref{ass:realizability},
$\langle P_t,f_t^\star\rangle=\mathbb E[\ell_t(a_t)\mid\mathcal H_t]$, so the bound above is
condition \eqref{app:eq:adaptive-per-round} of Lemma~\ref{app:lem:adaptive-tuning} with $c=6/h$,
$Y_t=\ell_t(a_t)$, and $Z_t=\mathrm{Smooth}_h(x_t)$. The other hypotheses of
Lemma~\ref{app:lem:adaptive-tuning} also hold with $Y_{\max}=1\le c$: $Y_t\in[0,1]$,
$\mathbb E[\sum_tZ_t]=L_T^\star$, \eqref{app:eq:weighted-oracle} is
Assumption~\ref{ass:smooth-log-loss-oracle}, and \eqref{app:eq:adaptive-schedule} is the schedule
$\gamma_t$ above. Lemma~\ref{app:lem:adaptive-tuning} then completes the proof.
\end{proof}

\subsection{Per-Round Regret Bound}
\label{app:smooth-dec}

\renewcommand{\restatedname}{Lemma~\ref{lem:smooth-key}}
\begin{restated}[First-order per-round bound]
If $\gamma h\ge4$, then for every $f:\mathcal A\to[0,1]$ and $Q\in\mathcal Q_h$,
\begin{equation}
\langle P-Q,f\rangle-\gamma I_P(\widehat f,f)\le\frac{6}{\gamma h}\langle P,f\rangle.
\label{app:eq:smooth-key-learner}
\end{equation}
\end{restated}

\begin{proof}
We split the per-round regret at the greedy distribution:
\begin{equation}
\langle P-Q,f\rangle
=\underbrace{\langle P-\widehat P,\widehat f\rangle}_{\text{(I) greediness}}
+\underbrace{\langle P,f-\widehat f\rangle}_{\text{(II) on-policy error}}
+\underbrace{\langle\widehat P,\widehat f\rangle-\langle Q,f\rangle}_{\text{(III) estimation error at the optimum}}.
\label{app:eq:smooth-three-term}
\end{equation}
This follows the decomposition of \citet[Proposition~4.3]{foster2023foundations}, with the
greedy distribution $\widehat P$ in place of the greedy action. Lemmas~\ref{lem:smooth-greedy}, \ref{lem:smooth-on-policy},
and~\ref{lem:smooth-off-policy} below bound the three terms.

For \eqref{app:eq:smooth-key-learner}, since $\widehat a$ minimizes $\widehat f$, we have
$\langle\widehat P,\widehat f\rangle\le\langle P,\widehat f\rangle$. Hence
\begin{align*}
\langle P-Q,f\rangle
&\le\underbrace{\langle P,f-\widehat f\rangle}_{\text{(II)}}+\frac4{\gamma h}\langle P,\widehat f\rangle
+\frac\gamma2I_P(\widehat f,f)
&&\text{(by \eqref{app:eq:smooth-three-term}, Lemmas~\ref{lem:smooth-greedy}
and~\ref{lem:smooth-off-policy})}\\
&=\frac4{\gamma h}\langle P,f\rangle+\Bigl(1-\frac4{\gamma h}\Bigr)
\underbrace{\langle P,f-\widehat f\rangle}_{\text{(II)}}+\frac\gamma2I_P(\widehat f,f)\\
&\le\frac6{\gamma h}\langle P,f\rangle+\gamma I_P(\widehat f,f).
&&\text{(Lemma~\ref{lem:smooth-on-policy}, $\gamma h\ge4$, $h\le1$)}
\end{align*}
\end{proof}

\subsection{Supporting Lemmas}
\label{app:smooth-lemmas}

\renewcommand{\restatedname}{Lemma~\ref{lem:smooth-greedy}}
\begin{restated}[Greediness]
\[
\langle P-\widehat P,\widehat f\rangle\le\frac2{\gamma h}\langle\widehat P,\widehat f\rangle.
\]
\end{restated}

\begin{proof}
If $\widehat f(\widehat a)=0$, then $P=\widehat P$ and the claim holds trivially. Otherwise, we have
\begin{align*}
&\langle P-\widehat P,\widehat f\rangle\\
&=\int_{\mathcal A}P(da)\,\widehat f(a)-\widehat f(\widehat a)\\
&=\int_{\mathcal A}\mu(da)\,w(a)\widehat f(a)
+\left(1-\int_{\mathcal A}\mu(da)\,w(a)\right)\widehat f(\widehat a)-\widehat f(\widehat a)\\
&=\int_{\mathcal A}\mu(da)\,w(a)\bigl(\widehat f(a)-\widehat f(\widehat a)\bigr)\\
&=\int_{\mathcal A}\mu(da)\,
\frac{\widehat f(\widehat a)\bigl(\widehat f(a)-\widehat f(\widehat a)\bigr)}
{\widehat f(\widehat a)+\frac{\gamma h}{2}\bigl(\widehat f(a)-\widehat f(\widehat a)\bigr)}\\
&\le\int_{\mathcal A}\mu(da)\,\frac{2}{\gamma h}\widehat f(\widehat a)\\
&=\frac{2}{\gamma h}\langle\widehat P,\widehat f\rangle.
\end{align*}
Here, the second and fourth equalities follow from the definitions of $P$ and $w$, respectively,
and the inequality follows by dropping the nonnegative term $\widehat f(\widehat a)$ in the denominator
whenever $\widehat f(a)>\widehat f(\widehat a)$, while the integrand is zero otherwise.
\end{proof}

\renewcommand{\restatedname}{Lemma~\ref{lem:smooth-on-policy}}
\begin{restated}[On-policy error]
For every $f:\mathcal A\to[0,1]$,
\[
\langle P,f-\widehat f\rangle-\frac\gamma2I_P(\widehat f,f)\le\frac2\gamma\langle P,f\rangle.
\]
\end{restated}

\begin{proof}
Fix an action $a$. To bound $f(a)-\widehat f(a)$ in terms of the true loss
$f(a)$, apply the first inequality of Lemma~\ref{lem:pointwise-estimation-error}
with $\widehat g=f(a)$, $g=\widehat f(a)$, $p=q=1$, and $\beta=\gamma/2$. The square-root penalty is symmetric in the two losses, so this gives
\[
f(a)-\widehat f(a)
\le \frac{2f(a)}{\gamma+2}
+\frac{\gamma}{2}\bigl(\sqrt{f(a)}-\sqrt{\widehat f(a)}\bigr)^2.
\]
Averaging over $a\sim P$ turns the squared difference into
$I_P(\widehat f,f)$. Thus
\[
\langle P,f-\widehat f\rangle-\frac{\gamma}{2}I_P(\widehat f,f)
\le\frac{2}{\gamma+2}\langle P,f\rangle
\le\frac{2}{\gamma}\langle P,f\rangle.
\]
\end{proof}

\renewcommand{\restatedname}{Lemma~\ref{lem:smooth-ope}}
\begin{restated}[One-sided off-policy evaluation]
Suppose $\langle\widehat P,\widehat f\rangle>0$. For every $f:\mathcal A\to[0,1]$ and
$Q\in\mathcal Q_h$,
\[
\langle Q,f\rangle\ge\langle Q,\widehat c\rangle-\frac\gamma2I_P(\widehat f,f).
\]
\end{restated}

\begin{proof}
Let $q=dQ/d\mu$, so $0\leq q(a)\leq 1/h$. Fix an action $a$.
Since $\langle\widehat P,\widehat f\rangle>0$, we have $w(a)>0$.
Apply the first inequality of Lemma~\ref{lem:pointwise-estimation-error} with
$\widehat g=\widehat f(a)$, $g=f(a)$, $p=w(a)$, $q=q(a)$, and $\beta=\gamma/2$. This gives
\[
q(a)\bigl(\widehat f(a)-f(a)\bigr)
\leq \frac{\widehat f(a)\,q(a)^2}{\gamma w(a)/2+q(a)}
+\frac{\gamma w(a)}{2}
 \bigl(\sqrt{\widehat f(a)}-\sqrt{f(a)}\bigr)^2.
\]
Moving the first term on the right to the left and simplifying gives
\[
\frac{\gamma w(a)\,q(a)\,\widehat f(a)}{\gamma w(a)+2q(a)}
-q(a)f(a)
\leq \frac{\gamma w(a)}{2}
\bigl(\sqrt{\widehat f(a)}-\sqrt{f(a)}\bigr)^2.
\]
Since $q(a)\leq 1/h$, the fraction on the left is at least
\[
q(a)\frac{\gamma w(a)\,\widehat f(a)}{\gamma w(a)+2/h}
=q(a)\widehat c(a).
\]
Thus the same upper bound holds for $q(a)(\widehat c(a)-f(a))$.
Integrating against $\mu$ and using $P\geq w\mu$ gives
\[
\langle Q,\widehat c-f\rangle
\leq \frac{\gamma}{2}\int_{\mathcal A}
w(a)\bigl(\sqrt{\widehat f(a)}-\sqrt{f(a)}\bigr)^2\,\mu(da)
\leq \frac{\gamma}{2}I_P(\widehat f,f).
\]
\end{proof}

\renewcommand{\restatedname}{Lemma~\ref{lem:smooth-off-policy}}
\begin{restated}[Estimation error at the optimum]
For every $f:\mathcal A\to[0,1]$ and $Q\in\mathcal Q_h$,
\[
\langle\widehat P,\widehat f\rangle-\langle Q,f\rangle
\le\frac2{\gamma h}\langle\widehat P,\widehat f\rangle+\frac\gamma2I_P(\widehat f,f).
\]
\end{restated}

\begin{proof}
If $\widehat f(\widehat a)=0$, the left-hand side is nonpositive and the claim holds trivially.
Otherwise, by Lemma~\ref{lem:smooth-ope},
\[
\langle\widehat P,\widehat f\rangle-\langle Q,f\rangle
\le\widehat f(\widehat a)-\langle Q,\widehat c\rangle
+\frac{\gamma}{2}I_P(\widehat f,f).
\]
It therefore suffices to show that, for every $a\in\mathcal A$,
\[
\widehat c(a)\ge\frac{\gamma h}{\gamma h+2}\widehat f(\widehat a).
\]
To this end, by the definition of $w$,
\[
1+\frac{2}{\gamma h\,w(a)}
=1+\frac{2}{\gamma h}
+\frac{\widehat f(a)-\widehat f(\widehat a)}{\widehat f(\widehat a)}
=\frac{2}{\gamma h}+\frac{\widehat f(a)}{\widehat f(\widehat a)}.
\]
Plugging this into the definition of $\widehat c$, we obtain
\[
\widehat c(a)
=\frac{\widehat f(a)}{1+\frac{2}{\gamma h\,w(a)}}
=\frac{\widehat f(a)}{\frac{2}{\gamma h}+\frac{\widehat f(a)}{\widehat f(\widehat a)}}
\ge\frac{\widehat f(\widehat a)}{\frac{2}{\gamma h}+1}
=\frac{\gamma h}{\gamma h+2}\widehat f(\widehat a),
\]
where the inequality follows from $\widehat f(a)\ge\widehat f(\widehat a)$ and the fact that
$z\mapsto\frac{z}{u+vz}$ is monotonically increasing for $u,v>0$.

Finally, averaging over $a\sim Q$ gives
\[
\widehat f(\widehat a)-\langle Q,\widehat c\rangle
\le\left(1-\frac{\gamma h}{\gamma h+2}\right)\widehat f(\widehat a)
\le\frac{2}{\gamma h}\langle\widehat P,\widehat f\rangle,
\]
which completes the proof.
\end{proof}

\section{Proofs for Contextual Combinatorial Semi-Bandits}
\label{app:ccsb}

This appendix follows Appendix~\ref{app:smooth}, with $\widehat s$, the greedy
combinatorial action, in place of $\widehat P$.
Appendices~\ref{app:ccsb-theorem}--\ref{app:ccsb-lemmas} mirror
Appendices~\ref{app:smooth-theorem}--\ref{app:smooth-lemmas}.

\paragraph{Single-round notation.}
As in Appendix~\ref{app:smooth}, in Appendices~\ref{app:ccsb-dec} and~\ref{app:ccsb-lemmas} we fix a
round and its context and drop both from the notation, so that $\widehat s$ stands for $\widehat s_t$.

If $\langle\widehat s,\widehat f\rangle=0$, Algorithm~\ref{alg:ccsb} sets
$p_{\mathrm{anc}}=\delta_{\widehat a}$, so $\bar p=\widehat s$. Otherwise, since $\widehat s$
minimizes $\langle s,\widehat f\rangle$ over $\mathcal S$, the gaps
$\langle s^{(a)},\widehat f\rangle-\langle\widehat s,\widehat f\rangle$ are nonnegative, and
\eqref{eq:ccsb-distribution} gives $0<p_{\mathrm{anc}}(a)\le1/A$ for $a\ne\widehat a$ and
$p_{\mathrm{anc}}(\widehat a)\ge1/A$. In both cases, the algorithm draws an anchor
$a\sim p_{\mathrm{anc}}$ and plays $s^{(a)}$, so
$\langle\bar p,f\rangle=\sum_ap_{\mathrm{anc}}(a)\langle s^{(a)},f\rangle$. By
\eqref{eq:ccsb-coverage} and $M\le A$, the expected oracle weights satisfy
\[
\pi(a)\ge\frac12p_{\mathrm{anc}}(a)
\qquad\text{and}\qquad
\bar p(a)\le2A\,\pi(a).
\]
When $\langle\widehat s,\widehat f\rangle>0$, define the \emph{underestimator}
\[
\widehat c(a):=\frac{\gamma\,\pi(a)\,\widehat f(a)}{\gamma\,\pi(a)+2}\le\widehat f(a),
\]
the analog of $\widehat c$ in Appendix~\ref{app:smooth} with $\pi$ in place of $w$, $h=1$, and
counting measure in place of $\mu$.

\paragraph{Computing $s^{(a)}$.}
Recall that $s^{(a)}\in\arg\min_{s\in\mathcal S:\,a\in s}\langle s,\widehat f\rangle$ is the combinatorial action with the smallest predicted loss among those that contain arm $a$.
Each $s^{(a)}$ with $a\notin\widehat s$ takes one call to the linear optimization oracle of
Assumption~\ref{ass:ccsb-access}, with cost $c^{(a)}(b)=\widehat f(b)-(M+1)\mathbf 1\{b=a\}$. Every
feasible combinatorial action containing $a$ has cost at most $M-(M+1)=-1$, every other one has
cost at least $0$, and the shift is the same for all actions containing $a$, so the oracle returns
$s^{(a)}$. Together with the call for $\widehat s$, each round takes at most $1+A-|\widehat s|$ calls.
The cost $c^{(a)}$ has a negative entry, which Assumption~\ref{ass:ccsb-access} allows. Linear
optimization with such costs is efficient for, e.g., $m$-sets, ordered $m$-slates, and paths in a directed
acyclic graph.

\subsection{Final Regret Bounds}
\label{app:ccsb-theorem}

\renewcommand{\restatedname}{Theorem~\ref{thm:ccsb-regret}}
\begin{restated}[CCSB first-order regret]
Under Assumptions~\ref{ass:realizability} (realizability), \ref{ass:ccsb-access} (linear optimization),
and~\ref{ass:ccsb-log-loss-oracle} (weighted batch-mode online log-loss oracle), suppose that $L_T^\star$ is known and
$\mathrm{Reg}_{\mathrm{KL}}(T)>0$. Algorithm~\ref{alg:ccsb} with
$\gamma=24A+\sqrt{24AL_T^\star/\mathrm{Reg}_{\mathrm{KL}}(T)}$ satisfies
\[
\mathrm{Reg}_T\le
3\sqrt{24AL_T^\star\,\mathrm{Reg}_{\mathrm{KL}}(T)}
+48A\,\mathrm{Reg}_{\mathrm{KL}}(T).
\]
\end{restated}

\begin{proof}
Let $s_t^\star\in\argmin_{s\in\mathcal S}\langle s,f_t^\star\rangle$. Since $\gamma\ge24A$,
Lemma~\ref{thm:ccsb-dec} with $f=f_t^\star$ and $q=s_t^\star$ gives
\[
\langle\bar p_t,f_t^\star\rangle-\langle s_t^\star,f_t^\star\rangle
\le\frac{12A}{\gamma}\langle\bar p_t,f_t^\star\rangle+\gamma I_t,
\]
where $I_t$ is the information of round $t$ in Appendix~\ref{app:info-bounds}. By Assumption~\ref{ass:realizability},
$\mathbb E[\sum_t\langle\bar p_t,f_t^\star\rangle]=\mathbb E[\sum_t\sum_{a\in s_t}\ell_t(a)]
=L_T^\star+\mathrm{Reg}_T$, while $\mathbb E[\sum_t\langle s_t^\star,f_t^\star\rangle]=L_T^\star$.
Summing over rounds, taking expectations, and applying Lemma~\ref{app:lem:info-bound},
\[
\mathrm{Reg}_T\le\frac{12A}{\gamma}\bigl(L_T^\star+\mathrm{Reg}_T\bigr)
+\gamma\,\mathrm{Reg}_{\mathrm{KL}}(T).
\]
Since $\gamma\ge24A$, this gives
\begin{align*}
\mathrm{Reg}_T
&\le\frac{24A}{\gamma}L_T^\star+2\gamma\,\mathrm{Reg}_{\mathrm{KL}}(T)\\
&\le\sqrt{24AL_T^\star\,\mathrm{Reg}_{\mathrm{KL}}(T)}
+\Bigl(48A\,\mathrm{Reg}_{\mathrm{KL}}(T)+2\sqrt{24AL_T^\star\,\mathrm{Reg}_{\mathrm{KL}}(T)}\Bigr),
\end{align*}
where the second inequality uses $\gamma\ge\sqrt{24AL_T^\star/\mathrm{Reg}_{\mathrm{KL}}(T)}$ in the first
term and the value of $\gamma$ in the second.
\end{proof}

\begin{theorem}[CCSB regret under adaptive tuning]
\label{app:thm:ccsb-adaptive}
Under Assumptions~\ref{ass:realizability}, \ref{ass:ccsb-access},
and~\ref{ass:ccsb-log-loss-oracle}, run Algorithm~\ref{alg:ccsb} with $\gamma$ replaced at round $t$ by
$\gamma_t=\sqrt{144A^2+12A\sum_{\tau<t}\sum_{a\in s_\tau}\ell_\tau(a)/(\mathrm{Reg}_{\mathrm{KL}}(T)+1)}$.
Then, without knowledge of $L_T^\star$,
\[
\mathrm{Reg}_T
\le8\sqrt{3A\bigl(\mathrm{Reg}_{\mathrm{KL}}(T)+1\bigr)L_T^\star}
+240A\bigl(\mathrm{Reg}_{\mathrm{KL}}(T)+1\bigr).
\]
\end{theorem}
\begin{proof}
Let $s_t^\star\in\argmin_{s\in\mathcal S}\langle s,f_t^\star\rangle$. Since $\gamma_t\ge12A\ge8A$,
Lemma~\ref{thm:ccsb-dec} with $f=f_t^\star$, $q=s_t^\star$, and $\gamma=\gamma_t$ gives
\[
\langle\bar p_t,f_t^\star\rangle-\langle s_t^\star,f_t^\star\rangle
\le\frac{12A}{\gamma_t}\langle\bar p_t,f_t^\star\rangle+\gamma_tI_t.
\]
By Assumption~\ref{ass:realizability},
$\langle\bar p_t,f_t^\star\rangle=\mathbb E[\sum_{a\in s_t}\ell_t(a)\mid\mathcal H_t]$, so the bound
above is condition \eqref{app:eq:adaptive-per-round} of Lemma~\ref{app:lem:adaptive-tuning} with
$c=12A$, $Y_t=\sum_{a\in s_t}\ell_t(a)$, and $Z_t=\langle s_t^\star,f_t^\star\rangle$. The other
hypotheses of Lemma~\ref{app:lem:adaptive-tuning} also hold with $Y_{\max}=M\le A\le c$:
$Y_t\in[0,M]$, $\mathbb E[\sum_tZ_t]=L_T^\star$, \eqref{app:eq:weighted-oracle} is
\eqref{eq:oracle-guarantee} in Assumption~\ref{ass:ccsb-log-loss-oracle}, and
\eqref{app:eq:adaptive-schedule} is the schedule $\gamma_t$ above. Lemma~\ref{app:lem:adaptive-tuning}
then completes the proof.
\end{proof}

\subsection{Per-Round Regret Bound}
\label{app:ccsb-dec}

\renewcommand{\restatedname}{Lemma~\ref{thm:ccsb-dec}}
\begin{restated}[First-order per-round bound]
If $\gamma\ge8A$, then for every $f:\mathcal A\to[0,1]$ and $q\in\mathcal S$,
\begin{equation}
\langle\bar p-q,f\rangle-\gamma I_{\pi}(\widehat f,f)\le\frac{12A}{\gamma}\langle\bar p,f\rangle.
\label{app:eq:ccsb-key-learner}
\end{equation}
\end{restated}

\begin{proof}
We decompose the per-round regret as
\[
\langle\bar p-q,f\rangle
=\underbrace{\langle\bar p-\widehat s,\widehat f\rangle}_{\text{(I) greediness}}
+\underbrace{\langle\bar p,f-\widehat f\rangle}_{\text{(II) on-policy error}}
+\underbrace{\langle\widehat s,\widehat f\rangle-\langle q,f\rangle}_{\text{(III) estimation error at the optimum}}.
\]
Lemmas~\ref{lem:ccsb-greedy}, \ref{lem:ccsb-on-policy}, and~\ref{lem:ccsb-optimum} below
bound the three terms, respectively.

Since $\widehat s$ minimizes $\langle s,\widehat f\rangle$ over $\mathcal S$ and $\bar p$
is a convex combination of actions in $\mathcal S$, we have
$\langle\widehat s,\widehat f\rangle\le\langle\bar p,\widehat f\rangle$. Hence,
\begin{align*}
\langle\bar p-q,f\rangle
&\le\underbrace{\langle\bar p,f-\widehat f\rangle}_{\text{(II)}}+\frac{8A}{\gamma}\langle\bar p,\widehat f\rangle
+\frac\gamma2I_{\pi}(\widehat f,f)
&&\text{(Lemmas~\ref{lem:ccsb-greedy}
and~\ref{lem:ccsb-optimum})}\\
&=\frac{8A}{\gamma}\langle\bar p,f\rangle+\Bigl(1-\frac{8A}{\gamma}\Bigr)
\underbrace{\langle\bar p,f-\widehat f\rangle}_{\text{(II)}}+\frac\gamma2I_{\pi}(\widehat f,f)\\
&\le\frac{12A}{\gamma}\langle\bar p,f\rangle+\gamma I_{\pi}(\widehat f,f).
&&\text{(Lemma~\ref{lem:ccsb-on-policy}, $\gamma\ge8A$)}
\end{align*}
\end{proof}

\subsection{Supporting Lemmas}
\label{app:ccsb-lemmas}

\begin{lemma}[Greediness]
\label{lem:ccsb-greedy}
\[
\langle\bar p-\widehat s,\widehat f\rangle\le\frac{4A}{\gamma}\langle\widehat s,\widehat f\rangle.
\]
\end{lemma}

\begin{proof}
If $\langle\widehat s,\widehat f\rangle=0$, then $\bar p=\widehat s$ and the claim holds trivially. Otherwise, we have
\begin{align*}
&\langle\bar p-\widehat s,\widehat f\rangle\\
&=\sum_{a\in\mathcal A}p_{\mathrm{anc}}(a)\langle s^{(a)},\widehat f\rangle-\langle\widehat s,\widehat f\rangle\\
&=\sum_{a\ne\widehat a}p_{\mathrm{anc}}(a)\bigl(\langle s^{(a)},\widehat f\rangle-\langle\widehat s,\widehat f\rangle\bigr)\\
&=\sum_{a\ne\widehat a}
\frac{\langle\widehat s,\widehat f\rangle\bigl(\langle s^{(a)},\widehat f\rangle-\langle\widehat s,\widehat f\rangle\bigr)}
{A\langle\widehat s,\widehat f\rangle+\frac{\gamma}{4}\bigl(\langle s^{(a)},\widehat f\rangle-\langle\widehat s,\widehat f\rangle\bigr)}\\
&\le\sum_{a\ne\widehat a}\frac4\gamma\langle\widehat s,\widehat f\rangle\\
&\le\frac{4A}{\gamma}\langle\widehat s,\widehat f\rangle.
\end{align*}
Here, the first and third equalities follow from the definitions of $\bar p$ and $p_{\mathrm{anc}}$,
respectively, and the second equality uses $s^{(\widehat a)}=\widehat s$.
The first inequality follows by dropping the nonnegative term $A\langle\widehat s,\widehat f\rangle$ in the denominator
whenever $\langle s^{(a)},\widehat f\rangle>\langle\widehat s,\widehat f\rangle$, while the summand is zero otherwise.
\end{proof}

\begin{lemma}[On-policy error]
\label{lem:ccsb-on-policy}
For every $f:\mathcal A\to[0,1]$,
\[
\langle\bar p,f-\widehat f\rangle-\frac\gamma2I_{\pi}(\widehat f,f)\le\frac{4A}{\gamma}\langle\bar p,f\rangle.
\]
\end{lemma}

\begin{proof}
Fix an arm $a$. To bound $f(a)-\widehat f(a)$ in terms of the true loss $f(a)$,
apply the first inequality of Lemma~\ref{lem:pointwise-estimation-error} with
$\widehat g=f(a)$, $g=\widehat f(a)$, $p=q=1$, and $\beta=\gamma/(4A)$. This gives
\[
f(a)-\widehat f(a)\le\frac{4Af(a)}{\gamma+4A}
+\frac{\gamma}{4A}\bigl(\sqrt{f(a)}-\sqrt{\widehat f(a)}\bigr)^2.
\]
Multiplying by $\bar p(a)$ and using $\bar p(a)\le2A\pi(a)$, we obtain
\[
\bar p(a)\bigl(f(a)-\widehat f(a)\bigr)
\le\frac{4A}{\gamma+4A}\bar p(a)f(a)
+\frac{\gamma}{2}\pi(a)\bigl(\sqrt{f(a)}-\sqrt{\widehat f(a)}\bigr)^2.
\]
Summing over $a\in\mathcal A$ gives
\[
\langle\bar p,f-\widehat f\rangle-\frac{\gamma}{2}I_\pi(\widehat f,f)
\le\frac{4A}{\gamma+4A}\langle\bar p,f\rangle
\le\frac{4A}{\gamma}\langle\bar p,f\rangle.\qedhere
\]
\end{proof}

\renewcommand{\restatedname}{Lemma~\ref{lem:ccsb-ope}}
\begin{restated}[One-sided off-policy evaluation]
Suppose $\langle\widehat s,\widehat f\rangle>0$. For every $f:\mathcal A\to[0,1]$ and
$q\in\mathcal S$,
\[
\langle q,f\rangle\ge\langle q,\widehat c\rangle-\frac\gamma2I_{\pi}(\widehat f,f).
\]
\end{restated}

\begin{proof}
Since $q\in\mathcal S$, we have $0\le q(a)\le1$. Fix an arm $a$.
Since $\langle\widehat s,\widehat f\rangle>0$, we have $\pi(a)\ge p_{\mathrm{anc}}(a)/2>0$.
Apply the first inequality of Lemma~\ref{lem:pointwise-estimation-error} with
$\widehat g=\widehat f(a)$, $g=f(a)$, $p=\pi(a)$, $q=q(a)$, and $\beta=\gamma/2$. This gives
\[
q(a)\bigl(\widehat f(a)-f(a)\bigr)
\le\frac{\widehat f(a)\,q(a)^2}{\gamma\pi(a)/2+q(a)}
+\frac{\gamma\pi(a)}2\bigl(\sqrt{\widehat f(a)}-\sqrt{f(a)}\bigr)^2.
\]
Moving the first term on the right to the left and simplifying gives
\[
\frac{\gamma\pi(a)\,q(a)\,\widehat f(a)}{\gamma\pi(a)+2q(a)}-q(a)f(a)
\le\frac{\gamma\pi(a)}2\bigl(\sqrt{\widehat f(a)}-\sqrt{f(a)}\bigr)^2.
\]
Since $q(a)\le1$, the fraction on the left is at least
\[
q(a)\frac{\gamma\pi(a)\,\widehat f(a)}{\gamma\pi(a)+2}=q(a)\widehat c(a).
\]
Thus the same upper bound holds for $q(a)(\widehat c(a)-f(a))$.
Summing over $a\in\mathcal A$ gives
\[
\langle q,\widehat c-f\rangle
\le\frac{\gamma}{2}\sum_{a\in\mathcal A}\pi(a)\bigl(\sqrt{\widehat f(a)}-\sqrt{f(a)}\bigr)^2
=\frac{\gamma}{2}I_\pi(\widehat f,f).\qedhere
\]
\end{proof}

\renewcommand{\restatedname}{Lemma~\ref{lem:ccsb-optimum}}
\begin{restated}[Estimation error at the optimum]
For every $f:\mathcal A\to[0,1]$ and $q\in\mathcal S$,
\[
\langle\widehat s,\widehat f\rangle-\langle q,f\rangle
\le\frac{4A}{\gamma}\langle\widehat s,\widehat f\rangle+\frac\gamma2I_{\pi}(\widehat f,f).
\]
\end{restated}

\begin{proof}
If $\langle\widehat s,\widehat f\rangle=0$, the left-hand side is nonpositive and the claim holds trivially.
Otherwise, by Lemma~\ref{lem:ccsb-ope},
\[
\langle\widehat s,\widehat f\rangle-\langle q,f\rangle
\le \langle\widehat s,\widehat f\rangle-\langle q,\widehat c\rangle+\frac{\gamma}{2}I_\pi(\widehat f,f).
\]
It therefore suffices to show that
\[
\langle q,\widehat c\rangle\ge\frac{\gamma}{\gamma+4A}\langle\widehat s,\widehat f\rangle.
\]

To this end, we first lower bound $\widehat c(a)$ for every $a$ in the support of $q$.
By the definition of $\widehat c$ and the fact that $\pi(a)\ge p_{\mathrm{anc}}(a)/2$,
\[
\widehat c(a)=\frac{\widehat f(a)}{1+\frac{2}{\gamma\pi(a)}}
\ge\frac{\widehat f(a)}{1+\frac{4}{\gamma p_{\mathrm{anc}}(a)}}.
\]
We now upper bound the denominator on the right-hand side.
By the definition of $p_{\mathrm{anc}}$ in \eqref{eq:ccsb-distribution},
\[
1+\frac{4}{\gamma p_{\mathrm{anc}}(a)}
\le1+\frac{4A}{\gamma}+\frac{\langle s^{(a)},\widehat f\rangle-\langle\widehat s,\widehat f\rangle}{\langle\widehat s,\widehat f\rangle}
=\frac{4A}{\gamma}+\frac{\langle s^{(a)},\widehat f\rangle}{\langle\widehat s,\widehat f\rangle}.
\]
The inequality holds with equality for $a\ne\widehat a$. For $a=\widehat a$, it follows from
$p_{\mathrm{anc}}(\widehat a)\ge1/A$ and $s^{(\widehat a)}=\widehat s$.

Furthermore, since $s^{(a)}$ minimizes the predicted loss over all combinatorial actions
containing $a$, we have $\langle s^{(a)},\widehat f\rangle\le \langle q,\widehat f\rangle$. Combining the above gives
\[
\widehat c(a)
\ge\frac{\widehat f(a)}{\frac{4A}{\gamma}+\frac{\langle s^{(a)},\widehat f\rangle}{\langle\widehat s,\widehat f\rangle}}
\ge\frac{\widehat f(a)}{\frac{4A}{\gamma}+\frac{\langle q,\widehat f\rangle}{\langle\widehat s,\widehat f\rangle}}.
\]
Since the last denominator is independent of $a$, summing over $a$ in the support of $q$ gives
\[
\langle q,\widehat c\rangle
\ge\frac{\langle q,\widehat f\rangle}{\frac{4A}{\gamma}+\frac{\langle q,\widehat f\rangle}{\langle\widehat s,\widehat f\rangle}}
\ge\frac{\langle\widehat s,\widehat f\rangle}{\frac{4A}{\gamma}+1}
=\frac{\gamma}{\gamma+4A}\langle\widehat s,\widehat f\rangle,
\]
where the second inequality follows from $\langle q,\widehat f\rangle\ge \langle\widehat s,\widehat f\rangle$ and the fact that
$z\mapsto\frac{z}{u+vz}$ is monotonically increasing for $u,v>0$.

Finally,
\[
\langle\widehat s,\widehat f\rangle-\langle q,\widehat c\rangle
\le\left(1-\frac{\gamma}{\gamma+4A}\right)\langle\widehat s,\widehat f\rangle
\le\frac{4A}{\gamma}\langle\widehat s,\widehat f\rangle,
\]
which completes the proof.
\end{proof}

\section{Shared Oracle and Tuning Results}
\label{app:shared}

This appendix collects the results that Appendices~\ref{app:smooth} and~\ref{app:ccsb} share.
Appendix~\ref{app:info-bounds} bounds the total information gain of the regression oracle,
Appendix~\ref{app:oracle-instantiations} converts single-example oracles into weighted ones and constructs oracles for common classes, and Appendix~\ref{app:adaptive-tuning} gives the adaptive tuning
lemma.

\subsection{Information-Gain Bounds}
\label{app:info-bounds}

Formally, the history before round $t$ is $\mathcal H_t:=\sigma\bigl((x_i,\widehat f_i,P_i,o_i)_{i<t},\,x_t,\widehat f_t,P_t\bigr)$,
where $\widehat f_i$ is the oracle's prediction, $P_i$ is the learner's sampling distribution, and $o_i$
is the learner's round-$i$ draw together with its observed losses. In Section~\ref{sec:ccsb}, the draw
is an anchor and a combinatorial action.

Both algorithms update the oracle with weighted losses. At each round $t$, given $\mathcal H_t$,
the learner draws its action using randomness independent of $\ell_t$. The draw fixes a finite set
$O_t\subseteq\mathcal A$ of arms whose losses are observed and weights $\alpha_t(a)\ge0$ with
$\sum_{a\in O_t}\alpha_t(a)=1$. The draw and its observed losses form $o_t$ in $\mathcal H_{t+1}$,
so they are fixed given $\mathcal H_{t+1}$. For a predictor $f$, let
\[
\mathcal L_t(f):=\sum_{a\in O_t}\alpha_t(a)\,\ell_{\log}\bigl(f(x_t,a),\ell_t(a)\bigr)
\]
be its weighted log loss at round $t$ (recall the definition of $\ell_{\log}$ in Assumption~\ref{ass:smooth-log-loss-oracle}). For a known bound $\mathrm{Reg}_{\mathrm{KL}}(T)$, the oracle guarantees, for
every such sequence,
\begin{equation}
\sum_{t=1}^T\mathcal L_t(\widehat f_t)-\inf_{f\in\mathcal F}\sum_{t=1}^T\mathcal L_t(f)\le\mathrm{Reg}_{\mathrm{KL}}(T).
\label{app:eq:weighted-oracle}
\end{equation}
The information collected at round $t$ is
\[
I_t:=\mathbb E\Bigl[\sum_{a\in O_t}\alpha_t(a)\Bigl(\sqrt{\widehat f_t(x_t,a)}-\sqrt{f_t^\star(a)}\Bigr)^2
\Bigm|\mathcal H_t\Bigr].
\]
Algorithm~\ref{alg:smooth} has $O_t=\{a_t\}$ and $\alpha_t(a_t)=1$, so $I_t=I_{P_t}(\widehat f_t,f_t^\star)$ is the
information \eqref{eq:information} and \eqref{app:eq:weighted-oracle} is
Assumption~\ref{ass:smooth-log-loss-oracle}. Lemma~\ref{app:lem:info-bound} below therefore proves
Lemma~\ref{lem:oracle-information}. Algorithm~\ref{alg:ccsb} has $O_t=s_t$ and $\alpha_t$ given by
\eqref{eq:ccsb-weights}, so $I_t=I_{\pi_t}(\widehat f_t,f_t^\star)$ is the information \eqref{eq:ccsb-information}
and \eqref{app:eq:weighted-oracle} is \eqref{eq:oracle-guarantee} in
Assumption~\ref{ass:ccsb-log-loss-oracle}. At each round $t$ and arm $a$, let
\[
r_t(a):=\ell_{\log}\bigl(\widehat f_t(x_t,a),\ell_t(a)\bigr)-\ell_{\log}\bigl(f_t^\star(a),\ell_t(a)\bigr)
\]
be the excess log loss of the oracle, and let
$r_t:=\sum_{a\in O_t}\alpha_t(a)r_t(a)=\mathcal L_t(\widehat f_t)-\mathcal L_t(f_t^\star)$.

For $u,v\in[0,1]$, let $\mathrm{KL}(v\,\|\,u)$ be the KL divergence between the Bernoulli
distributions with means $v$ and $u$, and let $y\in[0,1]$ be a random loss with mean $v$. When $u$
or $v$ is $0$ or $1$, we use the conventions $0\cdot(\pm\infty)=0$, $\log(x/0)=+\infty$ for $x>0$,
$e^{-\infty}=0$, and $z^0=1$ for every $z\in[0,+\infty]$. Then
\begin{equation}
\begin{aligned}
\bigl(\sqrt u-\sqrt v\bigr)^2
&\le\bigl(\sqrt u-\sqrt v\bigr)^2+\bigl(\sqrt{1-u}-\sqrt{1-v}\bigr)^2
=2-2\Bigl(\sqrt{uv}+\sqrt{(1-u)(1-v)}\Bigr)\\
&\le\mathrm{KL}(v\,\|\,u)
=\mathbb E\bigl[\ell_{\log}(u,y)-\ell_{\log}(v,y)\bigr].
\end{aligned}
\label{app:eq:hellinger-kl}
\end{equation}
The second inequality bounds the squared Hellinger distance by the KL divergence
\citep[Lemma~7.1]{foster2023foundations}.

\begin{lemma}[Weighted information bound]
\label{app:lem:info-bound}
Suppose that at each round $t$, given $\mathcal H_t$, the learner draws its action using
randomness independent of $\ell_t$, and that the draw fixes $O_t$ and weights $\alpha_t(a)\ge0$ with
$\sum_{a\in O_t}\alpha_t(a)=1$. Under Assumption~\ref{ass:realizability} and
\eqref{app:eq:weighted-oracle},
\[
\mathbb E\Bigl[\sum_{t=1}^TI_t\Bigr]\le\mathrm{Reg}_{\mathrm{KL}}(T).
\]
\end{lemma}
\begin{proof}
The argument follows the unweighted case \citep[cf.][Lemma~7.3]{foster2023foundations}.

To bound the expected excess log loss at one arm, condition on $\mathcal H_t$ and the draw, so
that $O_t$ and $\alpha_t$ are fixed, and fix $a\in O_t$. Since the draw is independent of $\ell_t$,
Assumption~\ref{ass:realizability} gives $\mathbb E[\ell_t(a)]=f_t^\star(a)$. Hence, by
\eqref{app:eq:hellinger-kl},
\[
\mathbb E[r_t(a)]\ge\Bigl(\sqrt{\widehat f_t(x_t,a)}-\sqrt{f_t^\star(a)}\Bigr)^2.
\]
Since $\alpha_t$ is fixed by the draw and nonnegative, averaging over $a\in O_t$ with weights
$\alpha_t(a)$, and then over the draw, gives
\[
\mathbb E[r_t\mid\mathcal H_t]
\ge\mathbb E\Bigl[\sum_{a\in O_t}\alpha_t(a)\Bigl(\sqrt{\widehat f_t(x_t,a)}-\sqrt{f_t^\star(a)}\Bigr)^2
\Bigm|\mathcal H_t\Bigr]=I_t.
\]

Since $f^\star\in\mathcal F$, taking $f=f^\star$ in \eqref{app:eq:weighted-oracle} gives
$\sum_tr_t\le \mathrm{Reg}_{\mathrm{KL}}(T)$ on every realization. Hence
\begin{align*}
\mathbb E\Bigl[\sum_{t=1}^TI_t\Bigr]
\le\mathbb E\Bigl[\sum_{t=1}^T\mathbb E[r_t\mid\mathcal H_t]\Bigr]
=\mathbb E\Bigl[\sum_{t=1}^Tr_t\Bigr]
\le \mathrm{Reg}_{\mathrm{KL}}(T).
&&\text{(tower property)}
\end{align*}
\end{proof}

\begin{lemma}[Weighted information bound under adaptive tuning]
\label{app:lem:info-random-weights}
Suppose that the hypotheses of Lemma~\ref{app:lem:info-bound} hold, and let
$0\le\gamma_1\le\cdots\le\gamma_{T+1}$ be random variables with $\mathbb E[\gamma_{T+1}^2]<\infty$.
Then
\[
\mathbb E\Bigl[\sum_{t=1}^T\gamma_tI_t\Bigr]
\le\bigl(\mathrm{Reg}_{\mathrm{KL}}(T)+2\bigr)\sqrt{\mathbb E[\gamma_{T+1}^2]}.
\]
\end{lemma}
\begin{proof}
Lemma~\ref{app:lem:info-bound} does not apply directly as the $\gamma_t$ are random. Since
they are nondecreasing, we instead bound each $\gamma_t$ by $\gamma_{T+1}$ and separate
$\gamma_{T+1}$ from the information with the Cauchy--Schwarz inequality. Let
$G_t:=\sum_{\tau\le t}(I_\tau-r_\tau)$. Since $\gamma_t\le\gamma_{T+1}$ and $\sum_tr_t\le \mathrm{Reg}_{\mathrm{KL}}(T)$,
\begin{align*}
\mathbb E\Bigl[\sum_{t=1}^T\gamma_tI_t\Bigr]
&\le\mathbb E\Bigl[\gamma_{T+1}\sum_{t=1}^TI_t\Bigr]
\le\mathbb E\bigl[\gamma_{T+1}\bigl(\mathrm{Reg}_{\mathrm{KL}}(T)+G_T\bigr)\bigr]\\
&\le \mathrm{Reg}_{\mathrm{KL}}(T)\,\mathbb E[\gamma_{T+1}]+2\,\mathbb E\bigl[\gamma_{T+1}e^{G_T/4}\bigr]\\
&\le\Bigl(\mathrm{Reg}_{\mathrm{KL}}(T)+2\sqrt{\mathbb E[e^{G_T/2}]}\Bigr)\sqrt{\mathbb E[\gamma_{T+1}^2]}.
\end{align*}
The third inequality uses $\log z\le\sqrt z$ with $z=e^{G_T/2}$, and the fourth is the
Cauchy--Schwarz inequality. It remains to show $\mathbb E[e^{G_T/2}]\le1$, which
we will prove by showing that $\cbr{e^{G_t/2}}_{t=0}^T$ is a supermartingale.
It thus suffices to show:
\begin{equation}
\mathbb E\bigl[e^{-r_t/2}\mid\mathcal H_t\bigr]\le e^{-I_t/2}\qquad\text{for each }t.
\label{app:eq:info-round}
\end{equation}

To this end, condition on $\mathcal H_t,O_t,\alpha_t$.
Since $\sum_{a\in O_t}\alpha_t(a)=1$ and $z\mapsto e^{-z/2}$ is convex, Jensen's inequality gives
\[
e^{-r_t/2}\le\sum_{a\in O_t}\alpha_t(a)e^{-r_t(a)/2}.
\]
We note that this step does not require the losses of different arms to be independent.

Fix an arm $a\in O_t$. By the definition of $r_t(a)$ and the weighted AM--GM inequality,
\[
e^{-r_t(a)/2}
=\left(\sqrt{\frac{\widehat f_t(x_t,a)}{f_t^\star(a)}}\right)^{\ell_t(a)}
\left(\sqrt{\frac{1-\widehat f_t(x_t,a)}{1-f_t^\star(a)}}\right)^{1-\ell_t(a)}
\le\ell_t(a)\sqrt{\frac{\widehat f_t(x_t,a)}{f_t^\star(a)}}
+(1-\ell_t(a))\sqrt{\frac{1-\widehat f_t(x_t,a)}{1-f_t^\star(a)}}.
\]
Since the draw is independent of $\ell_t$ conditional on $\mathcal H_t$,
Assumption~\ref{ass:realizability} (realizability) gives
\[
\mathbb E[\ell_t(a)\mid\mathcal H_t,O_t,\alpha_t]=f_t^\star(a).
\]
Taking conditional expectations, we obtain
\begin{align*}
\mathbb E\bigl[e^{-r_t(a)/2}\mid\mathcal H_t,O_t,\alpha_t\bigr]
&\le\sqrt{\widehat f_t(x_t,a)f_t^\star(a)}
+\sqrt{(1-\widehat f_t(x_t,a))(1-f_t^\star(a))}\\
&\le1-\frac12\left(\sqrt{\widehat f_t(x_t,a)}-\sqrt{f_t^\star(a)}\right)^2,
\end{align*}
where the last inequality follows from the Hellinger distance identity in
\eqref{app:eq:hellinger-kl}, with the conventions stated before that equation for boundary cases.

Averaging over $a\in O_t$ with weights $\alpha_t(a)$, and then taking expectations over
the draw conditional on $\mathcal H_t$, gives
\begin{align*}
\mathbb E\bigl[e^{-r_t/2}\mid\mathcal H_t\bigr]
&\le1-\frac12\mathbb E\Biggl[\sum_{a\in O_t}\alpha_t(a)
\left(\sqrt{\widehat f_t(x_t,a)}-\sqrt{f_t^\star(a)}\right)^2
\Biggm|\mathcal H_t\Biggr]\\
&=1-\frac{I_t}{2}\le e^{-I_t/2},
\end{align*}
where the equality follows from the definition of $I_t$, and the last inequality uses
$1-x\le e^{-x}$. This proves \eqref{app:eq:info-round} and completes the proof.
\end{proof}

\subsection{Oracle Conversion and Instantiations}
\label{app:oracle-instantiations}

We consider two kinds of online log-loss regression oracles. A \emph{single-example} oracle
receives one example $(x_t,a_t,\ell_t(a_t))$ per round and satisfies
Assumption~\ref{ass:smooth-log-loss-oracle}. A \emph{weighted} oracle receives the arms $O_t$ with
weights $\alpha_t$ and satisfies \eqref{app:eq:weighted-oracle}.
Algorithm~\ref{alg:smooth} needs only a
single-example oracle, while the analysis of Algorithm~\ref{alg:ccsb} uses a weighted one. We first show how to convert
any single-example oracle into a weighted one. We then give single-example oracles for finite, linear, and logistic
classes.

\paragraph{From single-example to weighted oracles.}
Feeding the arms of $O_t$ to a single-example oracle one at a time would let it predict later arms after seeing
earlier losses of the same round. Assumption~\ref{ass:realizability} describes the mean losses given
$\mathcal H_t$ only, and losses within a round may be dependent, so Lemma~\ref{app:lem:info-bound} would not
cover these predictions. Instead, Algorithm~\ref{alg:conversion} feeds the oracle one arm $a_t'\sim\alpha_t$
per round, drawn with fresh randomness, and $a_t'$ is included in the history $\mathcal H_{t+1}$. For
Algorithm~\ref{alg:ccsb}, $O_t=s_t$ and $\alpha_t$ is given by \eqref{eq:ccsb-weights}, so this draws $a_t'=a_t$ with probability $\frac12$ and uniformly from $s_t$ otherwise.

\begin{algorithm}[h]
\caption{Single-example to weighted oracle conversion}
\label{alg:conversion}
\begin{algorithmic}[1]
\STATE \textbf{Input:} single-example oracle $\mathrm{Alg}_{\mathrm{KL}}$.
\FOR{$t=1,\ldots,T$}
  \STATE Receive $x_t$ and return the prediction $\widehat f_t$ of $\mathrm{Alg}_{\mathrm{KL}}$.
  \STATE Receive $O_t$, $\alpha_t$, and $(\ell_t(a))_{a\in O_t}$.
  \STATE Draw $a_t'\in O_t$ with $\Pr(a_t'=a)=\alpha_t(a)$, independently of $\ell_t$.
  \STATE Update $\mathrm{Alg}_{\mathrm{KL}}$ with $(x_t,a_t',\ell_t(a_t'))$.
\ENDFOR
\end{algorithmic}
\end{algorithm}

\begin{proposition}[Single-example to weighted conversion]
\label{app:prop:single-label}
Suppose the single-example oracle satisfies Assumption~\ref{ass:smooth-log-loss-oracle} with bound
$\mathrm{Reg}_{\mathrm{KL}}(T)$. Then Algorithm~\ref{alg:conversion} satisfies, for every $f\in\mathcal F$,
\[
\mathbb E\Bigl[\sum_{t=1}^T\mathcal L_t(\widehat f_t)-\sum_{t=1}^T\mathcal L_t(f)\Bigr]\le\mathrm{Reg}_{\mathrm{KL}}(T).
\]
\end{proposition}
\begin{proof}
Fix $f\in\mathcal F$. Given $\mathcal H_t$, $O_t$, $\alpha_t$ and $\ell_t$, only $a_t'$ is random, with
$\Pr(a_t'=a\mid\mathcal H_t,O_t,\alpha_t,\ell_t)=\alpha_t(a)$ for $a\in O_t$, and $\widehat f_t$ is fixed. Hence
\[
\mathbb E\Bigl[\ell_{\log}\bigl(\widehat f_t(x_t,a_t'),\ell_t(a_t')\bigr)-\ell_{\log}\bigl(f(x_t,a_t'),\ell_t(a_t')\bigr)
\Bigm|\mathcal H_t,O_t,\alpha_t,\ell_t\Bigr]=\mathcal L_t(\widehat f_t)-\mathcal L_t(f).
\]
By the tower property, the left side of the claim equals
$\mathbb E\bigl[\sum_t\bigl(\ell_{\log}(\widehat f_t(x_t,a_t'),\ell_t(a_t'))-\ell_{\log}(f(x_t,a_t'),\ell_t(a_t'))\bigr)\bigr]$.
This is at most $\mathrm{Reg}_{\mathrm{KL}}(T)$ by Assumption~\ref{ass:smooth-log-loss-oracle} on the sequence
$(x_t,a_t',\ell_t(a_t'))_{t\le T}$, which allows $a_t'$ to depend on $\widehat f_t$. Integrability is as in
the proof of Lemma~\ref{app:lem:info-bound}.
\end{proof}

The proof of Lemma~\ref{app:lem:info-bound} uses \eqref{app:eq:weighted-oracle} only through
$\mathbb E[\sum_tr_t]\le\mathrm{Reg}_{\mathrm{KL}}(T)$, which is Proposition~\ref{app:prop:single-label} with
$f=f^\star$. Hence $\mathbb E[\sum_tI_t]\le\mathrm{Reg}_{\mathrm{KL}}(T)$ when the oracle is updated by Algorithm~\ref{alg:conversion}, and
Theorem~\ref{thm:ccsb-regret} holds with Assumption~\ref{ass:smooth-log-loss-oracle} in place of
Assumption~\ref{ass:ccsb-log-loss-oracle}.

\begin{remark}[Adaptive tuning]
Theorem~\ref{app:thm:ccsb-adaptive}, which does not need $L_T^\star$, also holds when the oracle is updated by Algorithm~\ref{alg:conversion}. Its proof
uses the oracle only through Lemma~\ref{app:lem:info-random-weights} and $\mathrm{Reg}_{\mathrm{KL}}(T)\ge0$. The
latter holds since $\mathbb E[\sum_tr_t]\ge\mathbb E[\sum_tI_t]\ge0$. Lemma~\ref{app:lem:info-random-weights}
holds with the excess log loss at $a_t'$ in place of the weighted one. By
Assumption~\ref{ass:smooth-log-loss-oracle}, these sum to at most $\mathrm{Reg}_{\mathrm{KL}}(T)$ on every
realization, and since $a_t'\sim\alpha_t$ is independent of $\ell_t$ given $\mathcal H_t$, $O_t$ and $\alpha_t$,
the convexity step in the proof of \eqref{app:eq:info-round} becomes an exact average.
\end{remark}

\paragraph{Finite classes.} Let $\mathcal F$ be finite. Vovk's aggregating algorithm
\citep{vovk1998prediction} predicts $\widehat f_t=\sum_{f\in\mathcal F}\rho_t(f)f$ with
$\rho_t(f)\propto\exp\bigl(-\sum_{\tau<t}\ell_{\log}(f(x_\tau,a_\tau),\ell_\tau(a_\tau))\bigr)$. Since the log loss is
$1$-exp-concave \citep[Proposition~6]{foster2021efficient}, it satisfies
Assumption~\ref{ass:smooth-log-loss-oracle} with $\mathrm{Reg}_{\mathrm{KL}}(T)=\log|\mathcal F|$
\citep[Proposition~3.1]{cesa-bianchi06prediction}.

\paragraph{Linear classes.} Following \citet[Example~2]{foster2021efficient}, let
$\mathcal F=\{f_\theta:(x,a)\mapsto\langle\theta,\phi(x,a)\rangle:\theta\in\Delta_d\}$ with
$\phi(x,a)\in[0,1]^d$. Since $\theta\mapsto f_\theta(x_t,a_t)$ is linear, $\theta\mapsto\ell_{\log}(f_\theta(x_t,a_t),\ell_t(a_t))$
is $1$-exp-concave on $\Delta_d$. Continuous exponential weights predicts $\widehat f_t=f_{\bar\theta_t}$, where
$\bar\theta_t$ is the mean of the density on $\Delta_d$ proportional to
$\exp\bigl(-\sum_{\tau<t}\ell_{\log}(f_\theta(x_\tau,a_\tau),\ell_\tau(a_\tau))\bigr)$. It satisfies
Assumption~\ref{ass:smooth-log-loss-oracle} with $\mathrm{Reg}_{\mathrm{KL}}(T)=O(d\log(T+1))$
\citep[Theorem~7]{hazan2006logarithmic}. Log-concave sampling gives efficient implementations
\citep[Section~2.1]{hazan2006logarithmic}.

\paragraph{Logistic classes.} The efficient oracle for logistic classes below has a guarantee only for binary
losses, $\ell_t(a)\in\{0,1\}$. When the losses are binary, it applies directly. When they are not, it can be used through
\emph{Bernoullization}, in the spirit of \citet[Algorithm~2]{agrawal12analysis} and \citet[Remark~5]{bakhtiari2025eluder}, which
replaces each observed loss $\ell_t(a)\in[0,1]$ by a fresh draw $y_t(a)\sim\mathrm{Bernoulli}(\ell_t(a))$. Each draw has
mean $\ell_t(a)$, so this gives an instance with losses in $\{0,1\}$, the same $f^\star$ in
Assumption~\ref{ass:realizability}, the same expected regret, and the same $L_T^\star$. All our results therefore apply to
it with the oracle.

Let
$\mathcal F=\{f_\theta:(x,a)\mapsto\sigma(\langle\theta,\phi(x,a)\rangle):\|\theta\|_2\le B\}$ with
$\sigma(z)=1/(1+e^{-z})$ and $\phi(x,a)\in\mathbb R^d$, $\|\phi(x,a)\|_2\le1$, so that $B$ bounds how
close predictions get to $0$ and $1$. For binary losses, the log loss of $f_\theta$ is the logistic
loss of $\langle\theta,\phi(x,a)\rangle$. The improper algorithm of \citet{jezequel20efficient}
predicts $\widehat f_t(x_t,a)=\sigma(\hat z_t(\phi(x_t,a)))$ from its real-valued prediction $\hat z_t$
and satisfies Assumption~\ref{ass:smooth-log-loss-oracle} for binary losses with
$\mathrm{Reg}_{\mathrm{KL}}(T)\le d(1+B)\log(1+BT)+2$
\citep[Theorem~4, with regularization $1/B^2$]{jezequel20efficient}.
Proper
algorithms need a factor $e^{\Omega(B)}$ for logarithmic regret, as \citet{foster2018logistic} point out
using the lower bounds of \citet{hazan2014logistic}.
With Bernoullization, it also applies to losses that are not binary.

\paragraph{Weighted oracles directly.} The finite- and linear-class oracles above also satisfy
\eqref{app:eq:weighted-oracle} without the conversion, with the same $\mathrm{Reg}_{\mathrm{KL}}(T)$, when run on
the weighted log loss $\mathcal L_t$. Here we view $\mathcal L_t$ as a function of the prediction vector
$z=f(x_t,\cdot)\in[0,1]^{O_t}$, and write $\mathcal L_t(z)$. Both oracles rest on one property of $\mathcal L_t$.

\begin{proposition}[Exp-concavity of the weighted log loss]
\label{app:prop:weighted-expconcavity}
For each round $t$, the map $z\mapsto e^{-\mathcal L_t(z)}$ is concave on $[0,1]^{O_t}$, that is,
$\mathcal L_t$ is $1$-exp-concave.
\end{proposition}
\begin{proof}
For $y\in[0,1]$, the map $z\mapsto e^{-\ell_{\log}(z,y)}=z^y(1-z)^{1-y}$ is concave on $[0,1]$, that
is, the log loss is $1$-exp-concave \citep[Proposition~6]{foster2021efficient}. Since
$\alpha_t\ge0$ and $\sum_{a\in O_t}\alpha_t(a)=1$,
\[
e^{-\mathcal L_t(z)}=\prod_{a\in O_t}\Bigl(z(a)^{\ell_t(a)}\bigl(1-z(a)\bigr)^{1-\ell_t(a)}\Bigr)^{\alpha_t(a)}
\]
is a weighted geometric mean of nonnegative concave functions, and is therefore concave
\citep{koolen2024}.
\end{proof}

\subsection{Adaptive Tuning of the Learning Rate}
\label{app:adaptive-tuning}

Lemmas~\ref{lem:smooth-key} and~\ref{thm:ccsb-dec} bound the regret of a round in the same form:
\begin{align*}
\langle P-Q,f\rangle-\gamma I_P(\widehat f,f)&\le\frac{6}{\gamma h}\langle P,f\rangle,
&&\text{(Lemma~\ref{lem:smooth-key}, $\gamma h\ge4$)}\\
\langle\bar p-q,f\rangle-\gamma I_{\pi}(\widehat f,f)&\le\frac{12A}{\gamma}\langle\bar p,f\rangle.
&&\text{(Lemma~\ref{thm:ccsb-dec}, $\gamma\ge8A$)}
\end{align*}
Both right sides are $c/\gamma$ times the learner's expected loss, with $c=6/h$ for $h$-smooth
bandits and $c=12A$ for CCSB. Summing over rounds gives regret of order
$\frac c\gamma L_T^\star+\gamma \mathrm{Reg}_{\mathrm{KL}}(T)$. Theorems~\ref{thm:smooth-regret} and~\ref{thm:ccsb-regret}
balance the two terms with $\gamma$ of order $\sqrt{cL_T^\star/\mathrm{Reg}_{\mathrm{KL}}(T)}$, which requires $L_T^\star$.
Lemma~\ref{app:lem:adaptive-tuning} replaces $L_T^\star$ by the loss observed so far. The floor
$c^2$ in \eqref{app:eq:adaptive-schedule} keeps $\gamma_t\ge c$, so both bounds apply at every
round.

\begin{lemma}[Adaptive tuning]
\label{app:lem:adaptive-tuning}
Let $c>0$ and $0\le Y_{\max}\le c$. At each round $t$, the learner incurs a loss $Y_t\in[0,Y_{\max}]$ that is fixed given
$\mathcal H_{t+1}$, and the comparator has expected loss $Z_t\ge0$. Let $L_T^\star:=\mathbb E[\sum_tZ_t]$ and
$\mathrm{Reg}_T:=\mathbb E[\sum_tY_t]-L_T^\star$. At each round $t\le T$, the learner uses the
learning rate
\begin{equation}
\gamma_t=\sqrt{c^2+\frac{c}{\mathrm{Reg}_{\mathrm{KL}}(T)+1}\sum_{\tau<t}Y_\tau},
\label{app:eq:adaptive-schedule}
\end{equation}
and $\gamma_{T+1}$ denotes the same formula at $t=T+1$. Suppose that Assumption~\ref{ass:realizability} and \eqref{app:eq:weighted-oracle} hold, that each draw is independent of $\ell_t$ given $\mathcal H_t$, and that every round satisfies
\begin{equation}
\mathbb E[Y_t\mid\mathcal H_t]-Z_t
\le\frac{c}{\gamma_t}\,\mathbb E[Y_t\mid\mathcal H_t]+\gamma_tI_t,
\label{app:eq:adaptive-per-round}
\end{equation}
where $I_t$ is the information of round $t$ in Appendix~\ref{app:info-bounds}. Then
\begin{equation}
\mathrm{Reg}_T
\le4\sqrt{c\bigl(\mathrm{Reg}_{\mathrm{KL}}(T)+1\bigr)L_T^\star}
+20c\bigl(\mathrm{Reg}_{\mathrm{KL}}(T)+1\bigr).
\label{app:eq:adaptive-regret}
\end{equation}
\end{lemma}
\begin{proof}
Let $L_t:=\sum_{\tau\le t}Y_\tau$. Since $0\le Y_t\le Y_{\max}$, the schedule
\eqref{app:eq:adaptive-schedule} is nondecreasing in $t$ and $\mathbb E[\gamma_{T+1}^2]<\infty$, as
Lemma~\ref{app:lem:info-random-weights} requires. Since $\gamma_t$ is fixed given $\mathcal H_t$,
$\mathbb E\bigl[\mathbb E[Y_t\mid\mathcal H_t]/\gamma_t\bigr]=\mathbb E[Y_t/\gamma_t]$. Summing
\eqref{app:eq:adaptive-per-round} over rounds, taking expectations, and applying
Lemma~\ref{app:lem:info-random-weights} gives
\begin{equation}
\mathrm{Reg}_T\le\mathbb E\Bigl[\sum_{t=1}^T\frac{cY_t}{\gamma_t}\Bigr]
+\bigl(\mathrm{Reg}_{\mathrm{KL}}(T)+2\bigr)\sqrt{\mathbb E[\gamma_{T+1}^2]}.
\label{app:eq:adaptive-sum}
\end{equation}
We bound the first term. By \eqref{app:eq:adaptive-schedule},
\begin{align*}
\gamma_t^2=c^2+\frac{cL_{t-1}}{\mathrm{Reg}_{\mathrm{KL}}(T)+1}
\ge\frac{c(Y_t+L_{t-1})}{\mathrm{Reg}_{\mathrm{KL}}(T)+1}=\frac{cL_t}{\mathrm{Reg}_{\mathrm{KL}}(T)+1}.
&&\text{($Y_t\le Y_{\max}\le c$)}
\end{align*}
Hence, with $0/0:=0$,
\begin{align*}
\sum_{t=1}^T\frac{cY_t}{\gamma_t}
&\le\sqrt{c\bigl(\mathrm{Reg}_{\mathrm{KL}}(T)+1\bigr)}\sum_{t=1}^T\frac{Y_t}{\sqrt{L_t}}\\
&\le2\sqrt{c\bigl(\mathrm{Reg}_{\mathrm{KL}}(T)+1\bigr)L_T}\\
&\le2\bigl(\mathrm{Reg}_{\mathrm{KL}}(T)+1\bigr)\gamma_{T+1}.
\end{align*}
The first inequality uses $\gamma_t^2\ge cL_t/(\mathrm{Reg}_{\mathrm{KL}}(T)+1)$, the second uses $\sum_{t=1}^T \frac{Y_t}{\sqrt{L_t}} \leq \int_{0}^{L_T} \frac{1}{\sqrt{z}}\, dz = 2 \sqrt{L_T}$, a standard inequality for adaptive learning rate tuning in online learning~\citep[Lemma~3.5]{auer2002adaptive}, and the third uses
$\gamma_{T+1}^2\ge cL_T/(\mathrm{Reg}_{\mathrm{KL}}(T)+1)$, which holds by
\eqref{app:eq:adaptive-schedule}. Substituting this bound into \eqref{app:eq:adaptive-sum},
\begin{align*}
\mathrm{Reg}_T
&\le2\bigl(\mathrm{Reg}_{\mathrm{KL}}(T)+1\bigr)\mathbb E[\gamma_{T+1}]+\bigl(\mathrm{Reg}_{\mathrm{KL}}(T)+2\bigr)\sqrt{\mathbb E[\gamma_{T+1}^2]}\\
&\le4\bigl(\mathrm{Reg}_{\mathrm{KL}}(T)+1\bigr)\sqrt{\mathbb E[\gamma_{T+1}^2]}.
\end{align*}
The second inequality uses Jensen's inequality and $\mathrm{Reg}_{\mathrm{KL}}(T)\ge0$, which holds
by Lemma~\ref{app:lem:info-bound} since each $I_t\ge0$. It remains to solve for $\mathrm{Reg}_T$. If $\mathrm{Reg}_T\le0$, there is nothing to prove.
Otherwise, setting $t=T+1$ in the schedule \eqref{app:eq:adaptive-schedule} and taking
expectations,
\[
\mathbb E[\gamma_{T+1}^2]=c^2+\frac{c\,\mathbb E[L_T]}{\mathrm{Reg}_{\mathrm{KL}}(T)+1}
=c^2+\frac{c\bigl(L_T^\star+\mathrm{Reg}_T\bigr)}{\mathrm{Reg}_{\mathrm{KL}}(T)+1},
\]
since $\mathbb E[L_T]=\mathbb E[\sum_tY_t]=L_T^\star+\mathrm{Reg}_T$. Squaring
$\mathrm{Reg}_T\le4(\mathrm{Reg}_{\mathrm{KL}}(T)+1)\sqrt{\mathbb E[\gamma_{T+1}^2]}$ and substituting,
\[
\mathrm{Reg}_T^2
\le16c\bigl(\mathrm{Reg}_{\mathrm{KL}}(T)+1\bigr)\mathrm{Reg}_T+16c^2\bigl(\mathrm{Reg}_{\mathrm{KL}}(T)+1\bigr)^2+16c\bigl(\mathrm{Reg}_{\mathrm{KL}}(T)+1\bigr)L_T^\star.
\]
Solving this quadratic inequality for $\mathrm{Reg}_T$,
\begin{align*}
\mathrm{Reg}_T
&\le16c\bigl(\mathrm{Reg}_{\mathrm{KL}}(T)+1\bigr)+\sqrt{16c^2\bigl(\mathrm{Reg}_{\mathrm{KL}}(T)+1\bigr)^2+16c\bigl(\mathrm{Reg}_{\mathrm{KL}}(T)+1\bigr)L_T^\star}\\
&\le20c\bigl(\mathrm{Reg}_{\mathrm{KL}}(T)+1\bigr)+4\sqrt{c\bigl(\mathrm{Reg}_{\mathrm{KL}}(T)+1\bigr)L_T^\star}.
\end{align*}
The first inequality uses $x^2\le ux+v\Rightarrow x\le u+\sqrt v$, and the second uses
$\sqrt{u+v}\le\sqrt u+\sqrt v$.
\end{proof}

\section{Regret Lower Bounds}
\label{app:lower}

This appendix proves Theorems~\ref{thm:smooth-lower} and~\ref{thm:ccsb-lower}. Both follow from
one lower bound for the $K$-armed contextual bandit problem. At each round $t$ of this problem,
the learner observes a context $x_t$, selects an arm $a_t\in[K]$, and observes only its loss
$\ell_t(a_t)\in[0,1]$. The losses satisfy Assumption~\ref{ass:realizability} with
$\mathcal A=[K]$. The regret compares the learner with the best arm in each context:
\[
\mathrm{Reg}_T:=\mathbb E\Bigl[\sum_{t=1}^T\ell_t(a_t)\Bigr]-L_T^\star,
\qquad
L_T^\star:=\mathbb E\Bigl[\sum_{t=1}^T\min_{a\in[K]}f^\star(x_t,a)\Bigr].
\]
Appendix~\ref{app:lower-scalar} proves the lower bound for this problem.
Appendix~\ref{app:lower-smooth} proves Theorem~\ref{thm:smooth-lower} by instantiating the
$K$-armed problem with $K$ intervals of $[0,1]$ as arms, and Appendix~\ref{app:lower-ccsb} proves
Theorem~\ref{thm:ccsb-lower} by instantiating it with $K$ disjoint combinatorial actions as arms.

\subsection{A $K$-Armed Lower Bound}
\label{app:lower-scalar}

\begin{theorem}[$K$-armed lower bound]
\label{app:thm:lower-scalar}
For any integer $K\ge2$, $N\ge K$, $T\ge K\log N/\log K$, and $L\in[0,T]$, there is a
$K$-armed problem with a class $\mathcal F$ satisfying $|\mathcal F|\le N$ such that for every
learner there is an environment satisfying Assumption~\ref{ass:realizability} with
$L_T^\star\le L$ on which
\[
\mathrm{Reg}_T\ge c\left(\sqrt{\frac{KL\log N}{\log K}}+\frac{K\log N}{\log K}\right),
\]
where $c>0$ is a universal constant.
\end{theorem}

\begin{proof}
Let $J=\lfloor\log N/\log K\rfloor$. Since $N\ge K$, we have $\log N/\log K\ge1$, so
$\lfloor z\rfloor\ge z/2$ for $z\ge1$ gives $J\ge\log N/(2\log K)$. Also
$KJ\le K\log N/\log K\le T$.

\paragraph{Context blocks and the function class.}
We add zero-loss padding to the construction in the proof of
\citet[Theorem~3]{qin2026optimal}. A context block is a run of consecutive rounds with the same
context. There are $J$ hard blocks of $\tau$ rounds, each with its own context $\bar x_i$,
followed by a dummy block $B_0$ of zero-loss rounds with context $\bar x_0$:
\[
(x_1,\ldots,x_T)=\Bigl(\underbrace{\bar x_1,\ldots,\bar x_1}_{B_1:\ \tau\text{ rounds}},\ \ldots,\
\underbrace{\bar x_J,\ldots,\bar x_J}_{B_J:\ \tau\text{ rounds}},\
\underbrace{\bar x_0,\ldots,\bar x_0}_{B_0:\ T-J\tau\text{ rounds}}\Bigr),
\]
where $\tau\ge K$ and $J\tau\le T$ are chosen in each case. The padding lets the noisy case
choose $\tau$ from $L$ rather than from $T$. Let
$\mathcal F=\{f_\theta:\theta\in[K]^J\}$, where $\theta=(k_1^\star,\ldots,k_J^\star)$ lists a good arm
$k_i^\star\in[K]$ for each hard context $\bar x_i$, and $f_\theta$ is defined in each case below.
Then $|\mathcal F|=K^J\le N$. The losses are independent with means $f_\theta$, so
Assumption~\ref{ass:realizability} holds. Let $\theta\sim\mathrm{Unif}([K]^J)$. Some $\theta$
attains at least the average, so by $J\ge\log N/(2\log K)$ it suffices to show
\begin{equation}
\mathbb E\bigl[\mathrm{Reg}_T\bigr]\ge2c\bigl(\sqrt{KJL}+KJ\bigr),
\label{app:eq:lower-target}
\end{equation}
where the expectation is over $\theta$.

\paragraph{Deterministic case: $L<32KJ$.}
Set $\tau=K$, so that $J\tau=KJ\le T$, and give the good arm loss $0$ and every other arm
loss $1$:
\[
f_\theta(x_t,a)=
\begin{cases}
0, & t\in B_i,\ a=k_i^\star,\\
1, & t\in B_i,\ a\ne k_i^\star,\\
0, & t\in B_0.
\end{cases}
\]
Then $L_T^\star=0\le L$, and each round of $B_i$ that misses $k_i^\star$ costs regret $1$. Before
the learner finds $k_i^\star$, every loss it sees in $B_i$ is $1$, so the arms it tries do not depend
on $k_i^\star$. Given the history before $B_i$, $k_i^\star$ is uniform on $[K]$, so the $j$-th distinct
arm the learner tries is $k_i^\star$ with probability $1/K$. In that case the learner misses
$k_i^\star$ in at least $j-1$ rounds, which fit in $B_i$ since $\tau=K$. If the learner repeats arms, some arms are never tried in $B_i$. Each of them is $k_i^\star$ with probability $1/K$, and in that case the learner misses $k_i^\star$ in all $K$ rounds of $B_i$, which is at least $j-1$ for every $j\le K$. So the bound below still holds.
Summing over the $J$
hard blocks,
\begin{align}
\mathbb E\bigl[\mathrm{Reg}_T\bigr]
&\ge\sum_{i=1}^J\frac1K\sum_{j=1}^K(j-1)
&&\text{(each mistake costs $1$)}\nonumber\\
&=\frac{J(K-1)}2\ge\frac{KJ}4.
&&\text{($K\ge2$)}
\label{app:eq:lower-deterministic}
\end{align}

\paragraph{Noisy case: $L\ge32KJ$.}
Set $\tau=\lfloor L/(2J)\rfloor$. Since $L\ge32KJ$, we have $\tau\ge16K$. Using
$\lfloor z\rfloor\ge z/2$ again,
\[
\frac L{4J}\le\tau\le\frac L{2J}
\quad\Longrightarrow\quad
\frac L4\le J\tau\le\frac L2\le\frac T2.
\]
Draw independent Bernoulli losses with means
\[
f_\theta(x_t,a)=
\begin{cases}
\tfrac12, & t\in B_i,\ a=k_i^\star,\\[2pt]
\tfrac12+\Delta, & t\in B_i,\ a\ne k_i^\star,\\[2pt]
0, & t\in B_0,
\end{cases}
\qquad
\Delta=\sqrt{\frac K\tau}\le\frac14.
\]
The comparator has mean loss $\frac12$ on the hard rounds and zero afterward, so
$L_T^\star=J\tau/2\le L/4\le L$. Given the history before $B_i$ and the learner's internal randomness, the rounds of $B_i$ form
the instance of \citet[Lemma~22]{qin2026optimal} (a restatement of \citealt[Proposition~2]{kveton2015tight}) with $m=1$, $K$ arms, rewards $1-\ell$, and $\tau\ge16K$. So
the expected loss in $B_i$ exceeds $\tau/2$ by at least $c_0\sqrt{K\tau}$, for a universal
constant $c_0>0$. Summing over the $J$ hard blocks and using $J\tau\ge L/4$,
\begin{equation}
\mathbb E\bigl[\mathrm{Reg}_T\bigr]\ge c_0J\sqrt{K\tau}=c_0\sqrt{KJ\cdot J\tau}\ge\frac{c_0}2\sqrt{KJL}.
\label{app:eq:lower-noisy}
\end{equation}

\paragraph{Combining the two cases.}
The deterministic construction gives the additive term, and the noisy construction gives the
square-root term. In their respective ranges,
\[
\sqrt{KJL}+KJ\le
\begin{cases}
(1+4\sqrt2)\,KJ, & L<32KJ,\\[2pt]
\bigl(1+1/(4\sqrt2)\bigr)\sqrt{KJL}, & L\ge32KJ.
\end{cases}
\]
Thus \eqref{app:eq:lower-deterministic} and \eqref{app:eq:lower-noisy} give
\eqref{app:eq:lower-target} with
\[
c=\frac12\min\left\{\frac1{4(1+4\sqrt2)},\frac{c_0}{2(1+1/(4\sqrt2))}\right\}.\qedhere
\]
\end{proof}

\subsection{Proof of $h$-smooth Lower Bounds}
\label{app:lower-smooth}

\begin{proof}
Let $K=\lfloor1/h\rfloor\ge2$. In the construction from the proof of
Theorem~\ref{app:thm:lower-scalar}, give every action in $[(k-1)/K,k/K)$ the loss of arm $k$,
closing the last interval at $1$. The losses are then constant on each interval. So a learner on $[0,1]$
acts as a $K$-armed learner that plays the interval containing its action. The uniform
distribution on the best interval has density $K\le1/h$, so it lies in $\mathcal Q_h$ and
achieves $\min_af^\star(x,a)$. Hence $\mathrm{Smooth}_h(x)=\min_af^\star(x,a)$, and $L_T^\star$ and
$\mathrm{Reg}_T$ equal their $K$-armed values. Since $N\ge1/h\ge K$ and $K\log N/\log K\le\log N/(h\log2)=\frac1h\log_2N\le T$,
Theorem~\ref{app:thm:lower-scalar} gives $L_T^\star\le L$ and
\begin{align*}
\mathrm{Reg}_T
&\ge c\left(\sqrt{\frac{KL\log N}{\log K}}+\frac{K\log N}{\log K}\right)
&&\text{(Theorem~\ref{app:thm:lower-scalar})}\\
&\ge\frac c2\left(\sqrt{\frac{L\log N}{h\log(1/h)}}+\frac{\log N}{h\log(1/h)}\right).
&&\text{($K\ge1/(2h)$, $\log K\le\log(1/h)$)}
\end{align*}
This is Theorem~\ref{thm:smooth-lower} with the universal constant $c/2$ in place of $c$.
\end{proof}

\subsection{Proof of CCSB Lower Bounds}
\label{app:lower-ccsb}

\begin{proof}
Let $K=A/M\ge2$, and let the feasible combinatorial actions be the $K$ disjoint sets
$\bar s_k=\{(k-1)M+1,\ldots,kM\}$, as in the proof of \citet[Theorem~3]{qin2026optimal}. In the
construction from the proof of Theorem~\ref{app:thm:lower-scalar}, give every arm of $\bar s_k$
the loss of arm $k$. Selecting $\bar s_k$ then reveals the loss of arm $k$ and incurs $M$ times
that loss. A learner here then acts as a $K$-armed learner that plays arm $k$ when it selects
$\bar s_k$, with losses scaled by $M$. The comparator's loss then scales by $M$, since
$\min_{s\in\mathcal S}\langle s,f^\star(x,\cdot)\rangle=M\min_{k\in[K]}f_\theta(x,k)$. Hence
$L_T^\star$ and $\mathrm{Reg}_T$ are $M$ times their $K$-armed values. Since $N\ge A/M=K$ and
$K\log N/\log K\le K\log N/\log2=\frac AM\log_2N\le T$, Theorem~\ref{app:thm:lower-scalar} with
budget $L/M\in[0,T]$ gives $L_T^\star\le M\cdot L/M=L$ and
\begin{align*}
\mathrm{Reg}_T
&\ge cM\left(\sqrt{\frac{KL\log N}{M\log K}}+\frac{K\log N}{\log K}\right)
&&\text{(Theorem~\ref{app:thm:lower-scalar} with budget $L/M$)}\\
&=c\left(\sqrt{\frac{AL\log N}{\log(A/M)}}+\frac{A\log N}{\log(A/M)}\right).
&&\text{($MK=A$)}\qedhere
\end{align*}
\end{proof}

\section{Limitations of Alternative Approaches}
\label{app:limitations}

We discuss two other approaches that may seem more natural than ours. The first extends the analysis of FastCB
\citep{foster2021efficient} directly to continuous actions, and Appendix~\ref{app:fastcb-extension}
explains why this is difficult. The second is proper learning, which plays only distributions in the
comparator class. Appendix~\ref{app:proper} shows that proper learners cannot achieve first-order regret in general, regardless of their oracle. For CCSB, Appendix~\ref{app:unweighted-oracle} shows that on $M$-sets, a batch oracle improves our DEC bound for Algorithm~\ref{alg:ccsb} by at most a constant factor.

\subsection{Difficulties with the Natural Analogue of FastCB}
\label{app:fastcb-extension}

Lemma~4 of \citet{foster2021efficient} relies on the fact that the greedy action $\widehat a$ satisfies
$\widehat f(\widehat a)\le\widehat f(a)$ for every $a$. Its natural continuous analogue, the smoothed greedy
distribution
$\widehat Q\in\arg\min_{Q'\in\mathcal Q_h}\langle Q',\widehat f\rangle$, lacks this property, so the lemma does not carry over directly. The obstacle below is specific to this proof
route and does not rule out other analyses. We fix a round and its context and drop both from the
notation.

\paragraph{Lemma 4 of FastCB.}
Let $a^\star\in\arg\min_{a\in[A]}f(a)$. Lemma~4 bounds
the
estimation error at the optimum $\widehat f(\widehat a)-f(a^\star)$ by on-policy quantities under FastCB's sampling
distribution $p$. When $a^\star\ne\widehat a$, it multiplies this term by $p(a^\star)\cdot\frac1{p(a^\star)}$
and expands
\[
\frac1{p(a^\star)}=A+\frac{\gamma\bigl(\widehat f(a^\star)-\widehat f(\widehat a)\bigr)}{\widehat f(\widehat a)}.
\]
The factor $1/p(a^\star)$ thus grows like $\gamma$, but only through the predicted gap
$\widehat f(a^\star)-\widehat f(\widehat a)\ge0$. When $f(a^\star)<\widehat f(\widehat a)$, the error
$\widehat f(a^\star)-f(a^\star)$ exceeds this gap, so the proof pays for $1/p(a^\star)$ with a squared error
weighted by $p(a^\star)$.

\paragraph{Continuous actions.}
Let the comparator be $Q\in\mathcal Q_h$, with $\widehat Q$ in the role of $\widehat a$. The
estimation error at the optimum then becomes $\langle\widehat Q,\widehat f\rangle-\langle Q,f\rangle$.
Since $\langle\widehat Q,\widehat f\rangle$ is an average, the predicted gap $\widehat f(a)-\langle\widehat Q,\widehat f\rangle$ can be negative for some actions $a$. Even when accurately predicted, these actions can offset actions with $f(a)>\langle\widehat Q,\widehat f\rangle$, allowing $\langle Q,f\rangle<\langle\widehat Q,\widehat f\rangle$ even though the prediction error falls short of the predicted gap on the latter actions.
A natural fallback
drops the gaps instead and applies the AM--GM inequality at each action:
\[
\langle\widehat Q,\widehat f\rangle-\langle Q,f\rangle
\le\langle Q,\widehat f-f\rangle
\le\frac{\langle Q,\widehat f\rangle}{\gamma h}+\gamma h\,I_Q(\widehat f,f).
\]
Its error term is under $Q$, but the oracle controls the error only under the learner's distribution
$P$. Moving the error term to $P$ costs the density ratio,
\[
I_Q(\widehat f,f)=\int\frac{dQ}{dP}\bigl(\sqrt{\widehat f}-\sqrt f\bigr)^2dP\le\Bigl\|\frac{dQ}{dP}\Bigr\|_\infty I_P(\widehat f,f).
\]
This ratio is of order $\gamma$ for inverse gap weighting, including the distribution $P$ of
Algorithm~\ref{alg:smooth} with its greedy atom. Since $dQ/d\mu\le1/h$ and $P\ge w\mu$, it follows that
$dQ/dP\le1/(hw)$. The definition of $w$ gives
\begin{equation}
\frac1{h\,w(a)}=\frac1h+\frac{\gamma\bigl(\widehat f(a)-\widehat f(\widehat a)\bigr)}{2\widehat f(\widehat a)}.
\label{app:eq:ratio-identity}
\end{equation}
This is analogous to the identity for $1/p(a^\star)$ above, with $A$ replaced by $1/h$. For actions $a$ whose predicted gap is of order $\widehat f(\widehat a)$, the quantity $1/(hw(a))$ is of order $\gamma$. The coefficient of $I_P(\widehat f,f)$ thus becomes of order
$\gamma^2h$, rather than of order $\gamma$ as in Lemma~\ref{lem:smooth-off-policy}. Along this route, the
regret is instead at best of order
\[
\min_{\gamma>0}\Bigl\{\frac{L_T^\star}{\gamma h}+\gamma^2h\,\mathrm{Reg}_{\mathrm{KL}}(T)\Bigr\}
\asymp(L_T^\star)^{2/3}\bigl(\mathrm{Reg}_{\mathrm{KL}}(T)/h\bigr)^{1/3},
\]
and other choices of the AM--GM parameter give the same rate.

Algorithm~\ref{alg:smooth} keeps the greedy action $\widehat a$ as an atom, so every predicted gap
$\widehat f(a)-\widehat f(\widehat a)$ is nonnegative. Like Lemma~4, the proof of
Lemma~\ref{lem:smooth-off-policy} then pays for $1/(hw(a))$ with this gap at every action, through
\eqref{app:eq:ratio-identity}, rather than with information.

\subsection{Negative Results for Proper Learning in the $h$-Smoothed Regret Setting}
\label{app:proper}

For contextual bandits with $h$-smoothed regret, following the convention in PAC learning, we say that a learner is proper if it plays a distribution $P_t\in\mathcal Q_h$ after every history. We design an environment where the
density cap $1/h$ forces a proper learner to play outside a known zero-loss set. Searching too much is then costly when all
actions outside that set have the same loss. Searching too little can leave a better action undiscovered.
Theorem~\ref{app:thm:proper-dec} shows this tension in the DEC objective, and Theorem~\ref{app:cor:proper-converse} shows that
it keeps proper learners from being first-order.

\textbf{The ``spillover'' environments.}
The following collection of environments will be the basis of our lower bound arguments.
Fix a context, $h\in(0,1)$, and an integer $K\ge2$. We partition $\mathcal A$ into $K$
cells $U_1,\ldots,U_K$ with $\mu(U_j)=\omega$ and a zero-loss set $Z$ with $\mu(Z)=h-\omega$. We write $\mathcal U$ for the union of
the cells. Then $\mu(Z)+K\omega=1$ gives
$\omega=\frac{1-h}{K-1}$. A non-atomic $\mu$ can be split into sets of any prescribed measures, so this partition exists
whenever $\mu(Z)=h-\omega\ge0$, which holds exactly when $K\ge1/h$. Under the reference model $\widehat f$, every cell has mean
loss $\frac12$. The model $f_j$ lowers the mean loss of a single cell $U_j$, by some $\Delta\in(0,\frac12]$. The comparator
$Q_j$ has density $1/h$ on $Z\cup U_j$ and $0$ elsewhere.
\begin{center}
\begin{tabular}{lcccc}
\hline
Region & $\mu$ & Mean loss under $\widehat f$ & Mean loss under $f_j$ & Mass under $Q_j$\\
\hline
$Z$ & $h-\omega$ & $0$ & $0$ & $1-\frac\omega h$\\
$U_j$ & $\omega$ & $\frac12$ & $\frac12-\Delta$ & $\frac\omega h$\\
$U_i$, $i\ne j$ & $\omega$ & $\frac12$ & $\frac12$ & $0$\\
\hline
\end{tabular}
\end{center}

\emph{Regret split.} The density cap implies that every $P\in\mathcal Q_h$ assigns at most
$\mu(Z)/h=1-\omega/h$ mass to $Z$ and at most $\mu(U_j)/h=\omega/h$ mass to each cell $U_j$.
Consequently, every $P\in\mathcal Q_h$ must assign at least $\omega/h$ mass to $\mathcal U$.

Since $Q_j$ assigns exactly this minimum mass to $\mathcal U$, and all of it to $U_j$, it minimizes
both $\langle Q,\widehat f\rangle$ and $\langle Q,f_j\rangle$ over $Q\in\mathcal Q_h$.

To understand the regret of $P$ under $f_j$, we decompose it as
\begin{equation}
\begin{aligned}
\langle P-Q_j,f_j\rangle
&=\langle P-Q_j,\widehat f\rangle+\langle P-Q_j,f_j-\widehat f\rangle\\
&=\frac12\bigl(P(\mathcal U)-Q_j(\mathcal U)\bigr)-\Delta\bigl(P(U_j)-Q_j(U_j)\bigr)\\
&=\underbrace{\frac12\left(P(\mathcal U)-\frac{\omega}{h}\right)}_{\text{extra exploration}}
+\underbrace{\Delta\left(\frac{\omega}{h}-P(U_j)\right)}_{\text{missed improvement}}.
\end{aligned}
\label{app:eq:regret-split}
\end{equation}
Both terms are nonnegative and capture two distinct sources of regret:

\begin{itemize}
\item \textbf{Extra exploration.} The first term measures the regret under the reference model
$\widehat f$, incurred by assigning more than the minimum required mass $\omega/h$ to $\mathcal U$.
\item \textbf{Missed improvement.} The second term measures the additional regret under $f_j$,
incurred by assigning less mass to the improved cell $U_j$ than the optimal comparator $Q_j$.
This term can be positive even when $P$ assigns exactly the minimum required mass to $\mathcal U$.
\end{itemize}

\begin{theorem}[DEC lower bound for proper learning]
\label{app:thm:proper-dec}
Let $\gamma>0$ and $K\le\gamma$. Given the above spillover environment, with $\widehat f$ and $f_1,\ldots,f_K$ as
defined in its table, set $\Delta:=\frac K{4\gamma}$. For every
$P\in\mathcal Q_h$ and every $k\in\arg\min_jP(U_j)$,
\[
\mathrm{dec}_\gamma(P;\widehat f,f_k)
\ \ge\ \frac{K}{8\gamma}\,\langle P,\widehat f\rangle
\ \ge\ \frac{K}{8\gamma}\min_{Q\in\mathcal Q_h}\langle Q,\widehat f\rangle\ >\ 0,
\]
where $\mathrm{dec}_\gamma$ is \eqref{eq:dec-definition} with $\mathcal Q=\mathcal Q_h$. So the bound also holds for
$\sup_{f\in\mathcal F}\mathrm{dec}_\gamma(P;\widehat f,f)$ for every $\mathcal F\supseteq\{f_1,\ldots,f_K\}$.
\end{theorem}

\begin{proof}
Since $Q_k$ minimizes $\langle Q,f_k\rangle$ over $\mathcal Q_h$,
$\mathrm{dec}_\gamma(P;\widehat f,f_k)=\langle P-Q_k,f_k\rangle-\gamma\,I_P(\widehat f,f_k)$. We bound the regret term below and the
information term above, both by multiples of $P(\mathcal U)$.

By the choice of $k$, $U_k$ is the cell with the least mass, $P(U_k)\le P(U_j)$ for every $j$. Since the $K\ge2$ cells
partition $\mathcal U$ (cf.\ the averaging in \citealp[Lemma~5.1]{foster2021statistical}),
\[
P(\mathcal U)\ =\ \sum_{j=1}^KP(U_j)\ \ge\ K\,P(U_k)\ \ge\ 2P(U_k).
\]

\emph{Regret term.} In \eqref{app:eq:regret-split}, the extra exploration $\frac12(P(\mathcal U)-\frac\omega h)$ is at least $\Delta(P(\mathcal U)-\frac\omega h)$, since
$\Delta\le\frac12$ and $P(\mathcal U)\ge\frac\omega h$. So
\[
\langle P-Q_k,f_k\rangle\ \ge\ \Delta\Bigl(P(\mathcal U)-\frac\omega h\Bigr)+\Delta\Bigl(\frac\omega h-P(U_k)\Bigr)
\ =\ \Delta\bigl(P(\mathcal U)-P(U_k)\bigr)\ \ge\ \frac\Delta2\,P(\mathcal U),
\]
where the last step uses $P(U_k)\le\frac12P(\mathcal U)$.

\emph{Information gain term.} For now, let $\Delta\in(0,1/4]$ be arbitrary.
The models $\widehat f$ and $f_k$ differ only on $U_k$, where they equal $1/2$ and
$1/2-\Delta$, respectively. Hence, by \eqref{eq:information},
\[
\gamma I_P(\widehat f,f_k)
=\gamma\left(\sqrt{\tfrac12}-\sqrt{\tfrac12-\Delta}\right)^2P(U_k)
\le\gamma\Delta^2P(U_k)
\le\frac{\gamma\Delta^2}{K}P(\mathcal U).
\]
The first inequality follows because $x\mapsto\sqrt x$ is $1$-Lipschitz on $[1/4,1]$,
and the second uses $P(U_k)\le P(\mathcal U)/K$.

\emph{Choosing $\Delta$.} Combining the above bounds gives
\[
\mathrm{dec}_\gamma(P;\widehat f,f_k)
\ge\left(\frac\Delta2-\frac{\gamma\Delta^2}{K}\right)P(\mathcal U).
\]
The right-hand side is a concave quadratic in $\Delta$, maximized at
$\Delta=K/(4\gamma)$, which lies in $(0,1/4]$ since $\gamma\ge K$.
Substituting this choice gives
\[
\mathrm{dec}_\gamma(P;\widehat f,f_k)
\ge\frac K{16\gamma}P(\mathcal U)
=\frac K{8\gamma}\langle P,\widehat f\rangle
\ge\frac K{8\gamma}\min_{Q\in\mathcal Q_h}\langle Q,\widehat f\rangle>0,
\]
where the equality uses $\langle P,\widehat f\rangle=\frac12P(\mathcal U)$,
the second inequality uses $P\in\mathcal Q_h$, and the last inequality follows from
$\langle Q,\widehat f\rangle=\frac12Q(\mathcal U)\ge\frac{\omega}{2h}>0$ for every $Q\in\mathcal Q_h$.

\end{proof}

Theorem~\ref{app:thm:proper-dec} shows that no proper distribution attains the DEC bound behind our upper bound.
Lemma~\ref{lem:smooth-key} shows that Algorithm~\ref{alg:smooth}, which is not proper, plays distributions $P$ whose DEC
objective is at most $C\langle P,f\rangle/(\gamma h)$, for a constant $C$. To compare, let $\mu$ be non-atomic, $\gamma h\ge4$,
and $K:=\lfloor\gamma\rfloor$, so that $\frac\gamma2\le K\le\gamma$ and $K\ge\max\{2,1/h\}$, and the environment exists. Since
$f_k\le\widehat f$, Theorem~\ref{app:thm:proper-dec} gives every $P\in\mathcal Q_h$ and $k\in\arg\min_jP(U_j)$
\[
\mathrm{dec}_\gamma(P;\widehat f,f_k)\ \ge\ \frac K{8\gamma}\,\langle P,f_k\rangle\ \ge\ \frac1{16}\,\langle P,f_k\rangle,
\]
which exceeds $C\langle P,f_k\rangle/(\gamma h)$ once $\gamma h>16C$.

\begin{theorem}[Proper learners are not first-order]
\label{app:cor:proper-converse}
Let $\mu$ be non-atomic, $h\in(0,\frac12]$, and $T\ge\frac4h\log^2\frac4h$, and let $L:=\sqrt{T/h}$. Fix a context. There is a class $\mathcal F$ of $|\mathcal F|=\lceil3L\rceil+3$ models, each with
comparator loss $L_T^\star\le L$, such that every proper learner has, for some $f^\star\in\mathcal F$ and noiseless losses
$\ell_t=f^\star$, which satisfy Assumption~\ref{ass:realizability},
\[
\mathrm{Reg}_T\ \ge\ \frac{(hT)^{1/4}}{96\sqrt{\log(T/h)}}\Bigl(\sqrt{\frac{L_T^\star\log|\mathcal F|}h}+\frac{\log|\mathcal F|}h\Bigr).
\]

\end{theorem}

\textbf{Remark.} In contrast, by Theorem~\ref{app:thm:smooth-adaptive}, Algorithm~\ref{alg:smooth} with Vovk's algorithm as the log-loss regression oracle, for which $\mathrm{Reg}_{\mathrm{KL}}(T)=\log|\mathcal F|$,
has regret at most of the order of the term in parentheses on this class.

\begin{proof}
\textbf{The construction.}
Take the spillover environment with $\Delta:=\frac12$, so that $U_j$ has zero loss under $f_j$. Let
\[
K:=\lceil3L\rceil+2,\qquad f_0:=\widehat f,\qquad \mathcal F:=\{f_0,f_1,\ldots,f_K\}.
\]
Since $T\ge\frac4h\log^2\frac4h$ and $h\le\frac12$, we have
$L=\sqrt{T/h}\ge\frac2h\log\frac4h\ge4\log8>8$.
In particular, $K\ge1/h$, so the spillover environment exists.
Recall that $\omega=(1-h)/(K-1)=\Theta(1/K)$.
More precisely, since $h\le\frac12$ and $3L\le K-1\le4L$, we have
\begin{equation}
\frac L8\le\frac{T\omega}{h}=\frac{(1-h)L^2}{K-1}\le\frac L3.
\label{app:eq:spill-T}
\end{equation}
We first verify that $L_T^\star\le L$ in all $K+1$ environments.
Under $f_j$, the comparator $Q_j$ incurs zero loss, so $L_T^\star=0$.
Under $f_0$, every $Q_j$ is optimal, giving
\[
L_T^\star=\frac{T\omega}{2h}\le\frac L6\le L.
\]

\noindent\textbf{Regret lower bound.}
Fix a proper learner. We will show that there exists an $f^\star\in\mathcal F$ such that
\[
\mathrm{Reg}_T\ge\frac{T\omega}{6h}\ge\frac L{48}.
\]
For each $i\in\{0,\ldots,K\}$, let $\mathbb P_i$ denote the law of the learner's trajectory,
including its sampling distributions, when the losses are $\ell_t=f_i$ at every round.
Write $\mathbb E_i$ and $\Pr_i$ for expectation and probability under $\mathbb P_i$.

Let $N_j$ and $N$ be the numbers of rounds with $a_t\in U_j$ and $a_t\in\mathcal U$, respectively, so
that $N=N_1+\cdots+N_K$. Since $a_t\sim P_t$ given the history, for every $i\in\{0,\ldots,K\}$,
\begin{equation}
\mathbb E_iN\ =\ \sum_{t=1}^T\mathbb E_i\,P_t(\mathcal U)\qquad\text{and}\qquad\mathbb E_iN_j\ =\ \sum_{t=1}^T\mathbb E_i\,P_t(U_j).
\label{app:eq:count-identity}
\end{equation}

We distinguish two cases according to the learner's behavior under $f_0$.
If $\mathbb E_0N>\frac{4T\omega}{3h}$, we take $f^\star=f_0$.
The learner's total loss is $\frac12N$, so
\[
\mathrm{Reg}_T=\frac12\mathbb E_0N-\frac{T\omega}{2h}
>\frac12\cdot\frac{4T\omega}{3h}-\frac{T\omega}{2h}=\frac{T\omega}{6h}.
\]

For the rest of the proof, we assume that $\mathbb E_0N\le\frac{4T\omega}{3h}$.
Let $k\in\arg\min_{j\in[K]}\mathbb E_0N_j$. By averaging,
\[
\mathbb E_0N_k\le\frac1K\sum_{j=1}^K\mathbb E_0N_j
=\frac{\mathbb E_0N}{K}\le\frac{4T\omega}{3hK}.
\]
We take $f^\star=f_k$. Since $L_T^\star=0$ and every $P_t\in\mathcal Q_h$ satisfies
$P_t(\mathcal U)\ge\omega/h$, \eqref{app:eq:count-identity} gives
\[
\mathrm{Reg}_T=\frac12\bigl(\mathbb E_kN-\mathbb E_kN_k\bigr)
\ge\frac12\left(\frac{T\omega}{h}-\mathbb E_kN_k\right).
\]
It therefore suffices to show that $\mathbb E_kN_k\le\frac{2T\omega}{3h}$.

Recall that for any probability measures $P,Q$ and measurable $Z\in[0,B]$, the relative expectation transfer inequality gives
\[
\mathbb E_P Z\le 2\mathbb E_Q Z+2B D_H^2(P,Q).
\]
Indeed, integrate $(\sqrt{dP})^2\le 2\,dQ+2(\sqrt{dP}-\sqrt{dQ})^2$ against $Z$,
with densities taken relative to a common dominating measure.

Since the learner is proper, $P_t(U_k)\le\omega/h$ at every round. Applying this inequality to
$\sum_{t=1}^T P_t(U_k)$ and using \eqref{app:eq:count-identity} gives
\[
\mathbb E_kN_k\le2\mathbb E_0N_k+
\frac{2T\omega}{h}D_H^2(\mathbb P_k,\mathbb P_0).
\]
Since the models agree outside $U_k$, the trajectory laws coincide on $\{N_k=0\}$.
Thus
\begin{align*}
D_H^2(\mathbb P_k,\mathbb P_0)
&=2-2\int\sqrt{d\mathbb P_k\,d\mathbb P_0}
\le 2-2\Pr_0(N_k=0)\\
&=2\Pr_0(N_k>0)\le2\mathbb E_0N_k.
\end{align*}
By \eqref{app:eq:spill-T}, $L\ge6$, and $K\ge3L+2$, we have
$2+4T\omega/h\le2+4L/3\le(3L+2)/2\le K/2$.
Combining these bounds gives
\[
\mathbb E_kN_k\le\left(2+\frac{4T\omega}{h}\right)\mathbb E_0N_k
\le\frac K2\cdot\frac{4T\omega}{3hK}=\frac{2T\omega}{3h}.
\]
Consequently,
\[
\mathrm{Reg}_T\ge\frac12\left(\frac{T\omega}{h}-\frac{2T\omega}{3h}\right)
=\frac{T\omega}{6h}.
\]
In both cases, \eqref{app:eq:spill-T} gives $\mathrm{Reg}_T\ge L/48$.

\noindent\textbf{Comparison with the first-order bound.}
Since $L\ge4$ and $T\ge\frac4h\log^2\frac4h$, we have
\[
\log|\mathcal F|\le\log(3L+4)\le\log(4L)
=\log\frac4h+\frac12\log(hT)\le\sqrt{hT}.
\]
Also, $|\mathcal F|\le 3L+4\le 4L\le L^2=T/h$, so $\log|\mathcal F|\le\log(T/h)$.
Combining both bounds on $\log|\mathcal F|$ with $L_T^\star\le L$ gives
\begin{align*}
\mathrm{Reg}_T
&\ge\frac L{48}=\frac{(hT)^{1/4}}{96}\sqrt{\frac Lh}+\frac{\sqrt{hT}}{96h}\\
&\ge\frac{(hT)^{1/4}}{96\sqrt{\log(T/h)}}
\left(\sqrt{\frac{L_T^\star\log|\mathcal F|}{h}}+\frac{\log|\mathcal F|}{h}\right).\qedhere
\end{align*}
\end{proof}

\subsection{Negative Results for Using an Unweighted Regression Oracle}
\label{app:unweighted-oracle}

In Section~\ref{sec:ccsb}, we mention that a natural idea of updating the loss predictors online $\widehat f_t$ in Algorithm~\ref{alg:ccsb} is through using a batch-mode (unweighted) online log-loss regression oracle. Indeed, using an unweighted batch-mode online square-loss regression oracle, \citet{qin2026optimal} design an algorithm for realizable CCSB problems with minimax optimal regret guarantees. However, in this section, we argue that the usage of a weighted online log-loss regression oracle seems necessary, as the induced (unweighted) DEC objective has a lower bound (Corollary~\ref{app:cor:batch-dec}) that, when combined with a log-loss regression oracle, gives a suboptimal first-order regret of order $\sqrt{AML_T^\star\log|\mathcal F|}+AM\log|\mathcal F|$.

First, we formally define a batch-mode unweighted regression oracle.

\begin{assumption}[Batch-mode online log-loss oracle]
\label{ass:ccsb-batch-oracle}
At each round $t$, the oracle produces one predictor $\widehat f_t$ using
past observations. After the learner selects $s_t$, the oracle receives the losses of all
selected arms together.
For every (possibly adaptively chosen) sequence of contexts,
combinatorial actions, and observed losses, the oracle guarantees
\begin{equation}
\label{eq:ccsb-batch-oracle-guarantee}
\begin{aligned}
&\sum_{t=1}^{T}\sum_{a\in s_t}
  \ell_{\log}\!\left(\widehat f_t(x_t,a),\ell_t(a)\right)-\inf_{f\in\mathcal F}\sum_{t=1}^{T}\sum_{a\in s_t}
  \ell_{\log}\!\left(f(x_t,a),\ell_t(a)\right)
  \le\mathrm{Reg}_{\mathrm{KL,Batch}}(T)
\end{aligned}
\end{equation}
for a known bound $\mathrm{Reg}_{\mathrm{KL,Batch}}(T)$, where $\ell_{\log}$ is the log loss
from Assumption~\ref{ass:smooth-log-loss-oracle}.
\end{assumption}

We note that due to delayed feedback in batching, $\mathrm{Reg}_{\mathrm{KL,Batch}}(T)$ is generally larger than the non-batch-mode regret bound $\mathrm{Reg}_{\mathrm{KL}}(T)$.
\citet{joulani13online} gives a black-box conversion from a regular online learner with regret bound $\mathrm{Reg}_{\mathrm{KL}}(T)$
to a batch-mode online learner, with regret
$\mathrm{Reg}_{\mathrm{KL,Batch}}(T) = M\mathrm{Reg}_{\mathrm{KL}}(T)$. For example, Vovk's algorithm admits $\mathrm{Reg}_{\mathrm{KL}}(T) = \log|\Fcal|$, which can be turned into a batch-mode algorithm with regret $\mathrm{Reg}_{\mathrm{KL,Batch}}(T) = M \log|\Fcal|$.

Assumption~\ref{ass:ccsb-batch-oracle} bounds the batch oracle's cumulative log-loss regret against the best fixed predictor in $\mathcal F$, counting each selected arm once. For a distribution $p$ over $\mathcal S$, the expected weight of arm $a$ is therefore its selection probability $\bar p(a):=\mathbb E_{s\sim p}[s(a)]$. The information gain of the batch oracle is
\[
I_{\bar p}(\widehat f,f):=\sum_{a\in\mathcal A}\bar p(a)\left(\sqrt{\widehat f(a)}-\sqrt{f(a)}\right)^2.
\]
Under realizability (Assumption~\ref{ass:realizability}), summing the Hellinger--KL inequality \eqref{app:eq:hellinger-kl} over the selected arms and rounds and applying Assumption~\ref{ass:ccsb-batch-oracle} gives
\[
\mathbb E\Bigl[\sum_{t=1}^TI_{\bar p_t}(\widehat f_t,f_t^\star)\Bigr]\le\mathrm{Reg}_{\mathrm{KL,Batch}}(T),
\]
where $p_t$ is the distribution of the played combinatorial action $s_t$. Replacing $I_\pi$ by $I_{\bar p}$ in the DEC objective of Lemma~\ref{thm:ccsb-dec} gives its natural analogue for the batch oracle,
\[
\sup_{q\in\mathcal S}\left\{\langle\bar p-q,f\rangle-\gamma I_{\bar p}(\widehat f,f)\right\}.
\]
The following corollary gives an adaptive lower bound on this objective for $M$-sets, matching the first-order per-round upper bound of Lemma~\ref{thm:ccsb-dec} up to constant factors.

\begin{corollary}[DEC lower bound for batch oracles]
\label{app:cor:batch-dec}
Let $\mathcal S$ be the collection of all unordered $M$-sets of $A$ arms, with $1\le M\le A/2$, and let $\gamma\ge A$. There exist
$\widehat f,f_1,\ldots,f_K$ with $K=A-M+1$ such that the class $\Fcal = \cbr{f_1,\ldots,f_K}$
and every
distribution $p$ over $\mathcal S$ satisfy
\[
\sup_{f\in\mathcal F,\ q\in\mathcal S}\Bigl\{\langle\bar p-q,f\rangle-\gamma\,I_{\bar p}(\widehat f,f)\Bigr\}
\ \ge\ \frac A{16\gamma}\,\langle\bar p,\widehat f\rangle\ \ge\ \frac A{32\gamma}.
\]
\end{corollary}

\begin{proof}
We embed the spillover environment of Theorem~\ref{app:thm:proper-dec} in CCSB. Let $\mu$ be uniform on the $A$
arms and $h:=M/A$. Take any $M-1$ arms as the zero-loss set $Z$ and the other $K=A-M+1$ arms as singleton cells
$U_1,\ldots,U_K$. Then
\[
\omega\ =\ \frac1A\ =\ \frac{1-h}{K-1}\qquad\text{and}\qquad\mu(Z)\ =\ \frac{M-1}A\ =\ h-\omega,
\]
so this is the spillover environment. Let $\widehat f,f_1,\ldots,f_K$ be its models, with $\Delta:=\frac K{4\gamma}$.
Model $f_k$'s optimal distribution $Q_k$ is uniform over an $M$-set $Z\cup U_k$, so $Q_k=q_k/M$, where
$q_k:=\mathbf 1_{Z\cup U_k}\in\mathcal S$.

Fix such a $p$ and let $P:=\bar p/M$, so that $P(a)$ is the probability that a uniformly random arm of the
played set is $a$. Every feasible set has $M$ arms and $\bar p(a)\le1$, so $P$ is a distribution with
$P(a)\le\frac1M=\frac{\mu(a)}h$, that is, $P\in\mathcal Q_h$.
With this notation, we first have
\[
\langle\bar p,\widehat f\rangle = M \langle P,\widehat f\rangle.
\]
Furthermore, for every $k$, since $\bar p(a)=MP(a)$ for every arm $a$,
\[
I_{\bar p}(\widehat f,f_k)=M\sum_{a\in\mathcal A}P(a)\left(\sqrt{\widehat f(a)}-\sqrt{f_k(a)}\right)^2=M\,I_P(\widehat f,f_k).
\]
Together with $q_k=MQ_k$, this gives
\begin{equation}
\langle\bar p-q_k,f_k\rangle-\gamma\,I_{\bar p}(\widehat f,f_k)\ =\ M\bigl(\langle P-Q_k,f_k\rangle-\gamma\,I_P(\widehat f,f_k)\bigr).
\label{app:eq:batch-scaling}
\end{equation}
Take $k\in\arg\min_jP(U_j)$. Since $K\le A\le\gamma$, Theorem~\ref{app:thm:proper-dec} applies. Since $f_k\in\mathcal F$
and $q_k\in\mathcal S$,
\[
\sup_{f\in\mathcal F,\ q\in\mathcal S}\Bigl\{\langle\bar p-q,f\rangle-\gamma I_{\bar p}(\widehat f,f)\Bigr\}
\ \ge\ M\,\mathrm{dec}_\gamma(P;\widehat f,f_k)\ \ge\ \frac{MK}{8\gamma}\langle P,\widehat f\rangle
\ =\ \frac K{8\gamma}\langle\bar p,\widehat f\rangle\ \ge\ \frac A{16\gamma}\langle\bar p,\widehat f\rangle,
\]
where the first inequality uses \eqref{app:eq:batch-scaling} and that $Q_k$ minimizes $\langle Q,f_k\rangle$ over
$\mathcal Q_h$, the second is Theorem~\ref{app:thm:proper-dec}, and the last uses $K=A-M+1\ge\frac A2$.
Finally, since $|Z|=M-1$, every $M$-set $s\in\mathcal S$ contains at least one arm outside $Z$, where $\widehat f$ equals $1/2$. Thus, $\langle s,\widehat f\rangle\ge1/2$. Since $\bar p=\sum_{s\in\mathcal S}p(s)\,s$ is a convex combination of $M$-sets, linearity gives
\[
\langle\bar p,\widehat f\rangle=\sum_{s\in\mathcal S}p(s)\langle s,\widehat f\rangle\ge\frac12\sum_{s\in\mathcal S}p(s)=\frac12,
\]
which proves the second inequality of the corollary.
\end{proof}

\begin{proposition}[Batch-oracle rate]
\label{app:prop:batch-rate}
Under Assumptions~\ref{ass:realizability} (realizability), \ref{ass:ccsb-access} (linear optimization), and~\ref{ass:ccsb-batch-oracle},
Theorem~\ref{thm:ccsb-regret} holds for Algorithm~\ref{alg:ccsb} run with the batch oracle, with $\mathrm{Reg}_{\mathrm{KL,Batch}}(T)$ in place of $\mathrm{Reg}_{\mathrm{KL}}(T)$.
With Vovk's algorithm, $\mathrm{Reg}_{\mathrm{KL,Batch}}(T)\le M\log|\mathcal F|$, so
\[
\mathrm{Reg}_T\ \lesssim\ \sqrt{AML_T^\star\log|\mathcal F|}+AM\log|\mathcal F|.
\]
\end{proposition}

\begin{proof}
Every played set contains its anchor, so the second line of \eqref{eq:ccsb-coverage} gives $\pi_t\le\bar p_t$. Hence, $I_{\bar p_t}\ge I_{\pi_t}$, and Lemma~\ref{thm:ccsb-dec} gives, for every $f:\mathcal A\to[0,1]$ and $q\in\mathcal S$,
\[
\langle\bar p_t-q,f\rangle-\gamma I_{\bar p_t}(\widehat f_t,f)\lesssim\frac A\gamma\langle\bar p_t,f\rangle.
\]

As shown before Corollary~\ref{app:cor:batch-dec},
\[
\mathbb E\Bigl[\sum_{t=1}^TI_{\bar p_t}(\widehat f_t,f_t^\star)\Bigr]\le\mathrm{Reg}_{\mathrm{KL,Batch}}(T).
\]
The rest of the proof of Theorem~\ref{thm:ccsb-regret} is unchanged. Vovk's bound $\mathrm{Reg}_{\mathrm{KL,Batch}}(T)\le M\log|\mathcal F|$ holds because the summed log loss over at most $M$ arms is $1/M$-exp-concave.
\end{proof}

By Corollary~\ref{app:cor:batch-dec}, and since $f_j\le\widehat f$, the batch oracle's information gain improves
the DEC bound of Lemma~\ref{thm:ccsb-dec} by at most a constant on $M$-sets. So in our analysis, the two
oracles differ only in
their oracle regret, $\mathrm{Reg}_{\mathrm{KL,Batch}}(T)$ versus $\mathrm{Reg}_{\mathrm{KL}}(T)$.

\subsection{Limitations of Second-Order Bounds through the DEC}
\label{app:nef-obstruction}

Two of the three terms in our per-round bound on the DEC objective scale with the predicted optimal loss $\widehat f(\widehat a)$
(Lemmas~\ref{lem:smooth-greedy} and~\ref{lem:smooth-off-policy}). One possible form of a second-order bound could instead scale with the variance of
the loss at the best arm. We show
that, for losses whose variance is much smaller than their mean and for some predictions, no exploration distribution bounds the
DEC objective at this scale, even when the oracle learns the distribution of the losses. This does not rule out second-order regret through analyses other than per-round bounds on the DEC objective \citep{wang2024more,jia2024variance}.

We consider the discrete-action setting with a fixed context, $A:=|\mathcal A|\ge2$ arms, $\mu$ uniform, and $h=1/A$, so that
$\mathcal Q_h=\Delta(\mathcal A)$. The losses follow a one-parameter natural exponential family (NEF). Fix a
$\sigma$-finite base measure $\nu$ on $\mathbb R$ that is not concentrated at one point, and let $G(\theta):=\log\int e^{\theta y}\,\nu(dy)$.
The family consists of the distributions $P_\theta(dy):=e^{\theta y-G(\theta)}\,\nu(dy)$ with $\theta$ in the interior of $\{G<\infty\}$. We index the family by
the mean $m=G'(\theta)$, and write $P_m$ for the member with mean $m$ and $\mathrm{Var}(P_m)$ for its variance. When the
mean loss is $f$, the loss of arm $a$ has distribution $P_{f(a)}$.

We assume that, for some $m_{\max}>0$ and $p>1$, the means of the NEF include $(0,m_{\max}]$ and
$\mathrm{Var}(P_m)/m^p$ lies between positive constants on $(0,m_{\max}]$. In particular, $\mathrm{Var}(P_m)/m\to0$ as $m\to0$.
For exponentially distributed losses, $\nu$ is the Lebesgue measure on $(0,\infty)$ and $P_m$ is the exponential distribution with mean $m$, so $\mathrm{Var}(P_m)=m^2$ and $p=2$.
For losses on $[0,1]$ with density proportional to $e^{\theta y}$, $p=2$ also holds for any $m_{\max}<1$, since
$\mathrm{Var}(P_m)/m^2$ is continuous and positive on $(0,1)$ and tends to $1$ as $m\to0$. Indeed, $G(\theta)=\log\bigl((e^\theta-1)/\theta\bigr)$, so $m=G'(\theta)=-1/\theta-e^\theta/(1-e^\theta)$ and $\mathrm{Var}(P_m)=G''(\theta)=1/\theta^2-e^\theta/(1-e^\theta)^2$. As $m\to0$, $\theta\to-\infty$, and the exponential terms vanish faster than $1/\theta^2$. Thus, $\mathrm{Var}(P_m)/m^2\to1$.

We measure information by the KL divergence between the true and
predicted loss distributions,
\[
I_P^{\mathrm{KL}}(\widehat f,f):=\int\mathrm{KL}\bigl(P_{f(a)}\,\|\,P_{\widehat f(a)}\bigr)\,P(da),
\]
in place of $I_P(\widehat f,f)$. This is the expected excess log loss of $\widehat f$, which a log-likelihood oracle for
the NEF controls.
\begin{proposition}[No second-order DEC bound for low-variance NEF losses]
\label{app:prop:nef-obstruction}
In the discrete-action setting above, for any $C>0$ and $\gamma_{\min}>0$, the following holds. There is a predictor $\widehat f:\mathcal A\to(0,m_{\max}]$, depending only on
$C$, $\gamma_{\min}$ and the setting, such that for every $\gamma\ge\gamma_{\min}$ and
every $P\in\Delta(\mathcal A)$,%
\[
\sup_{f:\mathcal A\to(0,m_{\max}],\ Q\in\Delta(\mathcal A)}\Bigl\{\langle P-Q,f\rangle-\gamma I_P^{\mathrm{KL}}(\widehat f,f)-C\,\frac{A\,\mathrm{Var}(P_{f(a_f^\star)})}{\gamma}\Bigr\}
\ >\ 0,
\]
where $a_f^\star\in\arg\min_af(a)$ is the best action under $f$.

\end{proposition}

\begin{proof}
Fix $C,\gamma_{\min}>0$, an action $\widehat a$, and $\beta\in(0,m_{\max}]$.
For $0<\varepsilon\le\beta/2$, let the oracle predict $\widehat f(\widehat a)=\varepsilon$
and $\widehat f(a)=\beta$ for every $a\ne\widehat a$, so $\widehat a$ is the unique minimizer of $\widehat f$. At the end we choose one $\varepsilon$ that works for all $\gamma\ge\gamma_{\min}$ and $P\in\Delta(\mathcal A)$.
Here $\lesssim$ hides constants depending only on the NEF and $m_{\max}$.

Fix any such $\gamma$ and $P$. Write $s=1-P(\widehat a)$ for the probability of exploring.
We construct two pairs of (ground-truth model, benchmark action distribution) $(f,Q)$, which we call ``attacks'', and show that at least one satisfies
\[
\underbrace{\langle P-Q,f\rangle-\gamma I_P^{\mathrm{KL}}(\widehat f,f)}_{\text{value of }(f,Q)\text{ (regret minus information)}}
\ >\ C\,\frac{A\,\mathrm{Var}(P_{f(a_f^\star)})}{\gamma}.
\]

\textbf{Exploitation attack.}
Among the actions other than $\widehat a$, choose an action $a_0$ that the learner is least likely to play under $P$.
We construct $f$ so that $f$ and $\widehat f$ differ only in their predictions on $a_0$. The learner incurs regret whenever it plays another action, but only a play of $a_0$ can reveal the error.
Since the $A-1$ non-greedy actions share mass $s$, their minimum probability satisfies $P(a_0)\le s/(A-1)$.

Recall that $\widehat f$ predicts $\widehat f(a_0)=\beta$. Set $f(a_0)=\varepsilon/2$ and $f(a)=\widehat f(a)$ for all $a\ne a_0$.
The comparator $Q=\delta_{a_0}$ always plays $a_0$.
We evaluate both $P$ and $Q$ under $f$. Every other action has mean loss at least $\varepsilon$, so its gap to $a_0$ is at least $\varepsilon/2$.

The prediction is correct everywhere except at $a_0$. On this action the true loss distribution is $P_{f(a_0)}=P_{\varepsilon/2}$ and
the predicted one is $P_{\widehat f(a_0)}=P_\beta$. Thus $I_P^{\mathrm{KL}}(\widehat f,f)=P(a_0)\,\mathrm{KL}_\varepsilon$, where $\mathrm{KL}_\varepsilon:=\mathrm{KL}(P_{\varepsilon/2}\,\|\,P_\beta)$. Hence
\begin{align*}
\langle P-Q,f\rangle-\gamma I_P^{\mathrm{KL}}(\widehat f,f)
&\ge (1-P(a_0))\,\frac{\varepsilon}{2}-\gamma P(a_0)\,\mathrm{KL}_\varepsilon\\
&=\frac{\varepsilon}{2}-P(a_0)\left(\frac{\varepsilon}{2}+\gamma\,\mathrm{KL}_\varepsilon\right)\\
&\ge\frac{\varepsilon}{2}-s\,\frac{\beta+\gamma\,\mathrm{KL}_\varepsilon}{A-1},
\end{align*}
where the last step uses $P(a_0)\le s/(A-1)$ and $\varepsilon/2\le\beta$.

\textbf{Exploration attack.} Take $f=\widehat f$ and $Q=\delta_{\widehat a}$.
The information is zero, and the value is $\langle P,\widehat f\rangle-\varepsilon=s(\beta-\varepsilon)$.

\textbf{Combining the two attacks.}
As $s$ increases, the exploitation bound decreases and the exploration bound increases.
Equating them gives
\[
\underbrace{\frac{\varepsilon}{2}-s\,\frac{\beta+\gamma\,\mathrm{KL}_\varepsilon}{A-1}}_{\text{exploitation attack}}
=
\underbrace{s(\beta-\varepsilon)}_{\text{exploration attack}}
\quad\Longleftrightarrow\quad
s=s^\star:=\frac{\varepsilon/2}{\beta-\varepsilon+\frac{1}{A-1}(\beta+\gamma\,\mathrm{KL}_\varepsilon)}.
\]
At $s^\star$ both bounds equal $s^\star(\beta-\varepsilon)$.
For $s\le s^\star$ the exploitation attack achieves at least this value, and for $s\ge s^\star$ the exploration attack does.
Thus one of the two attacks satisfies
\begin{equation}\label{app:eq:nef-min}
\langle P-Q,f\rangle-\gamma I_P^{\mathrm{KL}}(\widehat f,f)
\ \ge\ (\beta-\varepsilon)\cdot\frac{\varepsilon/2}{\beta-\varepsilon+\frac{1}{A-1}(\beta+\gamma\,\mathrm{KL}_\varepsilon)}.
\end{equation}

\textbf{Existence of a suitable $\varepsilon$.}
Both attacks keep $f(\widehat a)=\varepsilon$, so $f(a_f^\star)\le\varepsilon$. Since $\mathrm{Var}(P_m)/m^p$ lies between
positive constants,
$\mathrm{Var}(P_{f(a_f^\star)})\lesssim f(a_f^\star)^p\le\varepsilon^p\lesssim\mathrm{Var}(P_\varepsilon)$. As $C>0$ is arbitrary, we
absorb this constant into $C$. So it suffices to extend
\eqref{app:eq:nef-min} to
\[
    \langle P-Q,f\rangle-\gamma I_P^{\mathrm{KL}}(\widehat f,f)
    \ \ge\ \frac{(\beta-\varepsilon)\varepsilon/2}
    {\beta-\varepsilon+\frac{1}{A-1}(\beta+\gamma\,\mathrm{KL}_\varepsilon)}
    \ >\ C\,\frac{A\,\mathrm{Var}(P_\varepsilon)}{\gamma}.
\]
\emph{A simpler sufficient condition.}
We seek an inequality whose right side is a positive constant independent of $\varepsilon$.
It will then suffice to show that the left side tends to zero as $\varepsilon\to 0^+$.
To this end, we bound $\beta-\varepsilon$ below by $\beta/2$ in the numerator and above by $\beta$ in the denominator.
The middle term is then at least
\[
    \frac{(\beta/2)(\varepsilon/2)}
    {\beta+\frac{1}{A-1}(\beta+\gamma\,\mathrm{KL}_\varepsilon)}
    =\frac{A}{\gamma}\frac{(A-1)\beta\varepsilon}{4A\bigl(A\beta/\gamma+\mathrm{KL}_\varepsilon\bigr)}
    \ge\frac{A}{\gamma}\frac{(A-1)\beta\varepsilon}{4A\bigl(A\beta/\gamma_{\min}+\mathrm{KL}_\varepsilon\bigr)},
\]
where the last step uses $\gamma\ge\gamma_{\min}$.
Comparing the last expression with $C A\,\mathrm{Var}(P_\varepsilon)/\gamma$ and canceling $A/\gamma$, it suffices to show
\begin{equation}\label{app:eq:nef-Rlow}
    \frac{\mathrm{Var}(P_\varepsilon)}{\varepsilon}
    \left(\frac{A\beta}{\gamma_{\min}}+\mathrm{KL}_\varepsilon\right)
    < \frac{(A-1)\beta}{4AC}.
\end{equation}

Indeed,
with $C,A,\beta,\gamma_{\min}$ and the NEF fixed, we claim that
\[
    \lim_{\varepsilon\to 0^+}
    \frac{\mathrm{Var}(P_\varepsilon)}{\varepsilon}
    \left(\frac{A\beta}{\gamma_{\min}}+\mathrm{KL}_\varepsilon\right)
    =0 < \frac{(A-1)\beta}{4AC}.
\]
To see this, note that $\mathrm{Var}(P_\varepsilon)/\varepsilon\lesssim\varepsilon^{p-1}\to0$ since $p>1$.
For the KL term, we use the NEF identity \citep[Lemma~22]{qin2025achieving}
\[
    \mathrm{KL}(P_\alpha\,\|\,P_\beta)=\int_\alpha^\beta\frac{u-\alpha}{\mathrm{Var}(P_u)}\,du.
\]
Taking $\alpha=\varepsilon/2$ and using $u-\varepsilon/2\le u$ and $\mathrm{Var}(P_u)\gtrsim u^p$, we obtain
\[
    0\le\frac{\mathrm{Var}(P_\varepsilon)}{\varepsilon}\,\mathrm{KL}_\varepsilon
    =\frac{\mathrm{Var}(P_\varepsilon)}{\varepsilon}
      \int_{\varepsilon/2}^{\beta}\frac{u-\varepsilon/2}{\mathrm{Var}(P_u)}\,du
    \lesssim\int_{\varepsilon/2}^{\beta}\left(\frac{\varepsilon}{u}\right)^{p-1}du
    \longrightarrow0.
\]
Extended by zero below $\varepsilon/2$, the integrand is bounded by $2^{p-1}$ and tends to zero at every $u>0$.
The limit follows by dominated convergence.

Since $C,\beta>0$ and $A\ge2$, the right side of \eqref{app:eq:nef-Rlow} is strictly positive.
For sufficiently small $\varepsilon\in(0,\beta/2]$, the left side is less than the right side.
The same $\varepsilon$ works for all $\gamma\ge\gamma_{\min}$ and $P$.
\end{proof}

\section{Experiment Details}
\label{app:experiments}

We evaluate our algorithms on two synthetic problems without contexts. We test
Algorithm~\ref{alg:ccsb} on the exact $m$-set problem of \citet{qin2026optimal}, and
Algorithm~\ref{alg:smooth} on an $h$-smooth problem with continuous actions. In both problems, we
report the cumulative pseudo-regret, which scores each played action by its true mean loss.

\subsection{Experimental Settings}
\label{app:exp-settings}

\paragraph{Exact $m$-set.}
We use a stochastic semi-bandit with $A=10$ arms, in which every combinatorial action selects exactly
$m$ arms, so that $\mathcal S=\{s\in\{0,1\}^A:\sum_as(a)=m\}$. We run $m=1,\dots,9$, since $m=10$ is
trivial. Each arm $a$ has the one-hot feature $e_a\in\mathbb R^{A}$. In each round, the learner
observes the loss $\ell_t(a)\sim\mathrm{Bernoulli}(f^\star(a))$ of every selected arm and pays their sum.

We start from the instance of \citet[Appendix~G.1]{qin2026optimal}. Its mean losses, one minus its
mean rewards, are $(0.10,0.18,0.26,0.48,0.52,0.56,0.60,0.64,0.68,0.72)$. For each $m$ and each seed,
we choose $m$ arms uniformly at random and set their mean loss to $\epsilon\in\{0,0.01,0.1\}$. The
other $10-m$ arms take the $10-m$ largest of these mean losses, assigned in increasing order of arm index. The
optimal action then selects the $m$ arms with mean loss $\epsilon$, so $L_T^\star=m\epsilon T$, and the pseudo-regret is $\sum_{t=1}^{T}(\langle s_t,f^\star\rangle-m\epsilon)$. Varying
$\epsilon$ therefore changes $L_T^\star$ while the other arms stay the same.

\paragraph{$h$-smooth continuous actions.}
The action space is $\mathcal A=[0,1]$ with the uniform base measure $\mu$, and we set $h=0.1$. We
test two mean-loss curves, each with minimum value $\epsilon$ at location $\theta$:
\begin{align*}
\text{L10:}\quad f^\star(a)&=\sigma\big(\operatorname{logit}(\epsilon)+10(a-\theta)^2\big),\\
\text{P4:}\quad f^\star(a)&=\min\{1,\ \epsilon+4(a-\theta)^2\},
\end{align*}
where $\sigma(z):=1/(1+e^{-z})$ is the logistic function and $\operatorname{logit}(p):=\log\bigl(p/(1-p)\bigr)$ is its inverse for $p\in(0,1)$.
We take $\epsilon\in\{0.01,0.02,0.05,0.1,0.5\}$ and
$\theta\in\{0.3,0.7\}$. The learner observes
$\ell_t(a_t)\sim\mathrm{Bernoulli}(f^\star(a_t))$.

Both curves are nondecreasing in $|a-\theta|$. The best comparator in $\mathcal Q_h$ is therefore
uniform on $[\theta-h/2,\theta+h/2]$, and its expected loss is
$\mathrm{Smooth}_h=\frac1h\int_{\theta-h/2}^{\theta+h/2}f^\star(a)\,da$. Hence
$L_T^\star=T\,\mathrm{Smooth}_h$. The pseudo-regret
$\sum_{t=1}^{T}(f^\star(a_t)-\mathrm{Smooth}_h)$ can be negative, because the learner may play
actions closer to $\theta$ than the comparator does.

\paragraph{Execution details.}
The $m$-set experiment runs for $T=1{,}000$ rounds with seeds 2026 to 2045, for every $m$ and
$\epsilon$. The $h$-smooth experiment runs for $T=10{,}000$ rounds with 10 seeds for each curve,
$\epsilon$, and $\theta$, so each pair of curve and $\epsilon$ has 20 runs. Within a run, all methods
receive the same loss draws. Every method with an exploration coefficient $\gamma_0$
(Appendix~\ref{app:exp-algorithms}) uses $\gamma_0=1$. Margins of error and bands come from Gaussian 95\% confidence intervals for the mean.

\subsection{Algorithms Compared}
\label{app:exp-algorithms}

Each method trains its own copy of its oracle on its own observations.

\paragraph{$m$-set oracles.}
Since the $m$-set problem has no context, each oracle estimates one mean loss per arm. Our oracle runs
a weighted Krichevsky--Trofimov (KT) estimator \citep{krichevsky81theperformance} for each arm. Let
$W_a$ be the total weight that Algorithm~\ref{alg:ccsb} has put on arm $a$, and let $S_a$ be the
weighted sum of its observed losses. The oracle then predicts the loss of arm $a$ as
$(S_a+1/2)/(W_a+1)$.
When $m=1$, every weight is 1, and this is the usual KT estimator.
\textsc{SquareCB.Comb} applies the unweighted KT estimator to the rewards $1-\ell_t(a)$. VCEE and
$\varepsilon$-greedy refit a linear regression model at the rounds $\lfloor 2^{i/2}\rfloor$.

\paragraph{$h$-smooth oracles.}
We run every method except \mbox{\textsc{ContinuousEXP4}} with each of two oracles. The first is the
exponentially weighted average (\textsc{EWA}) over 1,224 fixed curves, which include every true curve except those with $\epsilon=0.02$.
They cover both families, with minimum locations $0.25,0.26,\dots,0.75$, minimum values
$0.01,0.05,0.1,0.5$, logistic coefficients $5,10,20$, and parabolic coefficients $1,2,4$. Our
algorithm runs \textsc{EWA} on log loss with learning rate 1, so
$\mathrm{Reg}_{\mathrm{KL}}(T)\le\log 1224$ (Appendix~\ref{app:oracle-instantiations}), and the
baselines run it on squared loss with learning rate $1/2$.

The second oracle, \textsc{ERM}, predicts $\sigma(w_0+w_1\phi_1(a)+w_2\phi_2(a))$, with
$\phi_1(a)=\sqrt{3}u$, $\phi_2(a)=\frac{\sqrt{5}}{2}(3u^2-1)$, and $u=2a-1$.
Together with the constant function, these normalized shifted Legendre polynomials form an orthonormal basis under $\mu$ for the polynomials of degree at most two in $a$, so each feature has the same scale under $\mu$.
After each round, it
refits the weights by minimizing $\sum_{i\le t}[\log(1+e^{z_i})-\ell_i z_i]+\frac{1}{2}\|w\|_2^2$, where
$z_i$ is the score of the $i$-th played action. Its class contains the L10 curves but not the P4
curves.

\paragraph{Our methods.}
We run Algorithms~\ref{alg:ccsb} and~\ref{alg:smooth} with
\[
\gamma_t=\gamma_0\sqrt{144A^2+\frac{A\widehat L_{t-1}}{\mathrm{Reg}_{\mathrm{KL}}(T)}}
\quad\text{and}\quad
\gamma_t=\gamma_0\sqrt{\frac{36}{h^2}+\frac{\widehat L_{t-1}}{h\,\mathrm{Reg}_{\mathrm{KL}}(T)}},
\]
respectively, where $\widehat L_{t-1}$ is the total observed loss before round $t$. Up to constant
factors inside the square root, these are the schedules of Theorems~\ref{app:thm:ccsb-adaptive}
and~\ref{app:thm:smooth-adaptive}, multiplied by an exploration coefficient $\gamma_0$. We set
$\mathrm{Reg}_{\mathrm{KL}}(T)$ to $A(\frac{1}{2}\log T+\log 2)$, the KT regret bound with unit
weights \citep[Theorem~9.4]{cesa-bianchi06prediction}, in the $m$-set experiment, and to $\log 1224$ with \textsc{EWA} and $1$ with \textsc{ERM} in the
$h$-smooth experiment.

\paragraph{Baselines.}
In the $m$-set experiment, we compare with \textsc{SquareCB.Comb} \citep{qin2026optimal} with
$\gamma_t=\gamma_0\sqrt{At/m}$, VCEE \citep{krishnamurthy2016contextual} with its exploration parameter
set to $1$, and $\varepsilon$-greedy \citep{langford2007epoch} with exploration probability
$\max\{t^{-1/2},0.05\}$. These baselines were originally implemented to learn from reward feedback, so they receive $1-\ell_t(a)$ for
each selected arm. Since every action has exactly $m$ arms, this does not change the problem.

In the $h$-smooth experiment, we compare with \textsc{SmoothIGW} \citep{zhu2022contextuala} with
$\gamma=\gamma_0\sqrt{T/h}$, $\varepsilon$-greedy with the same exploration probability, and
\mbox{\textsc{ContinuousEXP4}} \citep[Algorithm~2]{krishnamurthy2020contextual}, which uses no
oracle. \mbox{\textsc{ContinuousEXP4}} runs over the 91 policies that are uniform on
$[0.01j,0.01j+h]$ for $j=0,\dots,90$, which include both optimal comparators, with step size
$\eta=\sqrt{2h\log 91/T}$.

\subsection{Results}
\label{app:exp-results}

\begin{figure*}[t]
\centering
\newlength{\msetw}\setlength{\msetw}{\dimexpr\linewidth-1.4em\relax}%
\newcommand{\msetrow}[2]{%
\raisebox{\dimexpr\msetw*57/486\relax}{\makebox[1.4em]{\rotatebox[origin=c]{90}{\small#2}}}%
\includegraphics[trim={0 274.8 318 0},clip,width=\dimexpr\msetw*168/486\relax]{fig_mset_curves_eps_#1.pdf}%
\includegraphics[trim={168 158.2 160 116.6},clip,width=\dimexpr\msetw*158/486\relax]{fig_mset_curves_eps_#1.pdf}%
\includegraphics[trim={326 41.5 0 233.3},clip,width=\dimexpr\msetw*160/486\relax]{fig_mset_curves_eps_#1.pdf}\par}%
{\offinterlineskip
\msetrow{0}{$\epsilon=0$}\vspace{3pt}
\msetrow{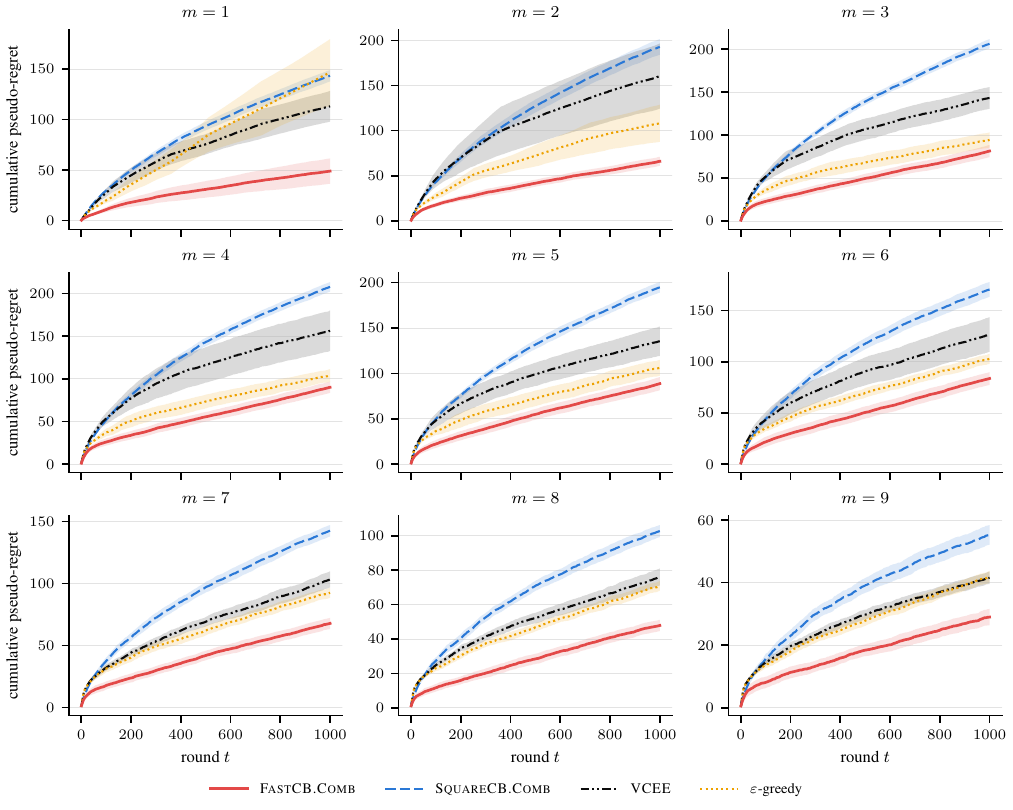}{$\epsilon=0.1$}
\hspace*{1.4em}\includegraphics[trim={0 0 0 347.3},clip,width=\msetw]{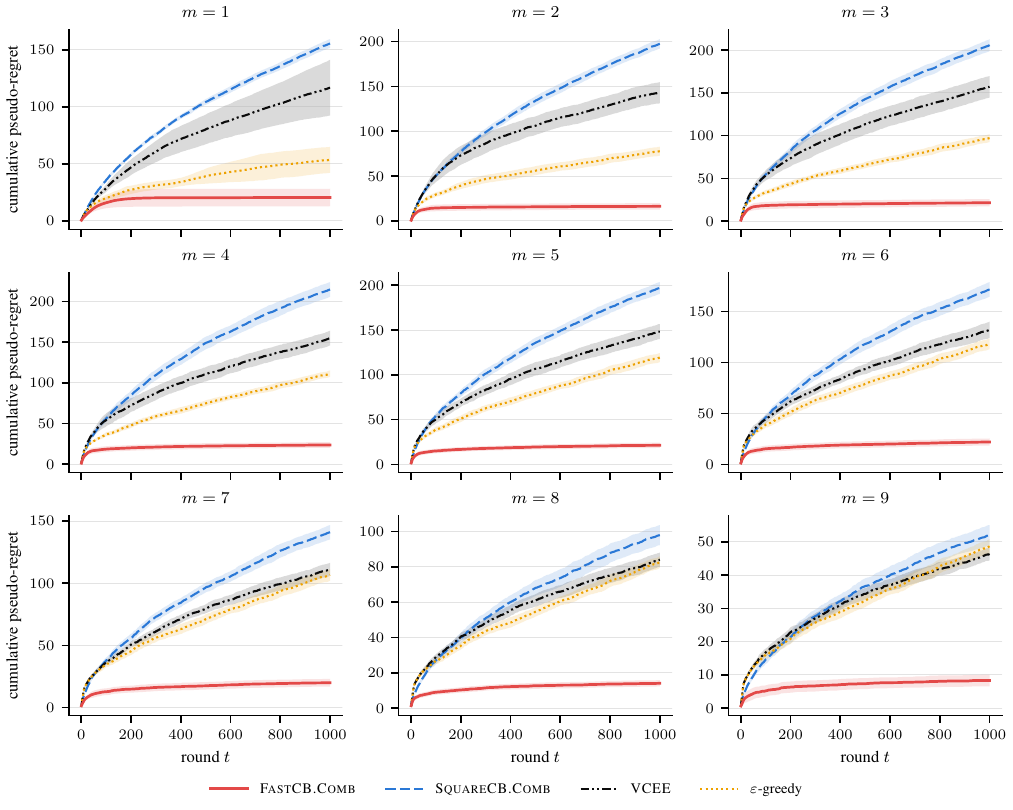}\par}
\caption{Cumulative pseudo-regret in the $m$-set experiment for $m=1$, $5$, and $9$ (columns) and $\epsilon=0$ and $0.1$ (rows). Curves are means over 20 runs. Bands are pointwise 95\% confidence intervals.
}
\label{fig:exp-mset}
\end{figure*}

\paragraph{Combinatorial bandits with $m$-sets.}
Table~\ref{tab:exp-mset} reports the final pseudo-regret at $T=1{,}000$.
Figure~\ref{fig:exp-mset} shows the cumulative pseudo-regret over time for $m=1$, $5$, and $9$ at $\epsilon=0$ and $0.1$.
Our algorithm has the lowest mean in every column, for all three values of $\epsilon$.

Our regret grows from $\epsilon=0.01$ to $0.1$ for every $m$.
From $\epsilon=0$ to $0.01$, the 95\% intervals overlap for $m=1$, $2$, $7$, and $9$.
For example, at $m=3$ it is 21.5, 31.4, and 81.4 for $\epsilon=0$, $0.01$, and $0.1$.
At $m=3$, the regret of \textsc{SquareCB.Comb} is 205.9, 211.3, and 206.4.
Raising $\epsilon$ also shrinks each gap by $\epsilon$.
So this comparison does not separate the effect of $L_T^\star$ from the effect of the gaps.

\begin{figure*}[t]
\centering
\includegraphics[width=\textwidth]{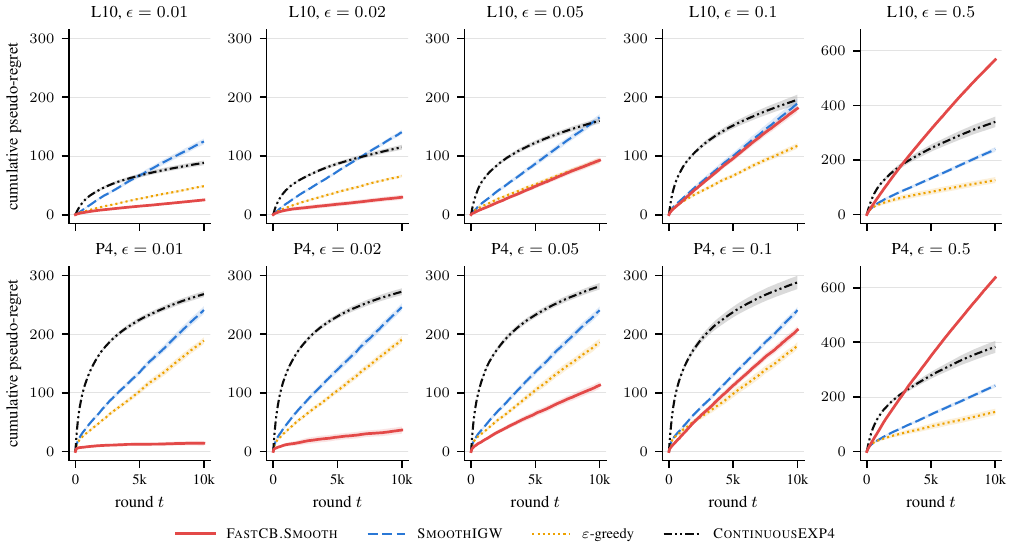}
\caption{Cumulative pseudo-regret in the $h$-smooth experiment with the \textsc{EWA} oracle. Curves are means over 20 runs. Bands are pointwise 95\% confidence intervals.
}
\label{fig:exp-hsmooth-ewa}
\end{figure*}

\paragraph{Continuous-action bandits with $h$-smooth regret.}
Table~\ref{tab:exp-hsmooth} reports the final pseudo-regret at $T=10{,}000$.
Figure~\ref{fig:exp-hsmooth-ewa} shows the cumulative pseudo-regret over time with the \textsc{EWA} oracle.
At $\epsilon=0.01$ and $0.02$, our algorithm has the lowest mean in all four cases, and its 95\% interval never overlaps that of the next best method, $\varepsilon$-greedy.
At $\epsilon=0.05$, our algorithm has the lowest mean on P4 with both oracles, and on L10 with \textsc{ERM}.
On L10 with \textsc{EWA}, it is about even with $\varepsilon$-greedy (92.6 against 92.4).
At $\epsilon=0.1$, $\varepsilon$-greedy has the lowest mean in three of the four cases.
In the fourth, P4 with \textsc{ERM}, our algorithm is about even with $\varepsilon$-greedy (191.4 against 195.5).
At $\epsilon=0.5$, our algorithm has the highest mean of the four methods in all four cases, and $\varepsilon$-greedy has the lowest.
Our algorithm's acceptance probability grows with the predicted minimum loss, so it explores more when that loss is large.
\mbox{\textsc{ContinuousEXP4}} never has the lowest mean.

\begin{table*}[t]
\centering\fontsize{8}{9.5}\selectfont\setlength{\tabcolsep}{2.7pt}
\caption{Final pseudo-regret in the $m$-set experiment at $T=1{,}000$. Entries are means over 20 runs, with 95\% margins of error in parentheses. The lowest mean in each column of each block is bold.}
\label{tab:exp-mset}
\begin{tabular}{llrrrrrrrrr}
\toprule
$\epsilon$ & Algorithm & $m=1$ & $m=2$ & $m=3$ & $m=4$ & $m=5$ & $m=6$ & $m=7$ & $m=8$ & $m=9$ \\
\midrule
$0$ & \textsc{FastCB.Comb} & \textbf{20.4 (7.7)} & \textbf{16.2 (3.6)} & \textbf{21.5 (4.3)} & \textbf{23.8 (3.5)} & \textbf{21.3 (3.0)} & \textbf{22.0 (3.4)} & \textbf{20.0 (3.1)} & \textbf{14.0 (1.8)} & \textbf{8.3 (1.8)} \\
 & \textsc{SquareCB.Comb} & 155.6 (3.9) & 197.4 (5.3) & 205.9 (7.0) & 214.8 (9.1) & 197.1 (6.6) & 171.7 (7.2) & 141.0 (5.8) & 98.0 (5.7) & 52.0 (3.0) \\
 & \textsc{VCEE} & 116.8 (24.4) & 142.9 (11.8) & 157.2 (12.6) & 155.0 (9.1) & 148.4 (8.4) & 132.2 (7.9) & 111.4 (5.1) & 84.1 (4.0) & 46.3 (1.9) \\
 & $\varepsilon$-greedy & 53.5 (11.4) & 77.7 (5.0) & 97.1 (4.6) & 111.3 (3.9) & 119.3 (5.1) & 118.3 (5.3) & 106.7 (4.7) & 82.7 (3.3) & 48.7 (2.2) \\
\midrule
$0.01$ & \textsc{FastCB.Comb} & \textbf{18.8 (8.8)} & \textbf{22.4 (3.1)} & \textbf{31.4 (5.6)} & \textbf{34.2 (7.0)} & \textbf{31.5 (5.2)} & \textbf{29.2 (3.5)} & \textbf{26.3 (3.9)} & \textbf{20.2 (2.9)} & \textbf{10.4 (2.0)} \\
 & \textsc{SquareCB.Comb} & 151.2 (4.4) & 193.7 (5.7) & 211.3 (7.4) & 209.9 (6.7) & 194.8 (7.0) & 177.3 (8.4) & 143.7 (5.6) & 102.7 (4.9) & 52.8 (3.3) \\
 & \textsc{VCEE} & 112.8 (17.5) & 162.4 (28.8) & 152.2 (9.7) & 154.4 (8.2) & 150.0 (10.8) & 131.4 (8.0) & 110.1 (5.0) & 82.9 (4.0) & 45.7 (1.9) \\
 & $\varepsilon$-greedy & 102.7 (24.4) & 77.1 (8.2) & 97.2 (4.5) & 110.2 (4.1) & 117.4 (5.0) & 116.5 (5.3) & 105.1 (4.6) & 81.5 (3.2) & 48.0 (2.1) \\
\midrule
$0.1$ & \textsc{FastCB.Comb} & \textbf{48.9 (12.5)} & \textbf{65.9 (5.1)} & \textbf{81.4 (7.0)} & \textbf{90.0 (6.6)} & \textbf{88.8 (7.2)} & \textbf{83.7 (6.2)} & \textbf{67.8 (4.5)} & \textbf{47.8 (3.3)} & \textbf{29.0 (2.6)} \\
 & \textsc{SquareCB.Comb} & 143.3 (5.6) & 192.9 (8.7) & 206.4 (5.4) & 207.6 (5.6) & 194.7 (5.9) & 170.5 (7.2) & 142.5 (4.7) & 102.7 (3.5) & 55.3 (3.1) \\
 & \textsc{VCEE} & 113.1 (15.2) & 160.6 (36.1) & 143.2 (12.7) & 156.2 (23.8) & 135.4 (16.2) & 126.6 (16.9) & 103.3 (6.4) & 76.0 (5.0) & 41.5 (2.0) \\
 & $\varepsilon$-greedy & 146.6 (33.0) & 108.2 (20.6) & 94.4 (8.9) & 103.9 (7.5) & 106.2 (8.7) & 102.9 (4.9) & 92.5 (4.0) & 70.9 (2.8) & 41.9 (1.9) \\
\bottomrule
\end{tabular}

\end{table*}

\begin{table*}[t]
\centering\fontsize{7.5}{9}\selectfont\setlength{\tabcolsep}{2pt}
\caption{Final pseudo-regret in the $h$-smooth experiment at $T=10{,}000$. Entries are means over 20 runs, with 95\% margins of error in parentheses.
In each oracle block, the lowest mean among the three methods and \mbox{\textsc{ContinuousEXP4}} is bold.
}
\label{tab:exp-hsmooth}
\begin{tabular}{llrrrrrrrrrr}
\toprule
 & & \multicolumn{5}{c}{L10} & \multicolumn{5}{c}{P4} \\
\cmidrule(lr){3-7}\cmidrule(lr){8-12}
Oracle & Algorithm & $\epsilon=0.01$ & $\epsilon=0.02$ & $\epsilon=0.05$ & $\epsilon=0.1$ & $\epsilon=0.5$ & $\epsilon=0.01$ & $\epsilon=0.02$ & $\epsilon=0.05$ & $\epsilon=0.1$ & $\epsilon=0.5$ \\
\midrule
\textsc{EWA} & \textsc{FastCB.Smooth} & \textbf{25.1 (1.8)} & \textbf{29.7 (4.3)} & 92.6 (5.2) & 180.9 (6.7) & 567.3 (5.5) & \textbf{14.2 (4.0)} & \textbf{36.7 (6.0)} & \textbf{113.0 (6.2)} & 207.3 (6.5) & 636.9 (6.7) \\
 & \textsc{SmoothIGW} & 124.6 (4.8) & 140.5 (3.8) & 165.6 (5.4) & 189.2 (8.5) & 239.1 (8.4) & 241.2 (6.4) & 246.1 (6.2) & 240.7 (6.5) & 240.8 (5.6) & 241.3 (7.0) \\
 & $\varepsilon$-greedy & 48.5 (1.8) & 65.9 (2.4) & \textbf{92.4 (4.0)} & \textbf{117.0 (4.7)} & \textbf{126.8 (11.1)} & 189.1 (5.6) & 190.5 (6.2) & 185.9 (6.3) & \textbf{180.5 (6.1)} & \textbf{145.2 (11.7)} \\
\midrule
\textsc{ERM} & \textsc{FastCB.Smooth} & \textbf{29.3 (2.5)} & \textbf{45.4 (3.3)} & \textbf{79.9 (5.4)} & 143.7 (8.3) & 383.7 (8.9) & \textbf{88.2 (7.7)} & \textbf{106.5 (7.0)} & \textbf{143.6 (8.7)} & \textbf{191.4 (10.1)} & 407.8 (8.8) \\
 & \textsc{SmoothIGW} & 111.2 (4.0) & 136.5 (4.5) & 161.9 (6.2) & 193.5 (9.5) & 225.5 (8.1) & 305.3 (6.6) & 303.1 (7.4) & 270.2 (7.2) & 256.0 (8.2) & 235.2 (7.9) \\
 & $\varepsilon$-greedy & 43.9 (5.0) & 66.1 (5.8) & 96.1 (10.9) & \textbf{117.5 (7.1)} & \textbf{119.1 (11.5)} & 208.6 (11.9) & 208.8 (10.9) & 204.7 (10.6) & 195.5 (12.4) & \textbf{134.6 (11.3)} \\
\midrule
-- & \textsc{ContinuousEXP4} & 88.2 (4.0) & 114.7 (4.1) & 159.8 (4.7) & 195.8 (8.7) & 339.6 (19.3) & 268.1 (5.0) & 272.2 (5.7) & 281.6 (5.6) & 288.1 (11.3) & 383.3 (21.9) \\
\bottomrule
\end{tabular}

\end{table*}

\label{appendix:end}

\end{document}